\pdfoutput=1
\documentclass[journal]{IEEEtran}
\usepackage{cite}
\usepackage{amsmath,amssymb,amsfonts}
\usepackage{amsthm}
\usepackage{graphicx,color}
\usepackage{textcomp}
\usepackage{xcolor}
\usepackage{booktabs}
\usepackage{array}
\usepackage{multirow}
\usepackage{bm}
\usepackage{algorithm,algorithmic}
\usepackage{hyperref}
\hypersetup{hidelinks}

\newtheorem{theorem}{Theorem}
\newtheorem{proposition}{Proposition}
\newtheorem{corollary}{Corollary}
\newtheorem{lemma}{Lemma}
\theoremstyle{definition}

\newcommand{\R}{\mathbb{R}}
\newcommand{\C}{\mathbb{C}}
\newcommand{\E}{\mathbb{E}}
\newcommand{\Sym}{\mathbb{S}}
\newcommand{\vs}{\mathbf{s}}
\newcommand{\vz}{\mathbf{z}}
\newcommand{\vu}{\mathbf{u}}

\newcommand{\vh}{\mathbf{h}}
\newcommand{\vg}{\mathbf{g}}
\newcommand{\ve}{\bm{\varepsilon}}
\newcommand{\vnu}{\bm{\nu}}
\newcommand{\vrho}{\bm{\rho}}
\newcommand{\vth}{\bm{\theta}}
\newcommand{\tth}{\tilde{\bm{\theta}}}
\newcommand{\vmu}{\bm{\mu}}
\newcommand{\mA}{\mathbf{A}}
\newcommand{\Ah}{\hat{\mathbf{A}}}
\newcommand{\mG}{\mathbf{G}}
\newcommand{\mQ}{\mathbf{Q}}
\newcommand{\mS}{\mathbf{S}}
\newcommand{\mT}{\mathbf{T}}
\newcommand{\mW}{\mathbf{W}}
\newcommand{\mI}{\mathbf{I}}
\newcommand{\mB}{\mathbf{B}}
\newcommand{\mP}{\mathbf{P}}
\newcommand{\mSig}{\bm{\Sigma}}
\newcommand{\mTh}{\bm{\Theta}}
\newcommand{\diag}{\operatorname{diag}}
\newcommand{\rank}{\operatorname{rank}}
\newcommand{\tr}{\operatorname{tr}}
\newcommand{\Var}{\operatorname{Var}}
\newcommand{\Cov}{\operatorname{Cov}}
\newcommand{\rAdcGainCoh}{18}
\newcommand{\rAdcGainLags}{2.5}

\newcommand{\rAdcLossLabel}{3.9}

\newcommand{\rAirRatioEnvFifty}{1.7}
\newcommand{\rAirRatioEo}{10.6}
\newcommand{\rAirRatioLs}{7.6}
\newcommand{\rAirRatioMOne}{3.9}
\newcommand{\rAirRatioMOneEnvFifty}{1.0}
\newcommand{\rAirRatioMux}{8.5}

\newcommand{\rCAdcEo}{534}

\newcommand{\rCAdcLs}{695}

\newcommand{\rCCuEnv}{779}
\newcommand{\rCCuEo}{7\,055}

\newcommand{\rCCuLabel}{68}
\newcommand{\rCCuLags}{664}
\newcommand{\rCCuLs}{5\,061}

\newcommand{\rCCuMux}{60\,117}

\newcommand{\rCErfEo}{22.0}

\newcommand{\rCErfLs}{16.0}

\newcommand{\rCEtotEo}{26.9}
\newcommand{\rCEtotFb}{6.5}
\newcommand{\rCEtotLabel}{0.49}
\newcommand{\rCEtotLags}{1.8}
\newcommand{\rCEtotLs}{19.9}

\newcommand{\rCMacEo}{$2.4\times10^{4}$}

\newcommand{\rCMacLs}{$1.1\times10^{5}$}

\newcommand{\rCTxEo}{$2.3\times10^{4}$}

\newcommand{\rCuData}{4\,880}

\newcommand{\rCuEnvEo}{2\,773}
\newcommand{\rCuLagsFifty}{464}
\newcommand{\rERatioEoLags}{15}
\newcommand{\rERatioFbLs}{3.0}
\newcommand{\rERatioLsLags}{11}
\newcommand{\rLagMacs}{$5.9\times10^{4}$}
\newcommand{\rMacGainCoh}{22}
\newcommand{\rMacGainLags}{5.1}

\newcommand{\rMacLossLabel}{5.2}
\newcommand{\rMacRatioPilotPerInf}{29}
\newcommand{\rPC}{10}
\newcommand{\rPE}{3}
\newcommand{\rPFb}{5}
\newcommand{\rPTx}{10}
\newcommand{\rTxCompSaved}{0.27}
\newcommand{\rTxMacRatio}{3.6}
\newcommand{\rTxRadioExtraHi}{4.2}
\newcommand{\rTxRadioExtraLo}{2.9}
\newcommand{\rVirtMacs}{$4.1\times10^{6}$}
\newcommand{\rVirtMacsLags}{$6.2\times10^{4}$}

\newcommand{\rBlockMsEo}{13.8}
\newcommand{\rBlockMsLs}{9.9}
\newcommand{\rCapAccRho}{0.96}
\newcommand{\rCapFitErr}{0.05}
\newcommand{\rCapHundred}{6.5}
\newcommand{\rCapOne}{13.8}
\newcommand{\rCapThirty}{3.1}
\newcommand{\rCapThousand}{23.9}
\newcommand{\rCapThreeHundred}{14.4}
\newcommand{\rChipsInf}{4\,880}
\newcommand{\rCrestQEight}{5.6}
\newcommand{\rCrestQThirtyTwo}{3.3}
\newcommand{\rCrestRaw}{3.5}

\newcommand{\rCwEoMinusLs}{\ensuremath{-}0.4}
\newcommand{\rCwEoMinusLsCi}{0.4}

\newcommand{\rCwIndep}{16.8}

\newcommand{\rCwLs}{99.2}

\newcommand{\rCwPoolLin}{14.8}

\newcommand{\rCwPoolMlp}{72.6}

\newcommand{\rCwTwin}{99.6}

\newcommand{\rCxBaseCnnNFive}{97.3}

\newcommand{\rCxBaseFftNFive}{98.5}

\newcommand{\rCxBestGapMax}{4.3}
\newcommand{\rCxBestGapTenOn}{1.9}

\newcommand{\rCxEoMinusLs}{0.1}
\newcommand{\rCxEoMinusLsCi}{0.2}

\newcommand{\rCxFeLinAll}{10.4}

\newcommand{\rCxFeNgrcNFive}{96.2}

\newcommand{\rCxIndep}{11.7}

\newcommand{\rCxLs}{99.3}

\newcommand{\rCxPoolLin}{13.3}

\newcommand{\rCxPoolMlp}{70.0}

\newcommand{\rCxTopMax}{99.9}
\newcommand{\rCxTopMin}{98.0}
\newcommand{\rCxTwin}{99.8}

\newcommand{\rCxWircBudgetNFive}{94.3}

\newcommand{\rDivBOneMax}{68.3}
\newcommand{\rDivBOneMin}{62.2}

\newcommand{\rDivInvertAZeroBOne}{25.4}

\newcommand{\rDivInvertAZeroBThirtyTwo}{50.9}

\newcommand{\rDivKalmanAOneBThirtyTwo}{78.5}

\newcommand{\rDivKalmanAPtNineFiveBThirtyTwo}{93.9}

\newcommand{\rDivKalmanAZeroBThirtyTwo}{97.2}

\newcommand{\rDivPerfectAOneBThirtyTwo}{83.9}

\newcommand{\rDivPerfectAPtEightBThirtyTwo}{100.0}

\newcommand{\rDivPerfectAPtNineFiveBThirtyTwo}{99.6}

\newcommand{\rDivPerfectAPtNineNineBThirtyTwo}{97.2}

\newcommand{\rDivPerfectAZeroBOne}{63.7}

\newcommand{\rDivPerfectAZeroBThirtyTwo}{100.0}

\newcommand{\rDmHundred}{11}
\newcommand{\rDmThirty}{6}
\newcommand{\rDmThousand}{70}
\newcommand{\rDmThreeHundred}{24}

\newcommand{\rDrFdTenNuOnePerfectNowNThirty}{96.1}

\newcommand{\rDrLossFdTenNuOneEoNTen}{15.7}

\newcommand{\rDrLossFdTenNuOneLsNThirty}{38.5}
\newcommand{\rDrLossFdTenNuOneLsNThree}{4.6}

\newcommand{\rDrLossFdThreeNuOneEoNThirty}{12.8}

\newcommand{\rDrLossFdThreeNuOneLsNTen}{3.7}
\newcommand{\rDrLossFdThreeNuOneLsNThirty}{13.2}

\newcommand{\rDrLossFdThreeNuPtOneEoNTen}{\ensuremath{-}0.2}

\newcommand{\rDrLossFdThreeNuPtOneLsNTen}{0.8}

\newcommand{\rDrTolNuOne}{0.3}
\newcommand{\rDrTolNuPtOne}{1}
\newcommand{\rDrTolScatCm}{6}
\newcommand{\rDrTolSpeedCm}{4}
\newcommand{\rFbGap}{1.4}
\newcommand{\rFbGapCi}{0.9}

\newcommand{\rLpCwLs}{98.9}

\newcommand{\rLpCxLs}{99.2}

\newcommand{\rLsMax}{99}
\newcommand{\rLsMin}{95}

\newcommand{\rNrefLossEo}{1.4}
\newcommand{\rNrefLossEoCi}{0.9}

\newcommand{\rNrefMseOneEo}{5.1}
\newcommand{\rNrefMseSameEo}{4.6}
\newcommand{\rNrefMseSixteenEo}{4.1}
\newcommand{\rNrefSameLossEo}{0.2}
\newcommand{\rNrefSameLossEoCi}{0.6}

\newcommand{\rNrefVsMeanEo}{0.8}
\newcommand{\rNrefVsMeanEoCi}{0.5}
\newcommand{\rNrefVsMeanLs}{0.9}
\newcommand{\rNrefVsMeanLsCi}{0.5}

\newcommand{\rOvEoNrefOneQFourHundred}{95.7}

\newcommand{\rOvEoNrefOneQTwoHundred}{93.9}

\newcommand{\rOvLsNrefOne}{96.1}

\newcommand{\rOvLsNrefSixteen}{95.5}

\newcommand{\rOvLsNrefZero}{89.8}

\newcommand{\rOvhEo}{44.6}
\newcommand{\rOvhEoInt}{45}

\newcommand{\rOvhEoNTen}{134}

\newcommand{\rOvhEoQTwoHundred}{24.4}
\newcommand{\rOvhEoRefKFive}{61.2}
\newcommand{\rOvhEoRefKTen}{51.2}
\newcommand{\rOvhEoThousand}{115}
\newcommand{\rOvhLs}{3.7}

\newcommand{\rOvhLsNTen}{11.1}
\newcommand{\rOvhLsNThree}{37}
\newcommand{\rOvhLsNrefSixteen}{53.7}
\newcommand{\rOvhLsPerInf}{11.5}
\newcommand{\rOvhLsRefKFive}{20.4}
\newcommand{\rOvhLsRefKTen}{10.4}
\newcommand{\rOvhLsThousand}{3.8}
\newcommand{\rOvhRatioEoLs}{12}
\newcommand{\rPoolGapMax}{29}
\newcommand{\rPoolGapMin}{27}

\newcommand{\rPoolMax}{73}

\newcommand{\rPpmLossPtOne}{1.9}
\newcommand{\rPpmMOneMax}{94.7}
\newcommand{\rPpmMOneMin}{94.0}
\newcommand{\rPpmTol}{0.1}
\newcommand{\rRankAOne}{24}

\newcommand{\rRefLossFdOneKTenEo}{0.4}
\newcommand{\rRefLossFdOneKTenLs}{0.4}
\newcommand{\rRefLossFdOneKZeroEo}{2.4}
\newcommand{\rRefLossFdOneKZeroLs}{2.9}
\newcommand{\rRefLossFdTenKFiveEo}{21.3}

\newcommand{\rRefLossFdThreeKFiveEo}{2.5}
\newcommand{\rRefLossFdThreeKFiveLs}{2.4}

\newcommand{\rRefLossFdThreeKZeroEo}{12.8}
\newcommand{\rRefLossFdThreeKZeroLs}{13.2}
\newcommand{\rRefMinusBlkEo}{0.7}
\newcommand{\rRefMinusBlkEoCi}{1.6}

\newcommand{\rRefOneMainMeanEo}{94.8}
\newcommand{\rRefOneMainMeanLs}{94.7}

\newcommand{\rRefOneMainStoredGainLs}{0.3}
\newcommand{\rRefOneMainStoredGainLsCi}{0.6}

\newcommand{\rRefOneMainStoredRankEo}{8}
\newcommand{\rRefOneMainStoredRankLs}{7}

\newcommand{\rRefOneMaxEo}{95.7}
\newcommand{\rRefOneMaxLs}{96.1}
\newcommand{\rRefOneMaxPerfect}{96.0}

\newcommand{\rRefOneMeanLs}{94.6}

\newcommand{\rRefOneMinEo}{91.0}
\newcommand{\rRefOneMinLs}{93.1}
\newcommand{\rRefOneMinPerfect}{95.1}
\newcommand{\rRefOneStoredGainEo}{2.2}
\newcommand{\rRefOneStoredGainEoCi}{0.8}
\newcommand{\rRefOneStoredGainLs}{1.5}
\newcommand{\rRefOneStoredGainLsCi}{0.7}

\newcommand{\rRefSelEo}{95.5}

\newcommand{\rRefSelLs}{95.2}

\newcommand{\rRefSelMinusMeanEo}{0.7}
\newcommand{\rRefSelMinusMeanEoCi}{0.4}
\newcommand{\rRefSelMinusMeanLs}{0.5}
\newcommand{\rRefSelMinusMeanLsCi}{0.4}
\newcommand{\rRefSelMinusStoredEo}{0.4}
\newcommand{\rRefSelMinusStoredEoCi}{0.5}
\newcommand{\rRefSelMinusStoredLs}{0.2}
\newcommand{\rRefSelMinusStoredLsCi}{0.5}

\newcommand{\rRefSelSweepEo}{94.9}
\newcommand{\rRefSelSweepLs}{95.4}

\newcommand{\rRefSweepMinusSelEo}{0.8}
\newcommand{\rRefSweepMinusSelEoCi}{0.7}
\newcommand{\rRefSweepMinusSelLs}{0.7}
\newcommand{\rRefSweepMinusSelLsCi}{0.6}

\newcommand{\rRefTolKTen}{1}
\newcommand{\rRefTolSpeedCm}{12.5}
\newcommand{\rRfBest}{35}
\newcommand{\rRfBestBackoff}{18}
\newcommand{\rRfBestSigDbm}{\ensuremath{-}44}
\newcommand{\rRfBestVn}{17}
\newcommand{\rRfNantDbm}{\ensuremath{-}99}
\newcommand{\rRfSigvDbm}{\ensuremath{-}56}
\newcommand{\rRfWinHi}{35}
\newcommand{\rRfWinLo}{30}
\newcommand{\rRvCfoLargeEo}{94.9}

\newcommand{\rRvCfoLargeLs}{35.1}

\newcommand{\rRvCfoLargeLsEst}{95.3}

\newcommand{\rRvCfoMidEo}{95.0}

\newcommand{\rRvCfoMidLs}{63.6}

\newcommand{\rRvCfoMidLsEst}{95.3}

\newcommand{\rRvDetIboTenNrefOne}{82.6}

\newcommand{\rRvDetIboTwentyNrefOne}{94.8}

\newcommand{\rRvDetIboZeroNrefOne}{39.4}

\newcommand{\rRvDetIboZeroNrefSixteen}{65.2}

\newcommand{\rRvEnvMOneNrThirtyTwoLs}{93.0}

\newcommand{\rRvFbRThirtyTwoSnrThirtyTwoLs}{96.0}

\newcommand{\rRvFbRThirtyTwoSnrTwentyLs}{94.7}

\newcommand{\rRvGainFortyLs}{88.6}

\newcommand{\rRvGainThirtyFiveEo}{92.6}

\newcommand{\rRvGainThirtyFiveLs}{94.4}

\newcommand{\rRvGainTwentyLs}{77.0}

\newcommand{\rRvJitPtZeroFiveNrefOne}{83.8}

\newcommand{\rRvJitPtZeroFiveNrefSixteen}{86.3}

\newcommand{\rRvMOneNrSixtyFourLs}{95.9}

\newcommand{\rRvMOneNrThirtyTwoLs}{94.0}

\newcommand{\rRvMTwoPpmOne}{77.0}

\newcommand{\rRvMTwoPpmPtOne}{94.2}

\newcommand{\rRvVnNoneEo}{95.7}

\newcommand{\rRvVnThirtyEo}{83.2}

\newcommand{\rRvVnThirtyLs}{94.1}

\newcommand{\rRvWircEo}{95.7}

\newcommand{\rRvWircLs}{96.1}

\newcommand{\rSigEsnDegOne}{12.2}
\newcommand{\rSigEsnDegThree}{17.0}

\newcommand{\rSigWircBiasDegOne}{5.2}

\newcommand{\rSigWircTotal}{12.6}
\newcommand{\rSlotEo}{148}
\newcommand{\rSlotEoThousand}{424}
\newcommand{\rSwAdcBitsEight}{95.9}

\newcommand{\rSwAntcorrPtNineLs}{93.8}

\newcommand{\rSwClipFour}{85.8}

\newcommand{\rSwClipFourLoss}{10.3}

\newcommand{\rSwClipTwo}{58.7}

\newcommand{\rSwClipawareFourLs}{95.5}

\newcommand{\rSwClipawareOneHalfLs}{94.9}

\newcommand{\rSwDacawareDacFour}{94.9}

\newcommand{\rSwDsThirtyLs}{75.7}

\newcommand{\rSwDsThreeHundredLs}{96.1}

\newcommand{\rSwIntMaxGap}{2.3}
\newcommand{\rSwIntTauSixHundred}{83.5}

\newcommand{\rSwIntTauSixK}{95.7}

\newcommand{\rSwIntTauTwoK}{93.9}

\newcommand{\rSwKFifteenLs}{76.7}

\newcommand{\rSwKFifteenPerfect}{89.6}

\newcommand{\rSwKTenLs}{87.3}

\newcommand{\rSwKZeroLs}{94.3}

\newcommand{\rSwMOneNrSixteenLs}{92.7}

\newcommand{\rSwMoneJitMax}{95.6}
\newcommand{\rSwMoneJitMin}{94.8}

\newcommand{\rSwNrEightLs}{93.5}

\newcommand{\rSwNrOneLs}{67.9}

\newcommand{\rSwNrThirtyTwoLs}{95.9}

\newcommand{\rSwProfileALs}{94.7}

\newcommand{\rSwProfileBLs}{93.5}

\newcommand{\rSwShortEo}{93.7}

\newcommand{\rSwShortLs}{92.7}

\newcommand{\rSwSnrTenLs}{87.7}

\newcommand{\rSwSnrTenPerfect}{93.1}

\newcommand{\rSwSnrZeroLs}{52.7}

\newcommand{\rSwSnrZeroPerfect}{78.3}

\newcommand{\rToffLossPtOneEo}{0.2}
\newcommand{\rToffLossPtOneLs}{6.2}
\newcommand{\rToffLossPtZeroFiveEo}{0.3}
\newcommand{\rToffLossPtZeroFiveLs}{1.8}

\newcommand{\rTrkDecorAr}{3.1}
\newcommand{\rTrkDecorClarke}{41.8}
\newcommand{\rTrkKOneGainMax}{4.7}
\newcommand{\rTrkKOneGainMin}{2.1}
\newcommand{\rTrkKOneMaxGap}{2.2}
\newcommand{\rTrkKSixteenFdThirtyMax}{37.7}

\newcommand{\rTrkKalmanKFourFdTen}{82.0}

\newcommand{\rTrkKalmanKFourFdThirty}{67.4}

\newcommand{\rTrkPerfectFdHundred}{96.2}

\newcommand{\rTrkPerfectFdThirty}{95.2}

\newcommand{\rTrkStaleKFourFdTen}{79.8}

\newcommand{\rTrkStaleKFourFdThirty}{59.7}

\newcommand{\rTrkWienerKFourFdTen}{92.3}

\newcommand{\rTrkWienerKFourFdThirty}{89.5}

\newcommand{\rTrkWienerKFourFdThree}{94.4}

\newcommand{\rTrkWienerKFourFdZero}{94.8}

\newcommand{\rTrkWienerKOneFdTen}{94.1}

\newcommand{\rTrkWienerKOneFdThree}{95.2}

\newcommand{\rTrkWienerKOneFdZero}{95.3}

\newcommand{\rVibBaseCnnAll}{84.8}

\newcommand{\rVibBaseCnnNFive}{53.5}

\newcommand{\rVibBaseEsnNFive}{52.2}

\newcommand{\rVibBaseFftAll}{92.7}

\newcommand{\rVibBaseFftNFive}{75.1}

\newcommand{\rVibBaseLstmNFive}{34.5}

\newcommand{\rVibEncFixed}{92.5}

\newcommand{\rVibEncNone}{83.5}

\newcommand{\rVibEoMinusLs}{0.0}
\newcommand{\rVibEoMinusLsCi}{0.4}

\newcommand{\rVibFeCnnNFive}{50.2}

\newcommand{\rVibFeEsnNFive}{73.2}

\newcommand{\rVibFeGruNFive}{37.8}

\newcommand{\rVibFeLinAll}{29.0}

\newcommand{\rVibFeNgrcNFive}{86.0}

\newcommand{\rVibFeTfNFive}{41.0}

\newcommand{\rVibFlat}{18.7}

\newcommand{\rVibIdent}{18.6}

\newcommand{\rVibIndep}{15.2}

\newcommand{\rVibLabEighteenHundred}{94.7}

\newcommand{\rVibLabOneTwenty}{89.3}

\newcommand{\rVibLabSixHundred}{93.9}

\newcommand{\rVibLabThirty}{80.4}

\newcommand{\rVibLs}{95.0}
\newcommand{\rVibLsCi}{0.9}
\newcommand{\rVibLsMinusLabSixHundred}{0.2}
\newcommand{\rVibLsMinusLabSixHundredCi}{1.4}
\newcommand{\rVibLsMinusNoref}{3.7}
\newcommand{\rVibLsMinusNorefCi}{1.5}
\newcommand{\rVibMaxGapDig}{1.4}

\newcommand{\rVibPerfectMinusLs}{0.5}
\newcommand{\rVibPerfectMinusLsCi}{0.3}
\newcommand{\rVibPoolLin}{30.8}

\newcommand{\rVibPoolMlp}{67.6}

\newcommand{\rVibPplain}{78.2}

\newcommand{\rVibPshort}{93.1}

\newcommand{\rVibRecMax}{61.7}
\newcommand{\rVibRecMin}{58.7}
\newcommand{\rVibTunedCnnAll}{87.7}

\newcommand{\rVibTunedCnnNFive}{54.8}
\newcommand{\rVibTunedCnnNTwentyFive}{60.4}
\newcommand{\rVibTunedGruAll}{60.1}

\newcommand{\rVibTunedLstmAll}{59.3}

\newcommand{\rVibTunedTransformerAll}{59.9}

\newcommand{\rVibTwin}{96.0}
\newcommand{\rVibTwinMinusLs}{1.0}

\newcommand{\rVibWircBudgetNFive}{85.2}

\newcommand{\rVnLossLs}{2.0}

\newcommand{\SM}{the supplementary material appended to this paper}

\makeatletter
\newcommand{\startsupplement}{%
  \setcounter{section}{0}\setcounter{subsection}{0}\setcounter{figure}{0}\setcounter{table}{0}%
  \setcounter{equation}{0}\setcounter{algorithm}{0}%
  \renewcommand{\thesection}{\mbox{S-\Roman{section}}}%
  \renewcommand{\thefigure}{S\arabic{figure}}\renewcommand{\thetable}{S\arabic{table}}%
  \renewcommand{\theequation}{S\arabic{equation}}\renewcommand{\thealgorithm}{S\arabic{algorithm}}%
  \renewcommand{\theHsection}{S\arabic{section}}\renewcommand{\theHsubsection}{S\arabic{section}.\arabic{subsection}}%
  \renewcommand{\theHfigure}{S\arabic{figure}}\renewcommand{\theHtable}{S\arabic{table}}%
  \renewcommand{\theHequation}{S\arabic{equation}}\renewcommand{\theHalgorithm}{S\arabic{algorithm}}}
\makeatother
\begin{document}
\bstctlcite{IEEEexample:BSTcontrol}
\title{Wireless Reservoir Computing: The Multipath Channel as a Physical Reservoir Programmed by Channel State Information}
\author{Ritabrata~Maiti%
\thanks{R. Maiti is a researcher affiliated with RI (Ritabrata Industries Private Limited; CIN: U72900WB2018PTC226726), headquartered in West Bengal, India (e-mail: ritabrat001@e.ntu.edu.sg).}}
\markboth{Preprint}{Maiti: Wireless Reservoir Computing}
\maketitle
\begin{abstract}
Wireless receivers undo the channel, coherent over-the-air computation inverts it, and programmable surfaces reshape it. We instead use the unmodified multipath channel as the reservoir of a reservoir computer for edge inference. Propagation is a fixed, random, fading-memory linear recurrent network. Square-law energy detectors supply the quadratic readout: their energies are exact random projections of the second-order lag statistics of the transmitted signal. This reservoir changes with every movement, so channel state information (CSI) fixes the readout in closed form: one encoder and head, trained once on a lifted-model twin, serve unseen channels without labels over the air. Energy-only pilots identify the reservoir without a coherent receive chain, and channel evolution, which ages the programmed readout, also supplies computing diversity. We derive the reservoir's computing capacity, which grows with receive branches, signal-to-noise ratio and delay spread. In chip-rate simulations with 16 antennas at 20\,dB over unseen tapped-delay-line channels, machine-condition monitoring reaches \rVibLs\,\% accuracy on simulated and about 99\,\% on recorded vibration data. This matches readouts trained with 600 labels per channel, at \rOvhLs\,\% pilot and reference airtime with coherent pilots or \rOvhEoInt\,\% with energy-only pilots, up to \rDrTolNuOne\,Hz of Doppler. Readouts pooled across channels without CSI reach at most \rPoolMax\,\%. In the evaluated configuration, these architectural benefits require \rAirRatioLs{} to \rAirRatioEo{} times the airtime and \rERatioLsLags{} to \rERatioEoLags{} times the energy of sending the features digitally, 16 antennas instead of one, and more frequent coherent pilots for faster channel variation.
\end{abstract}


\section{INTRODUCTION}
\begin{figure*}[!t]
\centering
\includegraphics[width=\textwidth]{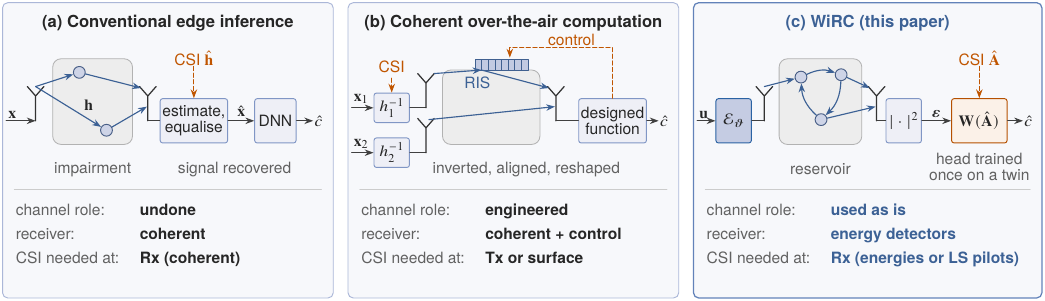}
\caption{Three ways to infer over a wireless link. (a) Conventional: a coherent receiver equalises the channel for a deep neural network (DNN). (b) Coherent over-the-air computation and programmable environments: precoding or a reconfigurable intelligent surface (RIS) inverts, aligns or reshapes the channel. (c) WiRC: the unmodified channel is the reservoir, and channel state information (CSI) from energy or least-squares (LS) pilots programs its readout $\mW(\Ah)$ in closed form.}
\label{fig:concept}
\end{figure*}

\IEEEPARstart{E}{dge} inference over wireless links usually treats the multipath channel as an impairment. The access point (AP) equalises it, recovers the data and runs a model, and learned transceivers are trained to be robust to it~\cite{oshea2017introduction}. Over-the-air computation exploits the superposition of the multiple-access channel to compute during transmission~\cite{nazer2007computation}, but most schemes invert or align the fading~\cite{zhu2020broadband,sahin2023survey}. Programmable environments reshape the channel into a prescribed operator or a trained layer~\cite{garciasanchez2023airnn,delhougne2018leveraging,stylianopoulos2026overtheair}. This paper takes the opposite view: in wireless reservoir computing (WiRC), the unmodified channel is part of the computation (Fig.~\ref{fig:concept}).

\subsection{MOTIVATION}
Reservoir computing (RC) trains only a readout of a fixed, random dynamical system~\cite{jaeger2001echo}. Its inductive bias, an untrained fading-memory nonlinear feature map followed by a convex readout, makes RC fast to train~\cite{vlachas2020backpropagation} and, on learning-efficiency benchmarks, more data-efficient than recurrent networks and Transformers trained end to end~\cite{cisneros2022benchmarking}. Physical RC replaces the simulated reservoir by a physical substrate~\cite{tanaka2019recent,yan2024emerging}; in photonics, linear wave mixing followed by quadratic detection is enough to compute~\cite{vandoorne2014experimental,wang2025optical}.

A radio channel has exactly this structure. Propagation is a linear recurrent network over scatterers with fixed, random weights and fading memory~\cite{pedersen2012modeling,hughes2019wave}, and a square-law energy detector is the quadratic readout. Unlike an engineered reservoir, the wireless reservoir mutates: every movement redraws its weights. Training a readout for each realisation would need labels over the air in every coherence interval. Pooling the readout across realisations, which restores transfer across nominally identical memristor reservoirs~\cite{zhang2026towards}, fails too: for a Rayleigh channel, every cross-lag feature has zero expected weight. Pooled readouts reach at most \rPoolMax\,\% accuracy, against \rLsMin--\rLsMax\,\% for WiRC.

Our central observation is that channel state information (CSI), which the receiver estimates from pilots anyway, identifies the reservoir. The readout map is a known function of the channel, so CSI programs the readout in closed form: one encoder and head, trained once, serve unseen channels without labels over the air. The receiver needs only a low-dimensional summary of the CSI, the lifted operator, and can estimate it from pilot energies alone, without a coherent receive chain or carrier recovery. A recurrent network trained end to end on received waveforms must learn both its temporal features and its channel invariance from labels. WiRC keeps the inductive bias of RC instead: the channel computes the features, and CSI supplies the invariance.

As the channel evolves, the receiver tracks its CSI like a hidden state, as recurrent and Transformer models track ageing channels~\cite{gizzini2024rnn,jiang2022accurate}, rather than relearning the readout from labels~\cite{jin2022adaptive}. Evolution ages the programmed readout but also supplies computing diversity: new random projections. A closed-form computing capacity, evaluated from the channel model before training, orders the accuracy across receive branches, signal-to-noise ratios (SNRs) and delay spreads.

These benefits concern physical feature formation and label-free channel adaptation, rather than a general advantage in airtime or energy. At the nominal operating point, WiRC sends analogue bursts that take \rAirRatioLs{} to \rAirRatioEo{} times the airtime of sending the computed features digitally. The evaluated AP uses 16 receive antennas, whose radio-frequency (RF) front ends consume more energy than WiRC saves in conversions and computation. Energy-only CSI takes \rOvhEoInt\,\% instead of \rOvhLs\,\% pilot and reference airtime with least-squares (LS) pilots, and needs detectors with less post-detection noise than a zero-bias Schottky diode (\rRvGainThirtyFiveEo\,\% against \rRvGainThirtyFiveLs\,\% accuracy with LS CSI). The programmed readout ages: a block of 30 inferences tolerates about \rDrTolNuOne\,Hz of Doppler (\rDrTolSpeedCm\,cm/s at 2.4\,GHz), and a reference burst every ten inferences about \rRefTolKTen\,Hz. The faster-channel experiments use coherent pilots at a rate that grows with the Doppler frequency. Sections~\ref{sec:cost} and~\ref{sec:disc} quantify these costs.

\subsection{RELATED WORK}
\label{sec:related}
\begin{table}[!t]
\caption{Role of the propagation medium in related work.}
\label{tab:related}
\centering
\footnotesize
\setlength{\tabcolsep}{3pt}
\begin{tabular}{@{}>{\raggedright\arraybackslash}p{0.25\columnwidth}>{\raggedright\arraybackslash}p{0.39\columnwidth}>{\raggedright\arraybackslash}p{0.31\columnwidth}@{}}
\toprule
Role of the medium & Examples & Adaptation to change\\
\midrule
Impairment to remove & RC receivers~\cite{jaeger2004harnessing,liu2024reservoir}, IRS reservoir~\cite{zhou2022making} & retraining on pilots\\
Inverted, aligned or averaged out & over-the-air computation~\cite{zhu2020broadband,yilmaz2025private,goldenbaum2013robust,sahin2023distributed}, in-physics computing~\cite{gao2026disaggregated} & inversion from CSI, or averaging\\
Random hidden layer & MIMO extreme learning machine~\cite{stylianopoulos2025universal} & retraining with labels per frame\\
Programmed or trained medium & AirNN~\cite{garciasanchez2023airnn}, MIMO precoding~\cite{bian2025overtheair}, metasurfaces~\cite{delhougne2018leveraging,stylianopoulos2026overtheair}, wave-based recurrent network~\cite{hughes2019wave} & reprogramming, or training over the channel distribution\\
Data written into the medium & cavities~\cite{wanjura2024fully,xia2024nonlinear} & calibration\\
Engineered reservoir & photonic RC and NG-RC~\cite{vandoorne2014experimental,cox2024photonic,wang2025optical} & stable medium, readout per device\\
Varying devices & memristor reservoirs~\cite{zhang2026towards} & readout pooled over devices\\
\textbf{Unmodified reservoir} & \textbf{WiRC (this work)} & \textbf{readout programmed from CSI, no labels}\\
\bottomrule
\end{tabular}
\end{table}
Table~\ref{tab:related} organises prior work by the role it gives the propagation medium. Over-the-air computation~\cite{nazer2007computation} underpins analogue aggregation for federated learning and multi-device edge inference~\cite{zhu2020broadband,wen2024task,yilmaz2025private}, and task-oriented communication learns transceivers for the downstream task rather than for bit recovery~\cite{gunduz2023beyond}. Both lines invert, align or become robust to the fading. Non-coherent schemes compute from energies, but each transmitter inverts its channel magnitude~\cite{goldenbaum2013robust}, or majority votes average the fading out~\cite{sahin2023distributed}.

The closest wireless proposals treat an added intelligent reflecting surface (IRS) as the reservoir~\cite{zhou2022making}, or a flat-fading multiple-input multiple-output (MIMO) channel as the random hidden layer of an extreme learning machine~\cite{stylianopoulos2025universal}. The analogue combiner of the latter is retrained with labels sent over the air in every coherence frame. The same work benchmarks a network split across transmitter and receiver that takes the channel matrix as an input. Like WiRC, it needs no labels per frame, but it runs five digital layers at each end and needs the channel matrix at the transmitter. In WiRC, the frequency-selective channel supplies memory, the square-law detector the nonlinearity and CSI the readout, and only the receiver uses CSI. The receiver inverts the channel's mixing only in the lifted (lag) domain; pre-equalising the channel at the transmitter would delete the features that WiRC uses (Proposition~\ref{thm:what}(c)).

Programmable propagation goes further. Reconfigurable intelligent surfaces are programmed so that channel impulse responses realise convolution kernels~\cite{garciasanchez2023airnn}, and precoded multi-hop MIMO links emulate fully connected layers~\cite{bian2025overtheair}. Metasurface-programmed cavities perform linear transforms~\cite{delhougne2018leveraging}, and metasurface-integrated networks are trained end to end over fading channels~\cite{stylianopoulos2026overtheair}. In wave-based computing, an inhomogeneous medium trained by backpropagation acts as a recurrent network~\cite{hughes2019wave}, and linear scattering computes nonlinear maps when the data are written into the scatterers~\cite{wanjura2024fully,xia2024nonlinear}. RF in-physics computing multiplies broadcast weights with the client's data in a passive mixer and pre-inverts the channel from CSI~\cite{gao2026disaggregated}. These approaches engineer the medium or compensate for the channel to realise a desired operation. WiRC leaves the medium unmodified and does not pre-equalise the transmitted waveform; instead, the receiver adapts its readout in the lifted domain.

Physical RC commonly trains the readout of a material reservoir on the device in use and relies on a stable medium~\cite{tanaka2019recent}. Next-generation RC (NG-RC) replaces the recurrent reservoir by the delay embedding and its quadratic monomials~\cite{gauthier2021next}. A linear reservoir read through squared node values is such a quadratic nonlinear vector autoregression (NVAR)~\cite{bollt2021explaining}, as in photonic NG-RC~\cite{cox2024photonic,wang2025optical}. Readouts are retrained from teacher signals when the task changes, for example with a Kalman filter on their weights~\cite{jin2022adaptive}, and pooled over devices to transfer within the device variation seen in training~\cite{zhang2026towards}. In wireless receivers, RC equalises the channel or cancels self-interference, with pilots as labels~\cite{jaeger2004harnessing,liu2024reservoir}. WiRC faces a stronger variation: every block is a new random reservoir with zero-mean computing weights, and no labels are available over the air. It therefore identifies each realisation from pilots, tracks it and programs the readout from CSI. For this reservoir, the information processing capacity of RC~\cite{dambre2012information} has a closed form (Theorem~\ref{thm:capacity}). Section~\ref{sec:csi-eo} relates WiRC to receivers that read second-order statistics with designed kernels, and Section~\mbox{S-I} extends this review.

\subsection{CONTRIBUTIONS}
Our contributions are as follows.
\begin{itemize}
\item \emph{The multipath channel as a reservoir} (Sections~\ref{sec:model} and~\ref{sec:reservoir}). Detector energies are exact random projections of a lifted second-order state whose cross terms only the multipath supplies, so channel inversion deletes the computation (Lemma~\ref{thm:lift}, Proposition~\ref{thm:what}). We derive the closed-form computing capacity (Theorem~\ref{thm:capacity}) and show that the reservoir is purely quadratic, the even counterpart of an echo state network (ESN) (Corollary~\ref{cor:ipc}).
\item \emph{CSI-programmed readouts and CSI evolution} (Section~\ref{sec:csi}). A closed-form transport maps one channel-independent head to every realisation (Proposition~\ref{thm:transport}), a reference contrast makes it robust to CSI error (Proposition~\ref{prop:ref}), and energy-only pilots identify the reservoir without a coherent receive chain (Proposition~\ref{thm:lifted}). The innovation that ages a programmed readout also supplies new computing directions (Theorem~\ref{thm:evolution}).
\item \emph{Learning with the reservoir inductive bias} (Section~\ref{sec:learning}). The encoder and head are trained once on a lifted-model twin; a risk decomposition separates a label-free transport term from the generalisation of a small linear head (Proposition~\ref{prop:risk}).
\item \emph{Evaluation and costs} (Sections~\ref{sec:cost} and~\ref{sec:exp}). In chip-rate simulations over unseen 3rd Generation Partnership Project (3GPP) channels, WiRC reaches \rVibLs\,\% on simulated data, on par with readouts trained with 600 labels per channel. On recorded bearing data from Case Western Reserve University (CWRU), it reaches \rCwLs--\rCxLs\,\%. We test drift and hardware impairments, and compare airtime, computation and energy with digital delivery and a one-antenna filter bank.
\end{itemize}

\subsection{ORGANISATION}
Sections~\ref{sec:model}--\ref{sec:learning} develop the model, reservoir, CSI-programmed readout and learning framework; Sections~\ref{sec:cost}--\ref{sec:concl} cover computational and communication costs, simulations, discussion and conclusions. Proofs, extended related work, further analysis, simulation details and further results are in \SM, whose sections, figures, tables and equations carry the prefix S.

\subsection{NOTATION}
Bold letters denote vectors and matrices. $(\cdot)^{\!\top}$, $(\cdot)^*$, $\Re\{\cdot\}$ and $\mathbf X^{+}$ denote transpose, conjugate, real part and pseudo-inverse, and i.i.d.\ means independent and identically distributed. $\mathcal{CN}$ is the circularly symmetric complex Gaussian distribution, $\Sym^D$ the real symmetric $D\times D$ matrices and $J_0$ the zeroth-order Bessel function of the first kind. A block, indexed by $b$, is one coherence interval; a burst has length $N$ and $N_y=N+D-1$ detected samples.

\section{SYSTEM MODEL}
\label{sec:model}
\begin{figure*}[!t]
\centering
\includegraphics[width=\textwidth]{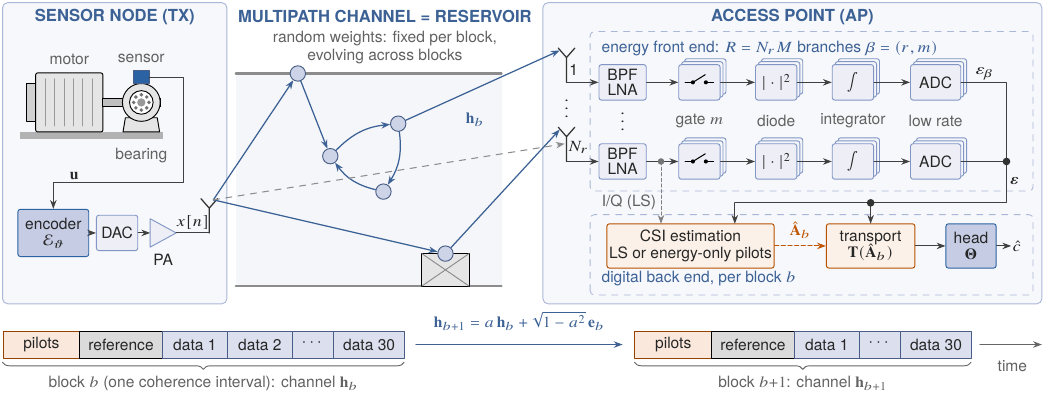}
\caption{System model. Bursts $x[n]$, encoded from the observation $\vu$ by $\mathcal{E}_\vartheta$, excite the multipath reservoir, a random linear recurrent network over scatterers. At the AP, each of $N_r$ antennas feeds BPF, LNA and $M$ chip-phase-gated branches (square-law diode, integrator, low-rate ADC): $R=N_rM$ energies $\ve$ per burst. CSI $\Ah_b$ from LS or energy-only pilots programs the transport $\mT(\Ah_b)$ for the linear head $\mTh$; the coherent I/Q branch serves LS pilots only. Bottom: a block (coherence interval) holds pilots, a reference burst and 30 inferences; between blocks the channel evolves as in~\eqref{eq:ar1}.}
\label{fig:system}
\end{figure*}

This section models the signal chain of Fig.~\ref{fig:system} from its physics.

\subsection{PROPAGATION AS A LINEAR RECURRENT NETWORK}
Consider one transmit antenna, $N_r$ receive antennas and $N_s$ scatterers in a passive, linear environment, time invariant within a coherence interval. In the propagation-graph model~\cite{pedersen2012modeling}, scatterer $s$ re-radiates
\begin{equation}
\xi_s(t)=\sum_{s'}b_{ss'}\,\xi_{s'}(t-\tau_{ss'})+t_s\,x(t-\tau_{s0}),
\label{eq:graph}
\end{equation}
and antenna $r$ receives $y_r(t)=\sum_s r_{rs}\,\xi_s(t-\tau_{rs})+d_r\,x(t-\tau_{r0})+w_r(t)$, where each edge carries a complex gain and a delay. Equation~\eqref{eq:graph} is a recurrent network with delayed connections: the scatterers are its units, $\mB$ is a random recurrent weight matrix fixed by the geometry, and $\mathbf t$ and $\mathbf r_r$ hold the input and readout weights. Every interaction loses energy, so we assume a subcritical graph, with spectral radius $\varrho(|\mB|)<1$ for the matrix $|\mB|$ of edge-gain moduli; the channel $H_r(f)=D_r(f)+\mathbf r_r^{\!\top}(f)[\mI-\mB(f)]^{-1}\mathbf t(f)$ is then the convergent sum over all multiple-bounce walks~\cite{pedersen2012modeling}. Rounding the delays to the chip grid after down-conversion and band-limitation to the chip rate $1/T_c$ gives the state-space system $\bm\chi[n+1]=\bm\Phi\bm\chi[n]+\bm\Upsilon x[n]$, $y_r[n]=\mathbf o_r^{\!\top}\bm\chi[n]+d_rx[n]+w_r[n]$, whose Markov parameters are the channel taps, $h_r[0]=d_r$ and $h_r[\ell]=\mathbf o_r^{\!\top}\bm\Phi^{\ell-1}\bm\Upsilon$ for $\ell\ge1$.

\begin{proposition}[Propagation as a linear echo-state reservoir]
\label{prop:esp}
If $\varrho=\varrho(\bm\Phi)<1$, then:
\begin{enumerate}
\item[(i)] the state is the unique causal, time-invariant, linear function of the input history, $\bm\chi[n]=\sum_{k\ge0}\bm\Phi^k\bm\Upsilon x[n-1-k]$, whatever the initial condition (echo-state property);
\item[(ii)] for every $\varrho'>\varrho$ there is $c'$ with $\|\bm\Phi^k\bm\Upsilon\|\le c'\varrho'^{\,k}$ (fading memory);
\item[(iii)] if, over random graphs, $\|\bm\Phi^k\|\le c\,\bar\varrho^{\,k}$ for all $k\ge0$ and $\|\mathbf o_r\|\|\bm\Upsilon\|\le b_{\rm s}$ almost surely, with constants $c$, $b_{\rm s}$ and $\bar\varrho<1$, the power--delay profile satisfies $\E|h_r[\ell]|^2\le c^2b_{\rm s}^2\bar\varrho^{\,2(\ell-1)}$. Under the same conditions, $y_r[n]$ depends on the input through the delay embedding $(x[n],\dots,x[n-L+1])$ up to an error of order $\bar\varrho^{\,L}$.
\end{enumerate}
\end{proposition}
\begin{proof}See Section~\mbox{S-II-A}.\end{proof}

Proposition~\ref{prop:esp} is not a new result: it restates properties of propagation graphs, discretised wave equations~\cite{hughes2019wave} and stable linear systems in the language of reservoir computing. It is the precise sense in which the multipath channel is a reservoir: a fixed, random, fading-memory recurrent network that no one trains. A linear reservoir with a linear readout realises only linear filters; the square-law detector supplies the quadratic readout that makes linear reservoirs useful~\cite{bollt2021explaining,gauthier2021next}. The antennas see the reservoir only through the delay embedding of the transmitted signal, weighted by the taps, so its observable memory is the delay spread; the 3GPP tapped-delay-line (TDL) models~\cite{3gpp38901} describe its Markov parameters statistically.

\subsection{TRANSMITTER AND RECEIVER}
A learned encoder $\mathcal E_\vartheta$ maps the sensor observation $\vu$ to a few real bursts $\vs_k\in\R^{N_k}$, normalised by automatic gain control (AGC) to zero mean and $\|\vs_k\|^2=N_k$. Burst $k$ is spread by a chip sequence $\mathbf c\in\C^M$, $x[jM+m]=c_ms_k[j]$, and guards longer than the channel memory separate the bursts. With the composite kernels $\vg_r=\vh_r*\mathbf c$ of the $L$-tap channels $\vh_r$ and their polyphase components $G_\beta[i]=g_r[iM+m]$, $\beta=(r,m)$, $i=0,\dots,D-1$, $D=\lceil(L+M-1)/M\rceil$, the received chip-phase-$m$ samples are
\begin{equation}
y_\beta[j]=\sum_{i=0}^{D-1}G_\beta[i]\,s_k[j-i]+w_\beta[j]=\mG_\beta^{\!\top}\vz_j+w_\beta[j],
\label{eq:poly}
\end{equation}
with the delay embedding $\vz_j=(s_k[j],\dots,s_k[j-D+1])^{\!\top}$ and $w_\beta[j]\sim\mathcal{CN}(0,\sigma^2)$ independent across $j$ and $\beta$.

Each antenna feeds a band-pass filter (BPF), a low-noise amplifier (LNA) and $M$ chip-phase-gated branches, $R=N_rM$ in total. In each branch, a diode with current law $i=I_S(e^{v/(nV_T)}-1)$, driven by $v(t)=\Re\{\tilde y(t)e^{j2\pi f_ct}\}$, produces after the video low-pass filter
\begin{equation}
\begin{split}
i_{\rm v}(t)&=k_2|\tilde y(t)|^2+k_4|\tilde y(t)|^4+\dots,\\
k_2&=\frac{I_S}{4n^2V_T^2},\quad k_4=\frac{I_S}{64n^4V_T^4}.
\end{split}
\label{eq:diode}
\end{equation}
For $|\tilde y|\ll4nV_T$ the detector is a square-law device; at higher drive it moves towards envelope detection~\cite{pozar2012microwave} (Section~\mbox{S-III-C}). An integrator with time constant $\tau$ follows; with chip-phase gating, branch $\beta$ obeys $v_\beta[j]=\lambda v_\beta[j-1]+(1-\lambda)|y_\beta[j]|^2$, $\lambda=e^{-T/\tau}$, with $T=MT_c$ the symbol period: the leaky-integrator unit of reservoir computing~\cite{jaeger2007optimization}. Leaky integration and integrate-and-dump (reset after every burst, $\tau\to\infty$) are both a causal weighting $\kappa_j\ge0$,
\begin{equation}
\varepsilon_\beta=\sum_j\kappa_j\,|y_\beta[j]|^2 .
\label{eq:energy}
\end{equation}
A low-rate analogue-to-digital converter (ADC) digitises the $R$ integrator outputs once per burst, or every few symbols in streaming operation; the carrier-phase-bearing waveform of the data is never sampled.

\subsection{CSI AND CHANNEL EVOLUTION}
In each block (coherence interval), the AP estimates the taps by least squares from $N_{\rm LS}$ coherent in-phase and quadrature (I/Q) pilot chips, or the lifted operator of Section~\ref{sec:reservoir} from the energies of known pilot bursts (Section~\ref{sec:csi}). Across blocks, the taps evolve as in Clarke's model~\cite{clarke1968statistical} or its first-order Gauss--Markov approximation~\cite{baddour2005autoregressive},
\begin{equation}
\begin{split}
\vh_{b+1}&=a\,\vh_b+\sqrt{1-a^2}\,\mathbf e_b,\quad\mathbf e_b\overset{\rm i.i.d.}{\sim}\mathcal{CN}(\mathbf 0,\mSig_h),\\
a&=J_0(2\pi f_DT_B),
\end{split}
\label{eq:ar1}
\end{equation}
with innovations $\mathbf e_b$ independent of $\vh_0$, maximum Doppler frequency $f_D$, block interval $T_B$ and the tap covariance $\mSig_h$ of the power--delay profile. Within a block the reservoir is a fixed recurrent network; across blocks it mutates, its weights following the recurrence~\eqref{eq:ar1}, and the AP tracks it (Section~\ref{sec:csi}).

\subsection{MODELLING ASSUMPTIONS}
The analysis assumes the following; Section~\ref{sec:exp} tests the relaxations in parentheses (see also Section~\mbox{S-III-C}).
\begin{enumerate}
\item[(A1)] Real symbols; AGC fixes the burst energy, $\rho[0]=N$.
\item[(A2)] An ideal square-law detector without post-detection noise (envelope transition, video noise, RF gain).
\item[(A3)] Circular, white Gaussian noise per chip-phase sample, independent across branches.
\item[(A4)] Perfect gating and burst synchronisation (gating jitter, clock offset between sensor and AP).
\item[(A5)] Guards longer than the channel memory; a channel static within a burst.
\item[(A6)] Integrate-and-dump integrators unless stated otherwise (leakage).
\item[(A7)] Rayleigh block fading unless stated otherwise, with a new realisation per block, static from the pilot to the last inference (\rBlockMsLs\,ms with LS, \rBlockMsEo\,ms with energy-only pilots). Alternatively, evolution across blocks as in~\eqref{eq:ar1} or Clarke's model (drift within a block, line of sight).
\item[(A8)] A noise variance set per block so that the mean SNR per sample over the branches equals its nominal value; power fading across blocks is not modelled.
\end{enumerate}

\section{THE MULTIPATH CHANNEL AS A RESERVOIR}
\label{sec:reservoir}
The detectors read random projections, chosen by the channel, of a lifted second-order state of the transmitted signal.

\subsection{LIFTED-STATE IDENTITY}
\begin{lemma}[Lifted-state identity]
\label{thm:lift}
Let the transmitted symbols be real and the detector ideal. For any integrator weights $\kappa_j\ge0$, branch $\beta$ outputs
\begin{equation}
\varepsilon_\beta=\langle\mQ_\beta,\mS_\kappa\rangle+\sigma^2\textstyle\sum_j\kappa_j+\nu_\beta,
\label{eq:lift}
\end{equation}
with the channel-defined query $\mQ_\beta=\Re(\mG_\beta^{*}\mG_\beta^{\!\top})\in\Sym^D$, the lifted state $\mS_\kappa=\sum_j\kappa_j\vz_j\vz_j^{\!\top}$, $\langle\mathbf X,\mathbf Y\rangle=\tr(\mathbf X^{\!\top}\mathbf Y)$, and a noise term with $\E[\nu_\beta\mid\vs]=0$,
\begin{equation}
\Var[\nu_\beta\mid\vs]=\textstyle\sum_j\kappa_j^2\big(2\sigma^2|\mG_\beta^{\!\top}\vz_j|^2+\sigma^4\big),
\label{eq:liftvar}
\end{equation}
independent across branches. In particular:
\begin{enumerate}
\item[(a)] \emph{Integrate-and-dump} over the whole burst response ($\kappa_j\equiv1$, $N_y=N+D-1$ samples) makes $\mS$ the Toeplitz matrix of the lag vector $\rho[d]=\sum_js[j]s[j-d]$, and
\begin{equation}
\begin{split}
\ve&=\mA\,\vrho+\sigma^2N_y\mathbf 1+\vnu,\\
A_{\beta d}&=(2-\delta_{d0})\,\Re\textstyle\sum_iG_\beta[i]G^*_\beta[i+d].
\end{split}
\label{eq:liftA}
\end{equation}
\item[(b)] \emph{Leaky integration} sampled every symbol gives $\mS_n=\lambda\mS_{n-1}+(1-\lambda)\vz_n\vz_n^{\!\top}$.
\end{enumerate}
\end{lemma}
\begin{proof}See Section~\mbox{S-II-B}.\end{proof}

Lemma~\ref{thm:lift} makes the receiver a physically computed NVAR, as in NG-RC~\cite{gauthier2021next}: $\vz_j\vz_j^{\!\top}$ contains every quadratic monomial of the delay embedding, and each branch reads one random rank-two projection of them, pooled over time. This is the physical instance of the identity between a linear reservoir read through squared node values and a quadratic NVAR~\cite{bollt2021explaining}, with the taps as impulse responses. Integrate-and-dump collapses the $D(D+1)/2$ quadratic features onto $D$ lags, read by the lifted operator $\mA$, with exactly known noise statistics, which makes the reservoir identifiable from pilots (Section~\ref{sec:csi}; see also Section~\mbox{S-III-A}).

\subsection{COMPUTABLE FEATURES}
\begin{proposition}[Computable features and computing strength]
\label{thm:what}
Under the model of Lemma~\ref{thm:lift}:
\begin{enumerate}
\item[(a)] \emph{Nonlinearity after mixing.} Any linear functional of the coherent samples (e.g., beamforming, equalisation) is a linear functional of $\vs$; the channel changes its weights, not its hypothesis class.
\item[(b)] \emph{Multipath supplies the cross terms.} If a composite kernel $\mG_\beta$ has a single nonzero tap $i_0$, then $\mQ_\beta$ is diagonal and $\varepsilon_\beta$ depends on $\vs$ only through $\sum_j\kappa_js[j-i_0]^2$; under integrate-and-dump this is $\|\vs\|^2$, which the AGC fixes. All cross products $s[j-a]s[j-b]$, $a\neq b$, come from the multipath; a flat or identity channel with integrate-and-dump carries no information about $\vs$.
\item[(c)] \emph{Excite, do not invert.} A transmitter that pre-equalises a branch to a single tap reduces it to case (b): channel inversion deletes the reservoir.
\item[(d)] \emph{Computable dimension.} $\rank\mA\le\min(R,D)$, and $\rank\mA$ equals its generic value almost surely whenever the tap (or cluster) gains have a density; a single realisation that attains $\min(R,D)$ certifies it.
\item[(e)] \emph{Computing strength.} For independent, zero-mean circular polyphase taps with powers $P_{\beta,i}=\E|G_\beta[i]|^2$, $\E[A_{\beta d}^2]=2\sum_iP_{\beta,i}P_{\beta,i+d}$ for $d\ge1$, and $\E[A_{\beta0}^2]=(\sum_iP_{\beta,i})^2+\sum_iP_{\beta,i}^2$ if the taps are also Gaussian. Independent channel taps give independent polyphase taps in every branch, with $P_{\beta,i}=\sum_{m'}|c_{m'}|^2\,\E|h_r[iM+m-m']|^2$: the strength with which lag $d$ is computed is the autocorrelation of the polyphase power--delay profile.
\end{enumerate}
\end{proposition}
\begin{proof}See Section~\mbox{S-II-C}.\end{proof}
For the correlated taps of the 3GPP models, part (e) gives the trend (Section~\ref{sec:exp}).

\subsection{COMPUTING CAPACITY}
Reservoir computing characterises a dynamical system by its information processing capacity (IPC)~\cite{dambre2012information}. For a centred target $z$ of the input history (here, the burst), it is $C=1-\min_{\mathbf w}\E(z-\mathbf w^{\!\top}\mathbf x)^2/\E z^2$, with $\mathbf x$ the observed state (here, $\ve$) augmented with a constant (Section~\mbox{S-III-A}). Rank says which lags are computable without noise; the IPC says how well, at a given SNR.

\begin{theorem}[Computing capacity of the wireless reservoir]
\label{thm:capacity}
Consider integrate-and-dump detection of AGC-normalised bursts whose lags $\vrho_1=(\rho[1],\dots,\rho[D-1])$ have covariance $\mSig\succ\mathbf 0$ (for i.i.d.\ symbols this requires $N\ge D$), and let $\mA_1$ hold the columns $d\ge1$ of $\mA$. The capacity of the best affine readout of $\ve$ for the target $\rho[d]$ is
\begin{equation}
C_d=1-\frac{\big[(\mSig^{-1}+\mA_1^{\!\top}\mSig_\nu^{-1}\mA_1)^{-1}\big]_{dd}}{\Sigma_{dd}},
\label{eq:capacity}
\end{equation}
with $\mSig_\nu=\diag\big(2\sigma^2\mA\,\E\vrho+\sigma^4N_y\big)$.
For i.i.d.\ $\pm1$ symbols:
\begin{enumerate}
\item[(i)] $C_d$ depends on the burst length only through $d/N$ and $(D-1)/N$: $C_d=1-\big[(\bm\Lambda_N^{-1}+\bm\Gamma_N)^{-1}\big]_{dd}/(1-d/N)$ with $\bm\Lambda_N=\diag(1-d/N)$ and $\bm\Gamma_N=\mA_1^{\!\top}\diag\big(\eta_\beta+\sigma^4(D-1)/N\big)^{-1}\mA_1$, so $C_d=1-[(\mI+\bm\Gamma)^{-1}]_{dd}+O(D/N)$ is independent of $N$ once the burst is much longer than the channel memory;
\item[(ii)] $\sum_dC_d<\rank\mA_1$ for every $N\ge D$, and $\sum_dC_d\to\tr[\bm\Gamma(\mI+\bm\Gamma)^{-1}]$ as $N\to\infty$, where $\bm\Gamma=\mA_1^{\!\top}\diag(\eta_\beta^{-1})\mA_1$, $\eta_\beta=2\sigma^2g_\beta+\sigma^4$ and $g_\beta=\sum_i|G_\beta[i]|^2$;
\item[(iii)] with the per-lag computing SNR $\gamma_d=\sum_\beta A_{\beta d}^2/\eta_\beta$, $C_d\le\gamma_d/(1+\gamma_d)$ for $N\gg D$, with equality if and only if column $d$ of $\diag(\eta_\beta)^{-1/2}\mA_1$ is orthogonal to the other columns. Under the assumptions of Proposition~\ref{thm:what}(e), replacing $g_\beta$ by its mean $\sum_iP_{\beta,i}=1$ and with the SNR per sample $\mathrm{snr}=1/\sigma^2$, $\E\gamma_d\approx\frac{2\,\mathrm{snr}^2}{2\,\mathrm{snr}+1}\sum_\beta\psi_{\beta,d}\approx R\,\bar\psi_d\,\mathrm{snr}$, with $\psi_{\beta,d}=\sum_iP_{\beta,i}P_{\beta,i+d}$ and $\bar\psi_d$ its average over branches.
\end{enumerate}
\end{theorem}
\begin{proof}See Section~\mbox{S-II-D}.\end{proof}

A lag is computed well when its computing SNR $\gamma_d\approx R\,\bar\psi_d\,\mathrm{snr}$ exceeds one: more branches or a higher SNR extend the usable lag band, and the delay profile sets its shape. The sum in (ii) is also the total IPC of the receiver (Section~\mbox{S-III-A}), and its gap to $\rank\mA_1$ is the capacity taken by detector noise.

\begin{corollary}[Capacity signature]
\label{cor:ipc}
Let the transmitted symbols be $s[j]=b_0+u[j]$ with $u[j]$ i.i.d., zero mean, symmetric, unit variance, with finite fourth moment. Any linear readout $o[n]=\mathbf w^{\!\top}\ve[n]$ of the noiseless integrator outputs computes the second-order Volterra functional
\begin{equation}
o[n]=\sum_{p,q\ge0}V_{\mathbf w}(p,q)\,s[n-p]s[n-q],
\label{eq:volterra}
\end{equation}
with the kernel $V_{\mathbf w}(p,q)=\sum_{m\ge0}\kappa[m]\,(\mQ_{\mathbf w})_{p-m,\,q-m}$, where $\kappa[m]=\kappa_{n-m}$ is the integrator weight of age $m$ in~\eqref{eq:energy}, $\mQ_{\mathbf w}=\sum_\beta w_\beta\mQ_\beta$, and entries outside $0\le p-m,q-m<D$ are zero. Consequently:
\begin{enumerate}
\item[(i)] if $b_0=0$, the capacity is zero for every target outside degree two (in particular all linear memory is zero), and zero for degree-two targets $u[n-p]u[n-q]$ with $|p-q|\ge D$;
\item[(ii)] a transmit bias $b_0\neq0$ adds linear memory with weights $2b_0\sum_qV_{\mathbf w}(p,q)$;
\item[(iii)] the total capacity is at most $\rank\Cov(\ve)\le R$.
\end{enumerate}
\end{corollary}
\begin{proof}See Section~\mbox{S-II-E}.\end{proof}
The wireless reservoir is thus purely quadratic, the even counterpart of an ESN with an odd activation and unbiased input, which has almost no even-degree capacity~\cite{dambre2012information}. The delay spread sets its lag band (through $D$), the integrator its memory (through $\kappa$), and the transmitter the rest. A bias turns quadratic capacity into linear memory, and a nonlinear encoder raises the degree with respect to the raw sensor signal (to four for the envelope encoder of Section~\ref{sec:learning}).

\section{CSI-PROGRAMMED READOUT}
\label{sec:csi}
The wireless reservoir changes with every movement, so calibrating its readout with labelled data, as is usual for physical reservoirs~\cite{tanaka2019recent}, would need labels over the air in every coherence interval. A linear readout trained on energies pooled over realisations~\cite{zhang2026towards} fails too: for independent, zero-mean circular taps, $\E A_{\beta d}=0$ for $d\ge1$, so the pooled energies have no class-dependent mean beyond $\rho[0]$, which the AGC fixes (Section~\mbox{S-III-B}). Instead, pilots identify $\mA$, a known function of the channel (Lemma~\ref{thm:lift}), and the receiver programs its readout from this CSI.

\subsection{FROM CSI TO READOUT WEIGHTS}
Let the canonical (channel-independent) coordinates $\vth$ have task statistics $\E\vth=\vmu$ and $\Cov\vth=\mSig$, computed once from training data and stored at the AP; the receiver estimates $\vth$ by linear minimum mean-square error (LMMSE) estimation.
\begin{proposition}[CSI transport]
\label{thm:transport}
Let $\vth=\vrho$ (integrate-and-dump). Given an estimate $\Ah$ of the lifted operator and $\hat\sigma^2$, the plug-in LMMSE estimate of $\vth$ from $\ve$ in~\eqref{eq:liftA}, which is the LMMSE estimate when $\Ah=\mA$ and $\hat\sigma=\sigma$, is
\begin{align}
\tth&=\vmu+\mT(\Ah)\big(\ve-\Ah\vmu-\hat\sigma^2N_y\mathbf 1\big),\label{eq:transport}\\
\mT(\Ah)&=\mSig\Ah^{\!\top}\big(\Ah\mSig\Ah^{\!\top}+\mSig_\nu\big)^{-1},\nonumber\\
\mSig_\nu&=\diag\big(2\hat\sigma^2(\Ah\vmu)_++\hat\sigma^4N_y\big),\nonumber
\end{align}
where $(\cdot)_+$ is the positive part. For $\Ah=\mA$ and $\hat\sigma=\sigma$, $\mSig_\nu=\E\,\Cov(\vnu\mid\vth)$ exactly by Lemma~\ref{thm:lift}. Moreover:
\begin{enumerate}
\item[(i)] for a head $\mTh\phi(\tth)+\mathbf b$ on features $\phi$ that are affine in $\tth$ with Jacobian $\mathbf J_\phi$, the physical weights acting on the energies are
\begin{equation}
\begin{split}
\mW(\Ah)&=\mTh\,\mathbf J_\phi\,\mT(\Ah),\\
\mathbf b(\Ah)&=\mathbf b+\mTh\big(\phi(\vmu)-\mathbf J_\phi\mT(\Ah)(\Ah\vmu+\hat\sigma^2N_y\mathbf 1)\big),
\end{split}
\label{eq:W}
\end{equation}
a closed-form function of the CSI, so nothing is retrained when the channel changes. The normalised lags of Section~\ref{sec:learning} are such features when the AGC fixes $\tilde\rho[0]$;
\item[(ii)] if the CSI is exact, $\mA$ has full column rank on the support of $\vth-\vmu$ and $\sigma\to0$, then $\tth\to\vth$: the physical system computes the same function on every realisation. For $\mSig\succ\mathbf 0$ this is $\mT(\mA)\mA\to\mI$; when the AGC fixes $\rho[0]$, the first row of $\mT$ vanishes and $\tilde\rho[0]=\mu_0=\rho[0]$;
\item[(iii)] a component $\mathbf v^{\!\top}\vth$ with $\mA\mathbf v=\mathbf 0$ is replaced by its linear prediction from the computable components under the prior: as $\sigma\to0$, $\mathbf v^{\!\top}\tth\to\mathbf v^{\!\top}\vmu+\mathbf v^{\!\top}\mSig\mA^{\!\top}(\mA\mSig\mA^{\!\top})^{+}\mA(\vth-\vmu)$, which is the prior mean only when $\mathbf v^{\!\top}\mSig\mA^{\!\top}=\mathbf 0$;
\item[(iv)] with $\Ah=\mA+\bm\Delta$ and $\mT\Ah\approx\mI$, $\tth-\vth\approx-\mT\bm\Delta\vth+\mT\vnu$: the CSI error enters multiplied by the whole state, which is dominated by its mean;
\item[(v)] replacing $\mSig_\nu$ by $\mSig_\nu+\E[\bm\Delta(\mSig+\vmu\vmu^{\!\top})\bm\Delta^{\!\top}]$, computed from the error covariance of the CSI, gives the error-aware transport.
\end{enumerate}
\end{proposition}
\begin{proof}See Section~\mbox{S-II-F}.\end{proof}
For $R\ge D$ and exact CSI, the transport inverts the channel's mixing of the lags, a small linear map; it never recovers the carrier-phase waveform. For any integrator weights, the LMMSE estimate of the lags stays affine in the energies, so the head is reused unchanged (Section~\mbox{S-III-B}). Part (iv) makes plain transport fragile with few pilots; the remedy is to transmit a contrast.
\begin{proposition}[Reference contrast]
\label{prop:ref}
Let the transmitter send, once per block, $n_{\rm ref}$ reference bursts of the same length as the data burst, with stored mean lag vector $\vth_{\rm ref}$. Let the AP transport the contrast $\ve-\bar\ve_{\rm ref}=\mA(\vth-\vth_{\rm ref})+\vnu-\bar\vnu_{\rm ref}$ as $\tth=\vmu+\mT\big(\ve-\bar\ve_{\rm ref}-\Ah(\vmu-\vth_{\rm ref})\big)$, with $\mT$ computed from $(1+1/n_{\rm ref})\mSig_\nu$. Then (i) the noise floor cancels exactly; (ii) $\tth-\vth=(\mT\Ah-\mI)(\vth-\vmu)-\mT\bm\Delta(\vth-\vth_{\rm ref})+\mT(\vnu-\bar\vnu_{\rm ref})$, so for $\mT\Ah\approx\mI$ the CSI error contributes $\mT\,\E\big[\bm\Delta\big(\mSig+(\vmu-\vth_{\rm ref})(\vmu-\vth_{\rm ref})^{\!\top}\big)\bm\Delta^{\!\top}\big]\mT^{\!\top}$, and the term $\bm\Delta\vmu\vmu^{\!\top}\bm\Delta^{\!\top}$ of Proposition~\ref{thm:transport}(v) disappears for $\vth_{\rm ref}=\vmu$. Finally, (iii) for exact CSI, $\Cov(\vnu-\bar\vnu_{\rm ref})=\mSig_\nu+n_{\rm ref}^{-1}\diag\big(2\sigma^2\mA\vth_{\rm ref}+\sigma^4N_y\big)$, which equals $(1+1/n_{\rm ref})\mSig_\nu$ for $\vth_{\rm ref}=\vmu$, at the price of $n_{\rm ref}$ bursts per block.
\end{proposition}
\begin{proof}See Section~\mbox{S-II-G}.\end{proof}

\subsection{ENERGY-ONLY CSI ESTIMATION}
\label{sec:csi-eo}
Coherent pilots need a coherent receive chain and carrier recovery; energies alone suffice.
\begin{proposition}[Energy-only CSI]
\label{thm:lifted}
Let the transmitter send $Q\ge D$ known real pilot bursts of equal length $N_{\rm p}$ whose lag vectors form $\bm\Pi\in\R^{D\times Q}$ of rank $D$, and empty slots of the same duration $N_{\rm p}+D-1$ that measure the floor $\hat{\mathbf f}$, $\E\hat{\mathbf f}=\sigma^2(N_{\rm p}+D-1)\mathbf 1$. Then $\Ah=(\mathbf E_{\rm p}-\hat{\mathbf f}\mathbf 1^{\!\top})\bm\Pi^{+}$, where $\mathbf E_{\rm p}\in\R^{R\times Q}$ holds the pilot energies, is unbiased. All energies, of pilots and data, are invariant in distribution to any phase process $\phi_\beta[n]$ that multiplies the received samples of a branch and is independent of the noise (residual carrier frequency offset, receive-side phase noise). The same holds for transmit-side phase noise that is constant over the channel memory. A carrier offset $\epsilon$ at the transmitter replaces the taps by $h[\ell]e^{-j2\pi\epsilon\ell}$ for pilots and data alike, so $\Ah$ identifies the rotated operator. Finally, $\mA$ depends on $\mG_\beta$ only through the real part of its autocorrelation $\sum_iG_\beta[i]G^*_\beta[i+d]$. It is therefore invariant to a common phase, a delay, conjugation and conjugate time reversal of $\mG_\beta$, and to every other kernel with the same autocorrelation; these include all ambiguities of one-dimensional phase retrieval~\cite{shechtman2015phase}.
\end{proposition}
\begin{proof}See Section~\mbox{S-II-H}.\end{proof}
The receiver thus needs the lifted operator, never the channel. Unlike PhaseLift~\cite{candes2013phaselift}, it recovers the quadratic measurement operator rather than a signal, and unlike intensity-only wave control~\cite{delhougne2016intensity}, it needs no phase retrieval, because the operator is linear in the pilot lags. Transmitted-reference receivers~\cite{hoctor2002delayhopped}, filter-bank spectrum sensing~\cite{farhang2008filter} and covariance estimation from quadratic samples~\cite{chen2015exact} also read second-order statistics through quadratic detectors, but with designed, known kernels. In WiRC, the multipath draws the kernels, pilots identify $\mA$, and the receiver computes a task.

\subsection{CSI TRACKING AND COMPUTING DIVERSITY}
The drift of the reservoir must be tracked, and it can be exploited. For tracking, the AP runs a Kalman filter on the taps, the hidden state of the recurrence~\eqref{eq:ar1}, with LS pilots as measurements. Between pilots, the predicted tap mean and covariance give the conditional mean of $\mA$ and the error-aware term of Proposition~\ref{thm:transport}(v) (Section~\mbox{S-III-B}). Under Clarke fading, a Wiener predictor from the last few pilot estimates, matched to the tap correlation $J_0(2\pi f_DkT_B)$ at age $k$, is more accurate.

For exploitation, let a label be constant over $N_{\rm B}$ blocks, each with an independent observation $\vth_b=\mathbf m+\bm\xi_b$ of the episode signature $\mathbf m$, where $\E\mathbf m=\vmu$, $\Cov\mathbf m=\mSig_m\succ\mathbf 0$, $\Cov\bm\xi_b=\mSig_w$ and $\mSig=\mSig_m+\mSig_w$, and let $R<D$. The information-form LMMSE estimate fuses the blocks:
\begin{equation}
\begin{split}
\hat{\mathbf m}=\vmu&+\Big(\mSig_m^{-1}+\sum_b\Ah_b^{\!\top}\mathbf C_b^{-1}\Ah_b\Big)^{-1}\\
&\times\sum_b\Ah_b^{\!\top}\mathbf C_b^{-1}(\ve_b-\mathbf f_b-\Ah_b\vmu),
\end{split}
\label{eq:fuse}
\end{equation}
with $\mathbf C_b=\Ah_b\mSig_w\Ah_b^{\!\top}+\mSig_{\nu,b}$ and the noise floor $\mathbf f_b=\hat\sigma_b^2N_y\mathbf 1$ of block $b$; Section~\ref{sec:exp-evo}, where $\mSig_m$ is singular, uses $\mSig$ instead. Its Fisher information $\mathbf J=\sum_b\mA_b^{\!\top}\mathbf C_b^{-1}\mA_b$ has rank $\rank\mA\le\min(R,D)$ for a static channel and generically $\min(N_{\rm B}R,D)$ for an evolving one ($a<1$). Evolution creates no computation but supplies fresh random projections, and the same innovation ages the readout.

\begin{theorem}[Computing diversity and readout ageing]
\label{thm:evolution}
Under the Gauss--Markov model~\eqref{eq:ar1} with correlation $a$, write $\mA_b=\mA(\vh_b)$ and $\bm\Xi(\vh,\mathbf e)=\mA(\vh+\mathbf e)-\mA(\vh)-\mA(\mathbf e)$ (bilinear). Then:
\begin{enumerate}
\item[(i)] $\mA_{b+1}=a^2\mA_b+a\sqrt{1-a^2}\,\bm\Xi(\vh_b,\mathbf e_b)+(1-a^2)\mA(\mathbf e_b)$;
\item[(ii)] for any unit vector $\mathbf v$ orthogonal to the row space of $\mA_b$, the new information that block $b+1$ adds in direction $\mathbf v$ satisfies
\begin{equation*}
\begin{split}
&\E\big[\mathbf v^{\!\top}\mA_{b+1}^{\!\top}\mathbf C_{b+1}^{-1}\mA_{b+1}\mathbf v\,\big|\,\vh_b\big]\\
&\quad\le\frac{a^2(1-a^2)\,\E\|\bm\Xi\mathbf v\|^2+(1-a^2)^2\,\E\|\mA(\mathbf e)\mathbf v\|^2}{\sigma^4N_y},
\end{split}
\end{equation*}
which is of order $1-a^2$ as $a\to1$. Here $\bm\Xi=\bm\Xi(\vh_b,\mathbf e_b)$, $\mathbf e=\mathbf e_b$, and the expectations are over $\mathbf e_b$ for fixed $\vh_b$;
\item[(iii)] the Kalman prediction error of the taps $k$ blocks after a pilot update with posterior covariance $\mP_0$ is
\begin{equation*}
\begin{split}
\mP_k&=a^{2k}\mP_0+(1-a^{2k})\mSig_h\\
&=\mP_0+k(1-a^2)(\mSig_h-\mP_0)+O\big(k^2(1-a^2)^2\big).
\end{split}
\end{equation*}
\end{enumerate}
Hence, under~\eqref{eq:ar1}, $1-a^2\approx2\pi^2f_D^2T_B^2$ sets both the rate at which channel evolution supplies new computing directions and the rate at which a programmed readout ages.
\end{theorem}
\begin{proof}See Section~\mbox{S-II-I}.\end{proof}
A static channel ($a=1$) never adds directions; a fast one adds them quickly, but a readout programmed every $K$ blocks ages by $K(1-a^2)$. Under Clarke's model and for $2\pi f_DkT_B\ll1$, the decorrelation $1-J_0^2(2\pi f_DkT_B)\approx k^2(1-a^2)$ grows with the square of the age, about $k$ times faster than under~\eqref{eq:ar1}.

\section{LEARNING FRAMEWORK}
\label{sec:learning}

\begin{figure*}[!t]
\centering
\includegraphics[width=\textwidth]{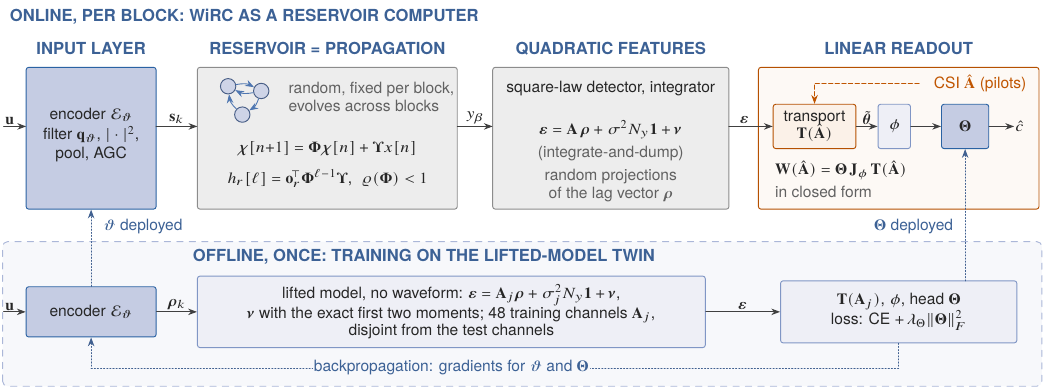}
\caption{WiRC as a reservoir computer. Online (top), the learned encoder is the input layer, propagation the reservoir and square-law detection the quadratic feature map (Lemma~\ref{thm:lift}); CSI programs the linear readout. Offline (bottom), Algorithm~\ref{alg:twin} trains the encoder and the head on the lifted-model twin.}
\label{fig:framework}
\end{figure*}

\subsection{ARCHITECTURE}
Each element of Fig.~\ref{fig:framework} follows from a result above.
\begin{enumerate}
\item[R1] \emph{Nonlinearity after mixing.} Only energy branches feed the readout; coherent samples are used at most for pilots (Proposition~\ref{thm:what}(a)).
\item[R2] \emph{Excite, do not invert.} The transmitter never pre-equalises (Proposition~\ref{thm:what}(c)); all channel processing happens in the readout.
\item[R3] \emph{Gain control per burst.} AGC removes the gain nuisance and fixes $\rho[0]$, so any information in the energies comes from the cross terms that the multipath computes (Proposition~\ref{thm:what}(b)).
\item[R4] \emph{Put the task where the channel computes.} The encoder places discriminative lags where the computing SNR $\gamma_d$ of Theorem~\ref{thm:capacity} is large.
\item[R5] \emph{Program, do not retrain.} The readout is $\mW(\Ah)=\mTh\,\mathbf J_\phi\,\mT(\Ah)$, with $\mathbf J_\phi$ the Jacobian of the features (constant when the AGC fixes $\tilde\rho_k[0]$), the reference contrast and the error-aware term (Propositions~\ref{thm:transport} and~\ref{prop:ref}). Energy-only CSI is used when there is no coherent chain or the carrier is not recovered (Proposition~\ref{thm:lifted}).
\item[R6] \emph{Track and fuse.} CSI is tracked across blocks; when labels change slowly and the array is small, blocks are fused with~\eqref{eq:fuse} (Theorem~\ref{thm:evolution}).
\item[R7] \emph{Train on a lifted-model twin.} Lemma~\ref{thm:lift} gives the exact first two moments of the energies, so the encoder and head are trained without waveform simulation, on a pool of training channels that excludes every test channel.
\end{enumerate}

\emph{Transmitter.} For raw sensor waveforms the encoder is a learned envelope analysis~\cite{randall2011rolling}:
\begin{equation}
\begin{split}
&\vs_0=\mathrm{agc}(\vu),\quad\bm\alpha=(\mathbf q_\vartheta*\vu)^{2},\\
&\vs_q=\mathrm{agc}\Big(\textstyle\sum_{\text{blocks of }q}\bm\alpha\Big),\quad q\in\{8,32\},
\end{split}
\label{eq:encoder}
\end{equation}
where the square is elementwise and $\mathbf q_\vartheta$ is a learned 8-tap band-select filter. The three bursts, the raw signal and two pooled squared envelopes, pass through a digital-to-analogue converter (DAC) and a linear power amplifier (PA). The channel computes their lags, i.e., short-time spectra of the signal and of its envelope at two time scales.

\emph{Receiver.} Algorithm~\ref{alg:rx} summarises the per-block procedure. The linear head acts on the normalised features $[\log\tilde\rho_k[0],\,\tilde\rho_k[d]/\tilde\rho_k[0]]$, standardised with twin statistics, of the first 25 of the $F=\max(25,\min(D,80))$ transported lags of each burst $k$.

\begin{algorithm}[!t]
\caption{WiRC receiver, per coherence block $b$}
\label{alg:rx}
\begin{algorithmic}[1]
\STATE \textbf{Input:} energies $\ve_k$; pilots; stored $(\vmu_k,\mSig_k,\vth_{{\rm ref},k})$; head $(\mTh,\mathbf b)$
\IF{block $b$ has pilots}
\STATE LS taps with Kalman update of $(\hat\vh,\mP)$, or energy-only $\Ah$ (Proposition~\ref{thm:lifted})
\ELSE
\STATE Kalman prediction $\hat\vh\leftarrow a\hat\vh$, $\mP\leftarrow a^2\mP+(1-a^2)\mSig_h$
\ENDIF
\STATE $\Ah\leftarrow\mA(\hat\vh)$ (LS pilots) or posterior mean (predicted taps); error-aware term from posterior draws
\STATE average the reference energies $\bar\ve_{{\rm ref},k}$ (if sent)
\STATE compute $\mT_k(\Ah)$ in $\mathcal O(R^3+R^2F+RF^2)$ and the offsets of~\eqref{eq:transport} or Proposition~\ref{prop:ref}
\FOR{each inference in the block}
\STATE $\tth_k\leftarrow$ transport of $\ve_k$; features $\phi(\tth_k)$
\STATE $\hat c\leftarrow\arg\max_c\,(\mTh\phi(\tth_k)+\mathbf b)_c$
\ENDFOR
\end{algorithmic}
\end{algorithm}

\subsection{TRAINING ON A LIFTED-MODEL TWIN}
Algorithm~\ref{alg:twin} backpropagates the cross-entropy (CE) through the head, the transport Jacobian $\mT_k\mA$, the lag map and the encoder (Section~\mbox{S-III-D}).

\begin{algorithm}[!t]
\caption{Twin training of the encoder $\vartheta$ and the head $(\mTh,\mathbf b)$}
\label{alg:twin}
\begin{algorithmic}[1]
\STATE draw 48 training channels $\{\mA_j,\sigma_j^2\}$
\FOR{iteration $t=1,\dots,t_{\max}$}
\IF{$t\bmod 250=1$}
\STATE recompute $(\vmu_k,\mSig_k)$ from the lags $\vrho_k(\vartheta)$, then $\mT_k(\mA_j)$
\ENDIF
\STATE sample a minibatch $(\vu,c)$ and a channel $j$
\STATE $\vrho_k\leftarrow$ lags of $\mathcal E_\vartheta(\vu)$; $\ve_k\leftarrow\mA_j\vrho_k+\sigma_j^2N_y\mathbf 1+\vnu$, $\vnu$ with the variance~\eqref{eq:liftvar}
\STATE $\tth_k\leftarrow$ transport~\eqref{eq:transport}
\STATE loss $\leftarrow\mathrm{CE}(\mTh\phi(\tth_k)+\mathbf b,c)+\lambda_\Theta\|\mTh\|_F^2$
\STATE Adam step~\cite{kingma2015adam} on $(\vartheta,\mTh,\mathbf b)$
\ENDFOR
\end{algorithmic}
\end{algorithm}

\subsection{RISK DECOMPOSITION FOR A FIXED ENCODER}
Reservoir computing fixes a fading-memory feature map and learns only a convex readout~\cite{gonon2020risk}. In WiRC, physics and the encoder supply the features and CSI the channel invariance, so, given the encoder, labels train only a linear head.
\begin{proposition}[Risk decomposition]
\label{prop:risk}
Fix the encoder. Let $\phi$ be $L_\phi$-Lipschitz on a set $\mathcal K$ that contains $\vth$ and $\tth$ almost surely, let $\bar\phi=(\phi,1)$ satisfy $\|\bar\phi(\vth)\|\le B_\phi$ and let the head $\bar\mTh=[\mTh\;\mathbf b]$ satisfy $\|\bar\mTh\|_F\le B_\Theta$. Let the loss be $L_\ell$-Lipschitz in the logits (Euclidean norm) with values in $[0,M_\ell]$ on exact coordinates; for cross-entropy, $L_\ell=\sqrt2$ and $M_\ell=\log n_{\rm cls}+2B_\Theta B_\phi$ with $n_{\rm cls}$ classes. (For the features of Section~\ref{sec:learning}, the first row of $\mSig$ is zero because the AGC fixes $\rho_k[0]=N_k$, so the first row of $\mT(\Ah)$ vanishes for every $\Ah$ and $\tilde\rho_k[0]=N_k$. Hence $\phi$ is affine with $L_\phi=\max_kN_k^{-1}$, and $|\rho_k[d]|\le\rho_k[0]$.) For any channel distribution,
\begin{equation}
\begin{split}
R_{\rm air}(\bar\mTh)&\le R_{\rm dig}(\bar\mTh)+L_\ell\,B_\Theta\,L_\phi\,\E\|\tth-\vth\|,\\
\E\|\tth-\vth\|&\le\E_{\mA}\sqrt{\tr\mSig_{\vth\mid\ve}(\mA)},
\end{split}
\label{eq:risk}
\end{equation}
where $R_{\rm dig}$ is the risk on exact canonical coordinates and $\mSig_{\vth\mid\ve}$ is the LMMSE error covariance of Proposition~\ref{thm:transport}, which the receiver can compute from its CSI. This covariance is that of the plain transport~\eqref{eq:transport}; with the reference contrast, use the noise covariance of Proposition~\ref{prop:ref}(iii). With $n_{\rm lab}$ independent labelled examples on exact canonical coordinates, with probability at least $1-\delta$, uniformly over all such heads,
\begin{equation}
\begin{split}
R_{\rm dig}(\bar\mTh)\le\hat R_{\rm dig}(\bar\mTh)&+2\sqrt2\,L_\ell\,B_\Theta\,B_\phi\sqrt{n_{\rm cls}/n_{\rm lab}}\\
&+3M_\ell\sqrt{\log(2/\delta)/(2n_{\rm lab})}.
\end{split}
\label{eq:rademacher}
\end{equation}
\end{proposition}
\begin{proof}See Section~\mbox{S-II-J}.\end{proof}
The channel enters only through the label-free transport term, and the complexity of the head does not depend on the channel, the burst length or the $2N_rL$ physical weights. If $\bar\phi$ is Lipschitz in the $p=8$ encoder taps, learning them from the same labels adds a term of order $M_\ell\sqrt{p\log n_{\rm lab}/n_{\rm lab}}$ to~\eqref{eq:rademacher}; the bound assumes independent labelled bursts, and streaming inputs are left open (Section~\mbox{S-III-D}). WiRC should thus need far fewer labels than models that learn features from raw waveforms, and about as many as digital models with the same front end (Section~\ref{sec:exp}).

\section{COMPUTATIONAL AND COMMUNICATION COSTS}
\label{sec:cost}
All counts use the nominal parameters of Table~S1.

\subsection{RESOURCE REQUIREMENTS OF WiRC}
\label{sec:cost-wirc}
\emph{Sensor.} The encoder filters, squares and pools the 2048-sample snippet with \rCTxEo{} multiply--accumulate operations (MACs) per inference. The channel and the detectors compute the $R=32$ branch energies; digitally, this would take \rVirtMacs{} MACs by direct convolution, or \rVirtMacsLags{} from the 75 lags.

\emph{Access point.} An inference needs $3R$ conversions and $\mathcal O(RF)$ operations per burst for the transport and the head, plus its share of the per-block pilots, references, CSI estimate and transport solve (Algorithm~\ref{alg:rx}). This totals \rCAdcEo{} conversions and \rCMacEo{} MACs with energy-only CSI, and \rCAdcLs{} and \rCMacLs{} with LS CSI.

\emph{Airtime.} An inference occupies $T_{\rm inf}=\rChipsInf$ chips, the three encoded bursts with guards. With $n_{\rm ref}$ reference bursts and $n_{\rm inf}$ inferences per block, energy-only CSI with $Q$ pilot slots and 8 noise-floor slots of $2F+D-1$ symbols costs the overhead
\begin{equation}
\frac{(Q+8)(2F+D-1)M+n_{\rm ref}T_{\rm inf}}{n_{\rm inf}T_{\rm inf}},
\label{eq:overhead}
\end{equation}
and LS CSI costs $(N_{\rm LS}+L-1+n_{\rm ref}T_{\rm inf})/(n_{\rm inf}T_{\rm inf})$. For 30 inferences and one reference, this is \rOvhLs\,\% with LS pilots and \rOvhEo\,\% with $Q=400$ energy-only pilots. Both fall as $1/n_{\rm inf}$, which the Doppler frequency limits (Section~\ref{sec:exp-evo}); the energy-only overhead grows with the delay spread (Section~\mbox{S-III-E}).

\begin{table*}[!t]
\caption{Ways to deliver one inference of the simulated-vibration task to the access point (AP): 30 inferences per block, one reference burst and 20\,dB SNR per sample, with pilots and references amortised over the block. Channel uses: complex samples at 15.36\,MS/s. Front end: E, energy-detection branches; IQ, coherent I/Q chains; W, band-pass windows with energy detectors. Energies use the model of Section~\mbox{S-III-E}. $^\dagger$I/Q sampling during the LS pilots only. Section~\ref{sec:exp-cost} reports the accuracy of each scheme but the last.}
\label{tab:resources}
\centering
\scriptsize
\setlength{\tabcolsep}{3.2pt}
\begin{tabular}{@{}lrrlrrr@{\hskip 8pt}rrrrr@{}}
\toprule
 & & & & & & & \multicolumn{5}{c}{Energy per inference (\textmu J)}\\
\cmidrule(l){8-12}
Scheme & \begin{tabular}[b]{@{}c@{}}Channel\\uses\end{tabular} & \begin{tabular}[b]{@{}c@{}}AP\\antennas\end{tabular} & \begin{tabular}[b]{@{}l@{}}AP front\\end\end{tabular} & \begin{tabular}[b]{@{}c@{}}Sensor\\MACs\end{tabular} & \begin{tabular}[b]{@{}c@{}}AP ADC\\conversions\end{tabular} & \begin{tabular}[b]{@{}c@{}}AP\\MACs\end{tabular} & \begin{tabular}[b]{@{}c@{}}Sensor\\radio\end{tabular} & \begin{tabular}[b]{@{}c@{}}Sensor\\compute\end{tabular} & \begin{tabular}[b]{@{}c@{}}AP\\RF\end{tabular} & \begin{tabular}[b]{@{}c@{}}AP\\digital\end{tabular} & Total\\
\midrule
WiRC, energy-only CSI & 7\,055 & 16 & 32 E & 23\,168 & 534 & 23\,811 & 4.6 & 0.11 & 22.0 & 0.11 & 26.9\\
WiRC, LS CSI & 5\,061 & 16 & 32 E${}+{}$16 IQ$^\dagger$ & 23\,168 & 695 & 113\,572 & 3.3 & 0.11 & 16.0 & 0.53 & 19.9\\
WiRC, envelope bursts, LS & 779 & 16 & 32 E${}+{}$16 IQ$^\dagger$ & 23\,168 & 662 & 93\,191 & 0.51 & 0.11 & 2.6 & 0.43 & 3.7\\
WiRC, $M=1$, 32 antennas, LS & 2\,611 & 32 & 32 E${}+{}$32 IQ$^\dagger$ & 23\,168 & 1\,292 & 312\,612 & 1.7 & 0.11 & 16.7 & 1.5 & 20.0\\
WiRC, $M=1$, 32 antennas, envelope, LS & 446 & 32 & 32 E${}+{}$32 IQ$^\dagger$ & 23\,168 & 1\,259 & 243\,361 & 0.29 & 0.11 & 3.2 & 1.1 & 4.7\\
filter bank, one antenna, LS & 5\,254 & 1 & 32 W${}+{}$1 IQ$^\dagger$ & 23\,168 & 136 & 282\,660 & 3.4 & 0.11 & 1.7 & 1.3 & 6.5\\
\midrule
coherent analogue link & 4\,899 & 1 & 1 IQ & 23\,168 & 9\,797 & 521\,679 & 3.2 & 0.11 & 3.2 & 2.5 & 9.0\\
digital lags & 664 & 1 & 1 IQ & 82\,368 & 1\,328 & 122\,384 & 0.43 & 0.38 & 0.43 & 0.58 & 1.8\\
digital label & 68 & 1 & 1 IQ & 82\,896 & 136 & 4\,608 & 0.04 & 0.38 & 0.04 & 0.02 & 0.49\\
\midrule
flat channel, lag-multiplexed & 60\,117 & 1 & 1 E & 82\,368 & 75 & 528 & 39.1 & 0.38 & 11.7 & $<$0.01 & 51.3\\
\bottomrule
\end{tabular}
\end{table*}

\subsection{COMPARISON WITH ALTERNATIVE RECEIVERS}
\label{sec:cost-comp}
Table~\ref{tab:resources} compares ten ways of delivering one inference: five WiRC variants, a one-antenna filter bank with $R=32$ designed spectral windows, a coherent analogue link, two digital links and an energy detector without multipath, which needs one burst per lag. The digital links send the 75 lags or the label with rate-$1/2$ coded quadrature phase-shift keying (QPSK). Section~\mbox{S-III-E} details the schemes and the energy model; all schemes have the same transmitter efficiency, which for WiRC requires the clip-aware encoder of Section~\ref{sec:exp-robust}.

\emph{Conversion and digital-processing requirements.} With energy-only CSI, the AP needs no coherent chain or carrier recovery. It needs \rAdcGainLags{} and \rMacGainLags{} times fewer conversions and MACs than the digital-lag receiver and \rAdcGainCoh{} and \rMacGainCoh{} times fewer than the coherent analogue link, but \rAdcLossLabel{} and \rMacLossLabel{} times more than the label receiver. The sensor needs \rTxMacRatio{} times fewer MACs than one that computes the lags. The energy detector without multipath needs \rAirRatioMux{} times the airtime of WiRC with energy-only CSI.

\emph{Airtime and total energy.} WiRC takes \rCCuLs{} channel uses per inference with LS CSI and \rCCuEo{} with energy-only CSI, \rAirRatioLs{} to \rAirRatioEo{} times the \rCCuLags{} of the digital lags. The longer radio time costs the sensor \rTxRadioExtraLo--\rTxRadioExtraHi\,\textmu J per inference, against \rTxCompSaved\,\textmu J of computation saved. WiRC uses \rCEtotLs\,\textmu J with LS CSI and \rCEtotEo\,\textmu J with energy-only CSI, mostly in the front ends of its 16 antennas, \rERatioLsLags{} to \rERatioEoLags{} times the \rCEtotLags\,\textmu J of the digital lags; the label takes \rCEtotLabel\,\textmu J. At this operating point WiRC therefore does not save energy; Section~\ref{sec:disc} discusses possible routes to reducing its airtime and front-end energy.

\section{SIMULATION RESULTS}
\label{sec:exp}

\subsection{SIMULATION SETUP}
\label{sec:exp-setup}
\emph{Task and data.} A vibration sensor sends a snippet of 2048 samples to the AP, which classifies the state of the machine. Simulated data from a physical rotor--bearing model~\cite{mcfadden1984model} have six states and strong nuisance variation. The recorded CWRU bearing data~\cite{cwru_bearing} have ten states; we use them with a time split and with an unseen motor load (training on 0--2\,hp, testing on 3\,hp). Section~\mbox{S-IV-B} describes both data sets; after a low-pass filter that removes a decimation artefact of the CWRU normal class, WiRC still reaches \rLpCwLs{} and \rLpCxLs\,\%.

\emph{Channel and receiver.} Every test block draws a new 3GPP TDL-C channel~\cite{3gpp38901} with a delay spread of 300\,ns that was never seen in training. ``Unseen'' thus means a new realisation of the training model; Section~\ref{sec:exp-robust} tests other models. The chip rate is 15.36\,MS/s and the SNR per sample 20\,dB; the AP has $N_r=16$ independent receive antennas and $M=2$ chips per symbol ($R=32$ branches). These settings form the nominal configuration. A chip-rate baseband simulation computes the energies sample by sample from chip spreading, band-limited multipath, noise, square-law detection and integration, so the noise statistics, the CSI estimation and the transport are tested rather than assumed.

In each block, the AP receives $N_{\rm LS}=512$ QPSK LS pilot chips, or $Q=400$ energy-only pilot bursts, and one reference burst, programs its readout with Algorithm~\ref{alg:rx} and serves 30 inferences. The channel is static within the block (A7) unless stated otherwise. For each of the three encoder bursts, the reference is that burst of a training snippet drawn once at random, a different snippet for each; together they form the stored reference burst, used in every experiment (Section~\ref{sec:exp-cost}). Table~S1 lists all parameters.

\begin{figure*}[!t]
\centering
\includegraphics[width=\textwidth]{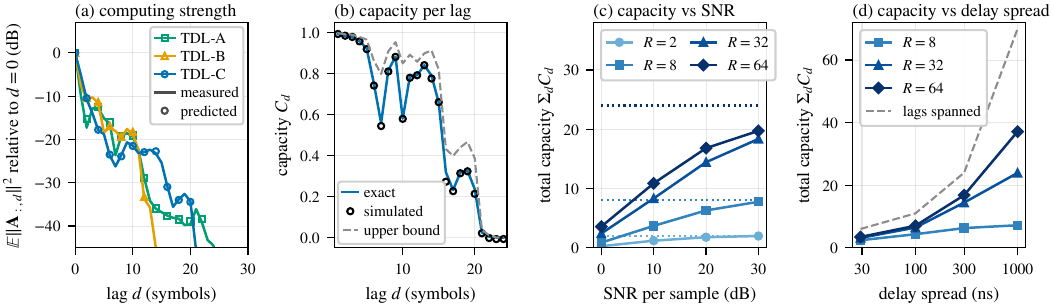}
\caption{Theory versus simulation. (a) Lag strength $\E\|\mA_{:,d}\|^2$ relative to $d=0$ at 300\,ns: measured over 60 channels (lines) and predicted by Proposition~\ref{thm:what}(e) (markers). (b) Per-lag capacity of one TDL-C channel ($R=32$, 20\,dB): Theorem~\ref{thm:capacity} for $N\gg D$ (line), affine readout fitted to chip-rate simulations (circles) and the bound $\gamma_d/(1+\gamma_d)$ (dashed). (c) Total capacity against SNR, mean over 24 channels; dotted: $\rank\mA_1$. (d) Total capacity against delay spread at 20\,dB; dashed: $D-1$.}
\label{fig:theory}
\end{figure*}

\emph{Training and statistics.} The encoder and the head are trained once with Algorithm~\ref{alg:twin} on 48 TDL-C channels disjoint from the test channels. The main results use five training seeds on 60 test channels with 30 inferences each. The sweeps use three seeds on another 30 channels (the sweep channels), on which the nominal configuration reaches \rSwDsThreeHundredLs\,\% (\rRefSelSweepLs\,\% with the reference bursts selected in Section~\ref{sec:exp-cost}). We average the accuracy of each channel over the seeds and report the mean and a 95\,\% $t$-interval over channels. Variants share the channels, the snippets and, where they differ only in the CSI or the readout, the data noise, so differences are paired per channel (Section~\mbox{S-V}).

\emph{Baselines.} The digital baselines receive the raw snippet through an ideal coherent link, so they bound a conventional estimate--equalise--infer pipeline. They are envelope analysis with fast Fourier transform (FFT) features, a multilayer perceptron (MLP), a convolutional neural network (CNN), gated recurrent unit (GRU) and long short-term memory (LSTM) networks and a Transformer. The digital reservoirs ESN~\cite{jaeger2001echo} and NG-RC~\cite{gauthier2021next} complete the set. Further variants give them WiRC's learned front end or tune their learning rate and width on a validation split. All are trained on the labelled subsets that WiRC uses (Section~\mbox{S-IV-C}).

\subsection{VALIDATION OF THE THEORY}
\label{sec:exp-theory}
The chip-rate simulator and the lifted model, which both implement~\eqref{eq:poly}, agree to machine precision (relative error below $7\times10^{-16}$ for TDL-A, TDL-B and TDL-C, $M\in\{1,2,4\}$ and both integrators). The lag strength follows the power--delay-profile autocorrelation of Proposition~\ref{thm:what}(e) (Fig.~\ref{fig:theory}(a)), with a root-mean-square deviation of 0.3, 0.4 and 0.8\,dB for TDL-C, TDL-B and TDL-A over the lags within 30\,dB of $d=0$.

An affine readout fitted by least squares to 4000 chip-rate simulations of random bursts reaches the capacity~\eqref{eq:capacity} to within \rCapFitErr{} at every lag, and the bound of Theorem~\ref{thm:capacity}(iii) is tight where the capacity is high (Fig.~\ref{fig:theory}(b)). The channel has $\rank\mA_1=\rRankAOne$ but a total capacity of only \rCapOne: the remaining directions are buried in detector noise. Capacity grows with the number of branches, the SNR and the delay spread, and stays below $\rank\mA_1$ (Fig.~\ref{fig:theory}(c), (d)). At 20\,dB, $R=32$ branches compute \rCapThirty, \rCapHundred, \rCapThreeHundred{} and \rCapThousand{} lags at 30, 100, 300 and 1000\,ns, where the response spans $D-1=\rDmThirty$, \rDmHundred, \rDmThreeHundred{} and \rDmThousand{} lags. In streaming operation the reservoir is purely second order: all \rSigWircTotal{} units of its information processing capacity up to degree three are quadratic and confined to lag differences below $D$, as Corollary~\ref{cor:ipc} predicts (Fig.~S1).

\begin{table}[!t]
\caption{Accuracy (\%) on unseen channels. Over the air: mean and 95\,\% $t$-interval over 60 test channels, averaged over 5 training seeds; pooled and per-channel readouts: 30 of these channels, seed-0 encoder. Without a channel: mean$\pm$standard deviation over seeds. Sim.: simulated vibration; CWRU-T, CWRU-L: time split, unseen load. Chance: 16.7 and 10\,\%. $^\ast$Ideal link, all labels.}
\label{tab:main}
\centering
\scriptsize
\setlength{\tabcolsep}{4pt}
\begin{tabular}{@{}lrrr@{}}
\toprule
System & \multicolumn{1}{c}{Sim.} & \multicolumn{1}{c}{CWRU-T} & \multicolumn{1}{c}{CWRU-L}\\
\midrule
\multicolumn{4}{@{}l}{\emph{WiRC (head trained once, no labels over the air)}}\\
LS CSI & 95.0$\pm$0.9 & 99.2$\pm$0.4 & 99.3$\pm$0.3\\
\quad perfect CSI & 95.5$\pm$0.8 & 99.4$\pm$0.3 & 99.4$\pm$0.2\\
\quad energy-only CSI & 95.0$\pm$0.8 & 98.8$\pm$0.5 & 99.5$\pm$0.3\\
\quad no reference burst & 91.3$\pm$1.5 & 99.3$\pm$0.4 & 98.7$\pm$0.5\\
\quad 128 pilot chips & 93.1$\pm$1.2 & 97.5$\pm$1.0 & 97.9$\pm$0.9\\
\quad 128 pilot chips, plain transport & 78.2$\pm$2.6 & 84.9$\pm$3.1 & 81.7$\pm$3.6\\
\quad first-difference encoder & 92.5$\pm$1.2 & \multicolumn{1}{c}{--} & \multicolumn{1}{c}{--}\\
\quad no encoder filter & 83.5$\pm$1.3 & \multicolumn{1}{c}{--} & \multicolumn{1}{c}{--}\\
\midrule
\multicolumn{4}{@{}l}{\emph{Controls: one ingredient removed}}\\
flat channel & 18.7$\pm$1.7 & 9.7$\pm$1.3 & 10.2$\pm$1.1\\
identity channel & 18.6$\pm$1.7 & 10.2$\pm$1.4 & 10.0$\pm$0.9\\
CSI of another channel & 15.2$\pm$3.7 & 16.8$\pm$3.4 & 11.7$\pm$3.5\\
pooled logistic, no CSI & 30.8$\pm$4.9 & 14.8$\pm$3.2 & 13.3$\pm$3.6\\
pooled MLP, no CSI & 67.6$\pm$3.2 & 72.6$\pm$4.6 & 70.0$\pm$3.2\\
linear readout of bursts$^\ast$ & 29.0$\pm$0.5 & \multicolumn{1}{c}{--} & 10.4$\pm$0.7\\
\midrule
\multicolumn{4}{@{}l}{\emph{Readout trained per channel on $N_{\rm lab}$ labels}}\\
120 labels & 89.3$\pm$2.1 & 98.0$\pm$0.8 & 95.3$\pm$1.4\\
600 labels & 93.9$\pm$1.2 & 99.3$\pm$0.5 & 98.0$\pm$0.9\\
1800 labels & 94.7$\pm$1.6 & 99.2$\pm$0.5 & 98.6$\pm$0.8\\
\midrule
\multicolumn{4}{@{}l}{\emph{Digital, no channel$^\ast$}}\\
same model on exact lags & 96.0$\pm$0.3 & 99.6$\pm$0.1 & 99.8$\pm$0.2\\
CNN & 84.8$\pm$0.7 & 100.0$\pm$0.0 & 99.1$\pm$0.9\\
GRU & 61.7$\pm$1.1 & 96.6$\pm$0.1 & 89.0$\pm$3.7\\
LSTM & 58.7$\pm$1.4 & 96.7$\pm$0.9 & 89.2$\pm$2.8\\
Transformer & 60.8$\pm$0.7 & 98.9$\pm$0.4 & 93.5$\pm$5.6\\
ESN (200 units) & 66.4$\pm$0.3 & 98.3$\pm$0.0 & 87.4$\pm$1.6\\
NG-RC (raw lags) & 63.2$\pm$0.0 & 99.6$\pm$0.0 & 90.5$\pm$0.0\\
envelope analysis (FFT) & 92.7$\pm$0.0 & 100.0$\pm$0.0 & 99.8$\pm$0.0\\
MLP (raw) & 49.8$\pm$0.8 & \multicolumn{1}{c}{--} & 26.7$\pm$1.4\\
\bottomrule
\end{tabular}
\end{table}

\subsection{CLASSIFICATION ON UNSEEN CHANNELS}
\label{sec:exp-main}
With LS CSI and one reference burst (Table~\ref{tab:main}), WiRC classifies the simulated data with \rVibLs\,\% accuracy ($\pm$\rVibLsCi) and the CWRU data with \rCwLs\,\% (time split) and \rCxLs\,\% (unseen load). The same encoder and head on exact digital lags reach \rVibTwin, \rCwTwin{} and \rCxTwin\,\%: the physical reservoir, with its random weights, detector noise and estimated CSI, costs up to about \rVibTwinMinusLs{} point. A reference burst drawn at random from 16 training bursts gives \rRefOneMainMeanLs\,\% on average with LS CSI, and one selected on validation channels \rRefSelLs\,\% (Section~\ref{sec:exp-cost}). Perfect CSI adds \rVibPerfectMinusLs{} points ($\pm$\rVibPerfectMinusLsCi, paired). With the ideal detector of (A2), energy-only CSI, which needs neither a coherent receive chain nor carrier recovery, is as accurate as LS CSI (paired differences \rVibEoMinusLs$\pm$\rVibEoMinusLsCi, \rCwEoMinusLs$\pm$\rCwEoMinusLsCi{} and \rCxEoMinusLs$\pm$\rCxEoMinusLsCi{} points).

The ablations confirm the design rules of Section~\ref{sec:learning}. With 128 pilot chips, the error-aware transport with the reference contrast reaches \rVibPshort\,\% against \rVibPplain\,\% for the plain transport, as Propositions~\ref{thm:transport}(iv) and~\ref{prop:ref} predict. With 512 chips, dropping the reference burst costs \rVibLsMinusNoref{} points ($\pm$\rVibLsMinusNorefCi), and a fixed first-difference filter or no filter in place of the learned encoder gives \rVibEncFixed{} or \rVibEncNone\,\%.

The controls each remove one ingredient. Under the AGC-normalised, integrate-and-dump model, a single-tap channel provides no discriminative lag features: a flat or identity channel gives \rVibFlat{} and \rVibIdent\,\% on the simulated data (chance: 16.7\,\%) and about 10\,\% on CWRU (Proposition~\ref{thm:what}(b)). With CSI of an independent channel, accuracy falls to \rVibIndep, \rCwIndep{} and \rCxIndep\,\%: the reservoir is useful only through its CSI. A logistic readout of the transmitted bursts, trained with all labels over an ideal link, gives \rVibFeLinAll\,\% on the simulated data and \rCxFeLinAll\,\% on the unseen load. Coherent linear processing followed by a linear readout remains in the same hypothesis class (Proposition~\ref{thm:what}(a)); this structural restriction does not make the measured baseline accuracy a universal upper bound. Without CSI, a logistic readout of the log energies pooled over 48 channels reaches only \rVibPoolLin, \rCwPoolLin{} and \rCxPoolLin\,\%. An MLP on permutation-invariant statistics of the reference-contrasted energies, trained on the same data, exploits their class-dependent higher moments and reaches \rVibPoolMlp, \rCwPoolMlp{} and \rCxPoolMlp\,\%, still \rPoolGapMin--\rPoolGapMax{} points below WiRC.

A logistic readout of the energies trained on the test channel needs $N_{\rm lab}=600$ labelled snippets to match WiRC (paired difference \rVibLsMinusLabSixHundred$\pm$\rVibLsMinusLabSixHundredCi{} points). These labels would be needed again in every coherence interval.

\begin{figure*}[!t]
\centering
\includegraphics[width=\textwidth]{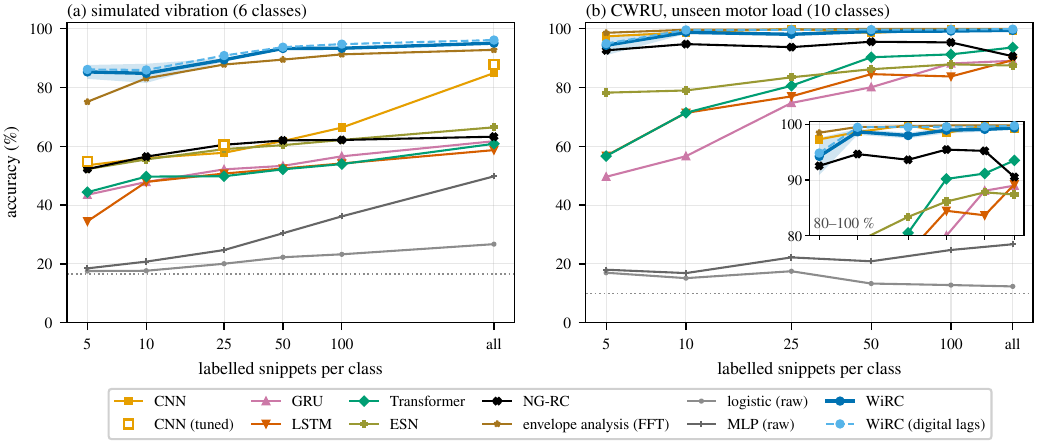}
\caption{Label efficiency: accuracy against labelled snippets per class (``all'': 600 per class in (a), 171 on average in (b)). (a) Simulated vibration data. (b) CWRU data, unseen motor load (inset: 80--100\,\%). WiRC runs over unseen channels with LS CSI (band: $\pm$ one standard deviation over 3 seeds); the digital baselines see the clean snippet through an ideal link. Hollow squares: tuned CNN. Dotted: chance.}
\label{fig:sample_eff}
\end{figure*}

\subsection{LABEL EFFICIENCY}
\label{sec:exp-labels}
Fig.~\ref{fig:sample_eff} compares WiRC with the digital baselines under equal label budgets; WiRC is evaluated over unseen channels, whereas the baselines see the clean snippet. On the simulated data, WiRC reaches \rVibWircBudgetNFive\,\% with five labelled snippets per class, within \rVibMaxGapDig{} points of the same model on exact lags at every budget. At this budget, the envelope analysis reaches \rVibBaseFftNFive\,\%, the learned models \rVibBaseLstmNFive--\rVibBaseCnnNFive\,\% (\rVibTunedCnnNFive\,\% for the tuned CNN) and both digital reservoirs \rVibBaseEsnNFive\,\%. With all labels, the recurrent and attention models, in our configurations, stay between \rVibRecMin{} and \rVibRecMax\,\%, tuned or not. On CWRU, several models with suitable front ends achieve high accuracy; on the unseen load, WiRC comes within \rCxBestGapMax{} points of the strongest digital model at every budget and within \rCxBestGapTenOn{} points from ten labels per class on.

Giving every model WiRC's learned front end locates the source of this efficiency (Table~S2). NG-RC on the encoded bursts, a linear head on their quadratic lag features, is as label-efficient as WiRC (\rVibFeNgrcNFive\,\% at five labels per class). The untuned ESN, CNN, GRU and Transformer, given one or two of the bursts, need many more labels. The efficiency thus comes from the learned front end with quadratic lag features and a linear head (Proposition~\ref{prop:risk}), the structure that Lemma~\ref{thm:lift} says the channel computes.

\subsection{TRACKING, DRIFT AND DIVERSITY}
\label{sec:exp-evo}
\begin{figure*}[!t]
\centering
\includegraphics[width=\textwidth]{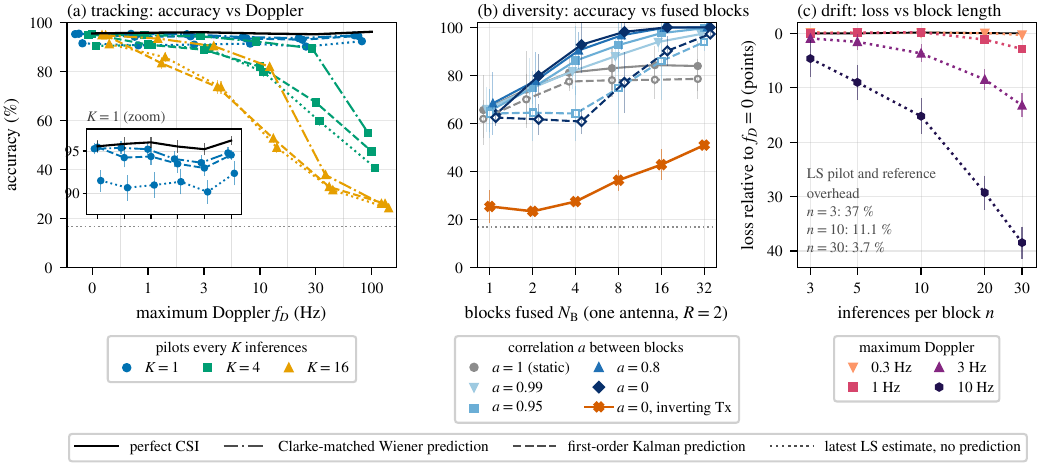}
\caption{CSI evolution. Lines: perfect CSI (solid), Wiener prediction (dash-dot), Kalman prediction (dashed), latest LS estimate (dotted). (a) Tracking: LS pilots every $K$ inferences, 1\,ms apart, no reference burst. (b) Diversity: one antenna fuses $N_{\mathrm{B}}$ blocks with correlation $a$; perfect (filled) or Kalman-predicted CSI (open); vermilion: channel-inverting transmitter. (c) Drift within a block, LS pilots, fully Doppler-spread channel (Section~\mbox{S-V-D}): loss of $n$-inference blocks relative to a static channel. Mean and 95\,\% $t$-intervals.}
\label{fig:evolution}
\end{figure*}

\emph{Tracking.} In Fig.~\ref{fig:evolution}(a), the reservoir drifts under Clarke's model~\cite{clarke1968statistical} while the sensor sends one inference per millisecond without a reference burst. With perfect CSI, accuracy is \rTrkPerfectFdThirty--\rTrkPerfectFdHundred\,\% at every Doppler frequency: accurate channel knowledge preserves classification performance across the tested Doppler frequencies, without accounting for the cost of obtaining that knowledge. With a pilot at every inference ($K=1$), the predicted readouts stay within \rTrkKOneMaxGap{} points of perfect CSI up to $f_D=100$\,Hz. With sparser pilots, the loss grows with the product of the Doppler frequency and the age of the CSI, and the predictor matters. With $K=4$, the Clarke-matched Wiener predictor holds \rTrkWienerKFourFdTen\,\% at 10\,Hz and \rTrkWienerKFourFdThirty\,\% at 30\,Hz, against \rTrkKalmanKFourFdTen{} and \rTrkKalmanKFourFdThirty\,\% for the first-order Kalman predictor and \rTrkStaleKFourFdTen{} and \rTrkStaleKFourFdThirty\,\% for the latest LS estimate. Once the age is a sizeable fraction of the coherence time, no predictor replaces pilots ($K=16$ at 30\,Hz: at most \rTrkKSixteenFdThirtyMax\,\%), so the pilot rate must scale with $f_D$. A pilot with every inference adds \rOvhLsPerInf\,\% airtime and multiplies the digital operations of the AP by about \rMacRatioPilotPerInf{} (Section~\mbox{S-V-D}). At 2.4\,GHz, $f_D=10$\,Hz corresponds to a terminal moving at 1.25\,m/s.

\emph{Drift within a block.} When the channel drifts within the block (Fig.~\ref{fig:evolution}(c)), LS CSI with 30 inferences per block stays within one point of the static channel up to $f_D=\rDrTolNuOne$\,Hz if the channel is fully Doppler-spread. It tolerates \rDrTolNuPtOne\,Hz if only a tenth of the scattered power is Doppler-spread, as on a fixed link with movement nearby (a temporal Rician factor of 9.5\,dB); measured factors average 12.3\,dB in factories~\cite{tanghe2008industrial}. Shorter blocks, pilots with every inference or a reference burst repeated every ten inferences extend this at a cost in airtime (Section~\mbox{S-V-D}). The repeated reference raises the \rDrTolNuOne\,Hz tolerance to about \rRefTolKTen\,Hz at \rOvhLsRefKTen\,\% (LS) or \rOvhEoRefKTen\,\% (energy-only) pilot and reference airtime.

\emph{Diversity.} Fig.~\ref{fig:evolution}(b) uses a single antenna, so $R=2$ branches serve $D=25$ lags, and one block yields \rDivBOneMin--\rDivBOneMax\,\% with perfect CSI. Blocks of a static channel fused with~\eqref{eq:fuse} only average noise and saturate at \rDivPerfectAOneBThirtyTwo\,\%. An evolving channel supplies new projections: with perfect CSI, 32 blocks reach \rDivPerfectAPtNineNineBThirtyTwo\,\% for $a=0.99$ and \rDivPerfectAZeroBThirtyTwo\,\% for $a=0$, with a gain per block that grows with $1-a^2$, consistent with Theorem~\ref{thm:evolution}(ii). With Kalman-tracked CSI and pilots every fourth block, 32 blocks reach \rDivKalmanAPtNineFiveBThirtyTwo\,\% at $a=0.95$ and \rDivKalmanAZeroBThirtyTwo\,\% at $a=0$, against \rDivKalmanAOneBThirtyTwo\,\% for a static channel: diversity and ageing trade off through the same innovation. A transmitter that inverts the channel, as coherent over-the-air computation does, deletes most of the reservoir (Proposition~\ref{thm:what}(c)). With perfect channel knowledge it reaches \rDivInvertAZeroBThirtyTwo\,\% after 32 independent blocks, against \rDivPerfectAZeroBThirtyTwo\,\% without inversion.

\begin{figure*}[!t]
\centering
\includegraphics[width=\textwidth]{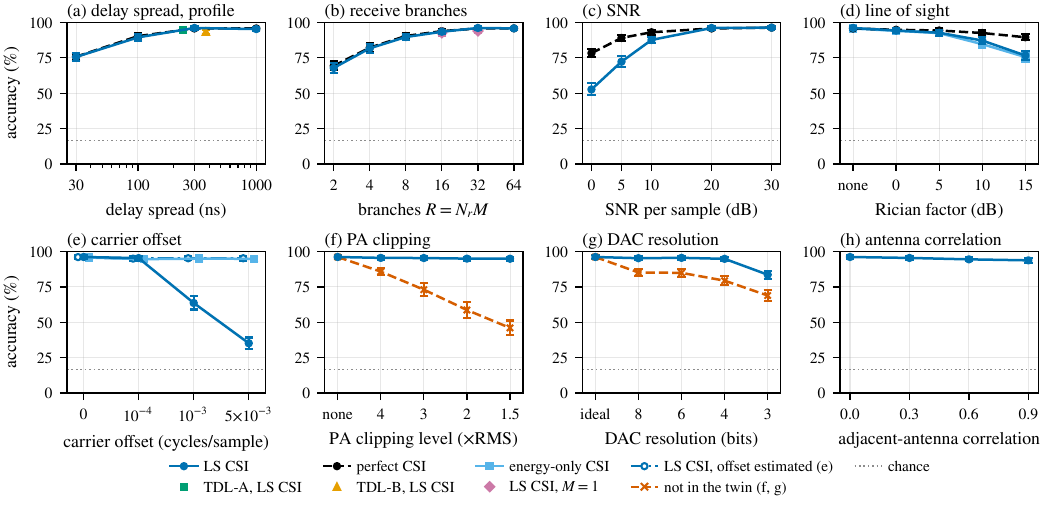}
\caption{Robustness to propagation and transmitter conditions (simulated data; 3 seeds; mean and 95\,\% $t$-interval over 30 unseen channels). (a) Delay spread (TDL-C); unseen TDL-A and TDL-B profiles at 300\,ns, offset for legibility. (b) Energy branches $R=N_rM$, with $M=2$ or $M=1$ (diamonds). (c) SNR per sample. (d) Rician factor of a line-of-sight cluster unseen in training. (e) Transmitter carrier offset: LS pilots without and with (open circles) offset estimation; energy-only pilots. (f) PA clipping and (g) DAC resolution, inside (solid) or outside (dashed) the twin. (h) Adjacent-antenna correlation~\cite{loyka2001channel}. Dotted: chance.}
\label{fig:sweeps}
\end{figure*}

\subsection{ROBUSTNESS TO CHANNEL VARIATIONS AND HARDWARE IMPAIRMENTS}
\label{sec:exp-robust}
\emph{Propagation} (Fig.~\ref{fig:sweeps}(a)--(c), (h)). Accuracy follows the capacity law of Section~\ref{sec:exp-theory}. With perfect CSI, it increases with the total capacity that Theorem~\ref{thm:capacity} predicts before any training, across the branch, delay-spread and SNR settings (Spearman rank correlation \rCapAccRho; Fig.~S2). LS CSI follows it from 20\,dB on; at lower SNR the pilot estimate limits accuracy (\rSwSnrZeroLs{} against \rSwSnrZeroPerfect\,\% with perfect CSI at 0\,dB). Accuracy drops to \rSwDsThirtyLs\,\% at 30\,ns, where 32 branches compute \rCapThirty{} of the \rDmThirty{} nonzero lags, and saturates from 300\,ns on. It grows from \rSwNrOneLs\,\% at $R=2$ to \rSwDsThreeHundredLs\,\% at $R=32$, with no gain at $R=64$, and hardly depends on whether the branches come from antennas or chip phases. The unseen TDL-A and TDL-B profiles give \rSwProfileALs{} and \rSwProfileBLs\,\%, and antennas with neighbour correlation 0.9 give \rSwAntcorrPtNineLs\,\%.

\emph{Line of sight} (Fig.~\ref{fig:sweeps}(d)). Only the scattered part of the power, a fraction $1/(K_{\rm R}+1)$ for Rician factor $K_{\rm R}$, supplies random cross-lag projections. With LS CSI, accuracy falls from \rSwKZeroLs\,\% at $K_{\rm R}=0$\,dB to \rSwKTenLs\,\% at 10\,dB and \rSwKFifteenLs\,\% at 15\,dB. With perfect CSI it is still \rSwKFifteenPerfect\,\% at 15\,dB, so most of the loss comes from estimating the weak scattered taps.

\emph{Carrier offset} (Fig.~\ref{fig:sweeps}(e)). A carrier offset $\epsilon$ at the transmitter multiplies the effective taps by $e^{-j2\pi\epsilon\ell}$ (Proposition~\ref{thm:lifted}) and rotates the received pilots by $e^{j2\pi\epsilon n}$. An LS estimator that ignores the offset fails (\rRvCfoLargeLs\,\% at $5\times10^{-3}$ cycles per sample), whereas data-aided maximum-likelihood offset estimation~\cite{morelli2000carrier} before LS keeps \rRvCfoLargeLsEst\,\%. Energy-only pilots see the same effective taps as the data and keep \rRvCfoLargeEo\,\% without any offset estimate: what energy-only CSI saves is the carrier recovery, not accuracy.

\emph{Transmitter} (Fig.~\ref{fig:sweeps}(f), (g)). The encoded bursts are peaky (crest factor \rCrestQEight{} for $q=8$), and with a head trained unaware of the PA, clipping at 4$\times$ the root-mean-square (RMS) amplitude costs \rSwClipFourLoss{} points. Because Lemma~\ref{thm:lift} holds for whatever burst is radiated, a known clipping level can be put into the encoder and the twin retrained without any label over the air (clip-aware encoder). Accuracy then stays at \rSwClipawareOneHalfLs\,\% at 1.5$\times$ the RMS amplitude, and a 4-bit transmit DAC suffices (\rSwDacawareDacFour\,\%).

\emph{Receiver} (Fig.~S3). The detector must stay in its square-law region, a leaky integrator needs a time constant of at least 2000 symbols and eight-bit energy ADCs suffice. With $M=2$, the gates must hold their timing to a few hundredths of a chip, i.e., a residual sensor--AP clock offset below about \rPpmTol\,ppm; gating-free receivers with $M=1$ remove this requirement. With a zero-bias Schottky detector behind two LNA stages, LS CSI stays within 2.5 points of the ideal receiver only for \rRfWinLo--\rRfWinHi\,dB of RF gain (\rRvGainThirtyFiveLs\,\% at \rRfBest\,dB). Energy-only CSI, whose short pilot bursts are more sensitive to video noise, peaks at \rRvGainThirtyFiveEo\,\%, against \rRvVnNoneEo\,\% with an ideal detector.

\begin{figure*}[tp]
\centering
\includegraphics[width=\textwidth]{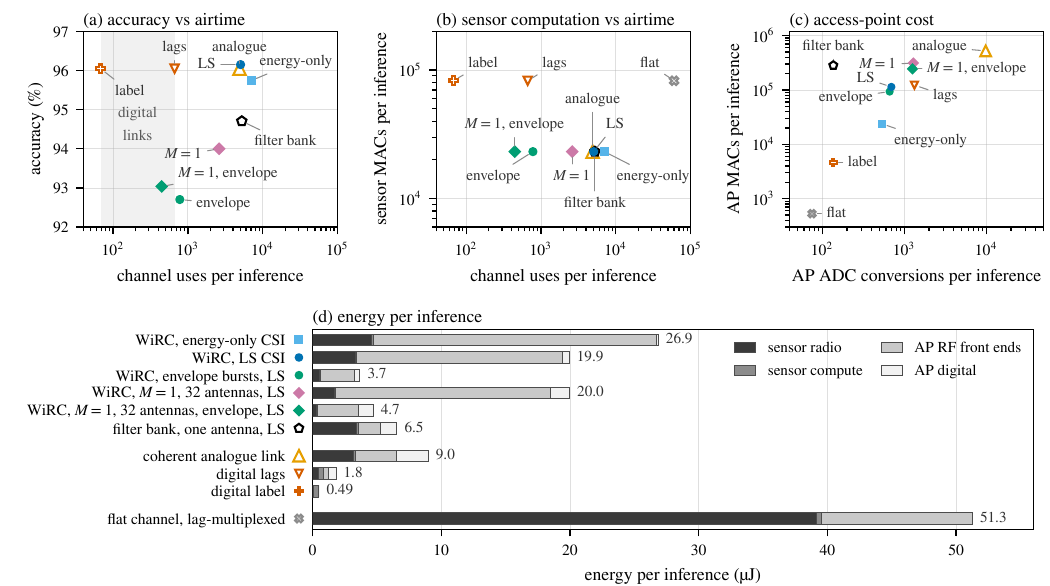}
\caption{Delivery of one inference (simulated vibration, 20\,dB, pilots and references included). Filled: WiRC with 16 antennas, or 32 antennas and $M=1$ (diamonds); hollow: one-antenna schemes. (a) Accuracy on 30 unseen channels against airtime; ideal links (analogue, lags, label) are placed at the exact-lag accuracy (shaded: digital links). (b) Sensor computation. (c) AP conversions and digital operations. (d) Energy with the clip-aware encoder (Table~\ref{tab:resources}); accuracies assume a linear PA. WiRC uses the stored reference burst, the most accurate of 16 on these channels for the nominal receiver; selected bursts give \rRefSelSweepLs\,\% with LS CSI.}
\label{fig:tradeoff}
\end{figure*}

\subsection{OVERHEAD AND DELIVERY TRADE-OFF}
\label{sec:exp-cost}
\emph{Overhead.} One reference burst per block gives most of the benefit of the reference contrast (Table~S3). With LS pilots, accuracy on the sweep channels is \rOvLsNrefOne\,\% at \rOvhLs\,\% pilot and reference airtime, against \rOvLsNrefZero\,\% without a reference and \rOvLsNrefSixteen\,\% with 16 references at \rOvhLsNrefSixteen\,\%. Energy-only CSI needs more pilot bursts, because each yields only $R$ energies: $Q=400$ gives \rOvEoNrefOneQFourHundred\,\% at \rOvhEo\,\% and $Q=200$ gives \rOvEoNrefOneQTwoHundred\,\% at \rOvhEoQTwoHundred\,\%. It removes the coherent chain and the carrier recovery at \rOvhRatioEoLs{} times the pilot and reference airtime of LS CSI.

\emph{Reference burst.} With estimated CSI, which burst serves as the reference matters more than whether one or 16 are sent. The stored burst is the most accurate of 16 on the sweep channels and average on those of Table~\ref{tab:main} (Section~\mbox{S-V-G}). Bursts selected offline, on training snippets sent over 30 simulated validation channels, need no test data and no label over the air. They give \rRefSelLs\,\% with LS and \rRefSelEo\,\% with energy-only CSI on the channels of Table~\ref{tab:main} and \rRefSelSweepLs{} and \rRefSelSweepEo\,\% on the sweep channels. The single-reference sweep levels with estimated CSI in Table~S3 and Figs.~\ref{fig:sweeps} and~\ref{fig:tradeoff} are therefore favourable by about \rRefSweepMinusSelLs--\rRefSweepMinusSelEo{} points at the nominal configuration; comparisons among them share the burst.

\emph{Comparison with a designed filter bank.} Like the $R$ branches of WiRC, a one-antenna receiver with $R=32$ designed spectral windows observes $R$ projections of the lags per burst, with or without multipath. Simulated on antenna~1 of the sweep channels with an ideal oscillator and WiRC's encoder, head, CSI estimators and stored reference burst, it reaches \rRvFbRThirtyTwoSnrTwentyLs\,\% with LS CSI, \rFbGap{} points ($\pm$\rFbGapCi, paired) below WiRC. At the 12\,dB higher SNR that equalises the received energy, it reaches \rRvFbRThirtyTwoSnrThirtyTwoLs\,\% (Section~\mbox{S-V-H}). Table~\ref{tab:resources} does not count the energy of its windows and detectors, its transport ignores correlated window noise, and with $M=1$ it would need half the airtime. Oscillator phase noise, which the energies of WiRC do not see (Proposition~\ref{thm:lifted}), was not simulated. This comparison supports an architectural rather than an established accuracy advantage: multipath supplies projections that the designed receiver obtains from spectral windows. In its energy-only mode, WiRC avoids the coherent oscillator, mixer and filter bank, but requires $N_r$ antenna branches with their RF gain and energy-detection circuitry.

\emph{Delivery trade-off} (Fig.~\ref{fig:tradeoff}). At 20\,dB the coded digital links operate far above their decoding threshold, so we treat them as error-free and credit them with the accuracy of the same encoder and head on exact lags. The coherent analogue link is credited likewise, which favours it. They need a sensor that computes the features or, for the label, the whole model. On the 30 sweep channels, WiRC reaches \rRvWircLs\,\% with LS CSI and \rRvWircEo\,\% with energy-only CSI. Its cheaper variants trade accuracy for airtime: the envelope bursts alone give \rSwShortLs\,\% (\rSwShortEo\,\% with energy-only CSI), and gating-free receivers with $M=1$ reach \rRvMOneNrThirtyTwoLs\,\% on 32 antennas and \rRvMOneNrSixtyFourLs\,\% on 64. With the envelope bursts, 32 such antennas reach \rRvEnvMOneNrThirtyTwoLs\,\% at the airtime of the same lags sent digitally.

\section{DISCUSSION}
\label{sec:disc}
\subsection{ADVANTAGES}
WiRC separates adaptation to the propagation channel from supervised task learning. Pilots identify the current physical feature map, and CSI programs the readout without acquiring new task labels or retraining the encoder and head. In the evaluated setting, one trained model reaches \rVibLs\,\% on unseen channels, matching a channel-specific readout trained with 600 labelled examples per coherence interval. This removes repeated task-labelled calibration for that readout, not the need for pilots or offline training. Conventional digital delivery also needs no per-channel task labels; WiRC's distinction is that it reuses a model while the propagation channel itself forms the features.

The architectural benefit is to form quadratic lag features without recovering the transmitted waveform or constructing all of those features digitally at the receiver. In the energy-only mode, pilots and data are measured as energies, removing the coherent receive chain and carrier recovery. Relative to the evaluated digital-lag receiver, this reduces AP conversions and digital operations by factors of \rAdcGainLags{} and \rMacGainLags{}, respectively (Table~\ref{tab:resources}). The multipath supplies the spectral projections that a designed filter bank would otherwise implement, without programming the medium. These are reductions in particular processing requirements, not in total system energy. The observed label efficiency is attributable to the learned front end and quadratic features, which digital NG-RC can also exploit (Table~S2); WiRC provides a physical implementation of that useful feature structure.

The analytical model also makes the reservoir interpretable: capacity quantifies which lag directions are accessible at a given noise level, and the transport map explains how CSI supports model reuse. The capacity trends agree with the simulated branch, SNR and delay-spread sweeps, providing guidance for resource selection rather than a universal prediction of task accuracy. Together, these benefits concern feature formation and channel adaptation. The present implementation exchanges coherent reception and digital feature processing for antenna resources and calibration airtime; the limitations below quantify this trade-off and the conditions needed to realise the benefits.

\subsection{LIMITATIONS AND FUTURE WORK}
\label{sec:disc-lim}
\begin{itemize}
\item \emph{Airtime.} WiRC needs \rAirRatioLs{} to \rAirRatioEo{} times the airtime of sending the lags digitally (\rAirRatioMOneEnvFifty{} times, at \rRvEnvMOneNrThirtyTwoLs\,\%, with $M=1$, 32 antennas and the envelope bursts only). Shorter learned excitations and shared reservoirs are directions for reducing this cost; their gains remain to be established.
\item \emph{Energy and antennas.} The 16 RF front ends dominate the energy per inference: \rCEtotLs\,\textmu J with LS CSI (\rPE\,mW per front end; video amplifiers, gates and integrators not counted), against \rCEtotLags\,\textmu J for the digital-lag link. Integrated detector arrays inspired by microwatt wake-up receivers~\cite{pletcher200952uw} could reduce front-end power, but their system-level energy benefit remains to be demonstrated. Diversity from channel evolution offers a demonstrated way to trade additional observation blocks for spatial branches (Fig.~\ref{fig:evolution}(b)), rather than a cost-free reduction in antennas.
\item \emph{Mobility.} In the evaluated repeated-reference configuration, the low-overhead regime extends to about \rRefTolKTen\,Hz of Doppler. The faster-channel experiments use coherent pilots at a rate that grows with $f_D$; reliable energy-only operation at those rates has not been demonstrated. Fixed indoor links see Doppler spreads of up to about 3\,Hz at 2.4\,GHz~\cite{erceg2004tgn}, which decorrelate the taps over a block about as fast as $f_D\approx4$\,Hz in Clarke's model. With a tenth of the power Doppler-spread, blocks of ten inferences lose less than one point at $f_D=3$\,Hz, at \rOvhLsNTen\,\% (LS) or \rOvhEoNTen\,\% (energy-only) pilot and reference airtime (Section~\mbox{S-V-D}). Learned predictors and pilot designs that approach $Q=D$ are possible routes to a better tracking--overhead trade-off.
\item \emph{Line of sight.} A strong line of sight leaves less scattered power for computing (\rSwKFifteenLs\,\% at a Rician factor of 15\,dB); the perfect-CSI result indicates headroom for estimators focused on the scattered taps (\rSwKFifteenPerfect\,\% with perfect CSI).
\item \emph{Front end.} With the modelled zero-bias Schottky detector, the RF gain must stay within \rRfWinLo--\rRfWinHi\,dB, and energy-only CSI reaches at most \rRvGainThirtyFiveEo\,\% (\rRvVnNoneEo\,\% with an ideal detector). With $M=2$, the gating needs clocks matched to about \rPpmTol\,ppm or timing tracking; $M=1$ avoids this with twice the antennas. Detectors with a lower noise-equivalent power and measured detector laws in the twin are candidates for improving robustness, subject to hardware validation.
\item \emph{Reference burst.} With estimated CSI, accuracy depends on the reference burst. Single training bursts give \rRefOneMinLs--\rRefOneMaxLs\,\% with LS CSI on the sweep channels, where the stored one is the best. On the channels of Table~\ref{tab:main} it is close to the average, and bursts selected offline give \rRefSelLs\,\%. Designing the burst for the head or training the head with CSI error could remove this dependence.
\item \emph{Function class.} The physical layer computes second-order, lag-banded features (Corollary~\ref{cor:ipc}); other tasks need richer encoders or data written into the scatterers, which requires control of the medium~\cite{xia2024nonlinear,wanjura2024fully}. A readout learned across channels and conditioned on the CSI (cf.~\cite{stylianopoulos2025universal}) could recover part of the \rVibTwinMinusLs{}-point gap to exact lags.
\item \emph{Multiple sensors.} Each sensor needs its own pilots and references, so time-division access saves no overhead. Whether simultaneous transmissions can share the reservoir, with cross-sensor lag products as features, is open.
\item \emph{Validation.} All results are chip-rate simulations of standard channel models with a physical vibration model and one recorded data set, without phase noise, power fading (A8), in-band interference or measured channels. In-band interference matters most, as energy detectors integrate all in-band power. A software-defined-radio testbed with diode detector arrays is the next step.
\end{itemize}

\section{CONCLUSION}
\label{sec:concl}
WiRC uses the unmodified multipath channel to form quadratic lag features and CSI to adapt their readout, separating channel calibration from supervised task learning. In chip-rate simulations, one encoder and head reached \rVibLs\,\% on simulated and \rCwLs--\rCxLs\,\% on recorded vibration data without task labels over the air, matching readouts trained with 600 labels per channel; pooled readouts without CSI gave at most \rPoolMax\,\%. With perfect CSI, accuracy followed the predicted computing-capacity trends, while channel evolution supplied additional computing directions as well as ageing the readout.

At the nominal operating point, these benefits require \rAirRatioLs{} to \rAirRatioEo{} times the airtime and \rERatioLsLags{} to \rERatioEoLags{} times the energy of digital feature delivery, with 16 receive antennas. Faster-channel operation in the evaluated settings requires more frequent coherent pilots, and measured RF validation remains necessary. The contribution is therefore not a general energy advantage over digital communication, but an analytically characterised route to physical feature computation with channel adaptation driven by pilots rather than new task labels. Code for all figures and tables will be released with the paper.

\section*{Acknowledgment}
The author used GitHub Copilot to assist with grammar and writing.
The author thoroughly checked the manuscript for correctness and takes responsibility for its contents.

\bibliographystyle{IEEEtran}
\bibliography{refs}

\clearpage
\startsupplement
\twocolumn[{\centering\LARGE Supplementary Material\par\vspace{0.6em}\normalsize
\parbox{0.9\textwidth}{\small This supplementary material accompanies the paper above. Section~\ref{sec:s-related} reviews related work in more detail, Section~\ref{sec:s-proofs} proves the results of Sections~\ref{sec:model}--\ref{sec:learning}, Section~\ref{sec:s-analysis} gives additional analysis, Section~\ref{sec:s-details} lists simulation and implementation details, and Section~\ref{sec:s-results} reports additional results. Equations, figures, tables and sections without the prefix S refer to the paper above.}\par\vspace{1.4em}}]

\section{EXTENDED RELATED WORK}
\label{sec:s-related}
This section extends Section~\ref{sec:related} of the main paper and discusses the examples of Table~\ref{tab:related}, which organises prior work by the role it gives the propagation channel or medium. Wireless reservoir computing (WiRC) uses the unmodified multipath channel as a source of random second-order features and identifies it from pilots, so that a channel-independent head can be applied without labels over the air. The receiver inverts the channel only in the lifted (lag) domain, never at the waveform level. The closest wireless proposals treat an added intelligent reflecting surface (IRS) as the reservoir~\cite{zhou2022making}, or a flat-fading multiple-input multiple-output (MIMO) channel as the random hidden layer of an extreme learning machine~\cite{huang2006extreme}, retrained with labels~\cite{stylianopoulos2025universal}.

\subsection{THE CHANNEL IN EDGE INFERENCE}
\label{sec:s-related-edge}
Edge inference over wireless links usually follows a fixed recipe: the sensor transmits its data, the access point (AP) estimates the channel, undoes it to recover the data, and then runs a model. In this recipe the multipath channel is an impairment. Receivers equalise it~\cite{tse2005fundamentals}, learned transceivers are trained to be robust to it~\cite{oshea2017introduction,dorner2018deep}, and even receivers built from reservoir computers use the reservoir to remove the effects of the channel~\cite{jaeger2004harnessing,mosleh2018braininspired,zhou2021rcnet,jere2023channel,liu2024reservoir}.

Over-the-air computation and programmable environments, reviewed in Sections~\ref{sec:s-related-ota} and~\ref{sec:s-related-wave}, instead invert, align or reshape the channel. WiRC takes the opposite view: the channel is not an obstacle between the sensor and the computation but part of the computation (Fig.~\ref{fig:concept}).

\subsection{OVER-THE-AIR COMPUTATION AND TASK-ORIENTED COMMUNICATION}
\label{sec:s-related-ota}
Over-the-air computation computes functions of distributed data through the superposition of the multiple-access channel~\cite{nazer2007computation}, in particular nomographic functions, i.e., post-processed sums of pre-processed values~\cite{goldenbaum2013harnessing}. It underpins analogue aggregation for federated learning~\cite{zhu2020broadband,yang2020federated,mohammadiamiri2020machine,mohammadiamiri2020federated} and multi-device inference~\cite{wen2024task,zhuang2024integrated,liu2024pooling,yilmaz2025private}; see~\cite{sahin2023survey} for a survey. Semantic and task-oriented communication learns transmitters and receivers for source reconstruction or for the downstream task rather than for bit recovery~\cite{bourtsoulatze2019deep,shao2022learning,gunduz2023beyond}. Both lines invert, align or become robust to the fading. Non-coherent schemes compute from received energies. Random-phase sequences make the computation robust to phase and symbol misalignment while each transmitter inverts its channel magnitude~\cite{goldenbaum2013robust}, and majority votes on orthogonal resources average the fading out without any CSI~\cite{sahin2023distributed}.

In the extreme learning machine of Stylianopoulos and Alexandropoulos~\cite{stylianopoulos2025universal}, the hidden layer is the flat-fading channel matrix of an extra-large MIMO link followed by soft-thresholding receive elements. An analogue combiner is trained by least squares on labelled data sent over the air in each coherence frame. WiRC differs in three ways: the frequency-selective channel supplies memory (lag features) rather than a static random projection, the nonlinearity is the square-law detector, and the readout is programmed from CSI without labels. The same work benchmarks a ten-layer network split across transmitter and receiver, which takes the data and the current channel matrix as inputs and is trained offline across fading realisations. Like WiRC it needs no labels per frame, but it runs five digital layers at each end and needs the channel matrix at the transmitter. WiRC's sensor runs a channel-independent encoder, and only its receiver uses CSI, to program the readout in closed form. Inverting the channel removes the features that WiRC uses (Proposition~\ref{thm:what}(c)).

\subsection{PROGRAMMABLE PROPAGATION AND WAVE-BASED COMPUTING}
\label{sec:s-related-wave}
A second line engineers the propagation itself. AirNN programs reconfigurable intelligent surfaces (RISs, also called IRSs) so that channel impulse responses realise chosen convolution kernels~\cite{garciasanchez2023airnn}, and precoded multi-hop MIMO links emulate fully connected layers~\cite{bian2025overtheair}. Metasurface-programmed cavities perform linear transforms~\cite{delhougne2018leveraging}, and programmable metasurfaces act as diffractive networks~\cite{liu2022programmable,an2023stacked}. Metasurface-integrated networks are trained end to end over fading channels for over-the-air edge inference, with reconfigured or fixed metasurfaces and with or without channel knowledge at the transceivers~\cite{stylianopoulos2026overtheair}.

Linear scattering systems compute nonlinear maps when the data are written into the scattering structure~\cite{wanjura2024fully,hammami2026expressivity}. An inhomogeneous medium trained by backpropagation acts as a recurrent network whose class scores are time-integrated probe intensities~\cite{hughes2019wave}, time modulation provides nonlinearity in engineered wave reservoirs~\cite{momeni2022electromagnetic}, and physics-aware training handles model mismatch~\cite{wright2022deep}. RF in-physics computing broadcasts the model weights, multiplies them with the client's data in a passive mixer, and uses CSI to pre-invert the channel~\cite{gao2026disaggregated}. These approaches engineer the medium or compensate for the channel to realise a desired operation. WiRC leaves the medium unmodified and does not pre-equalise the transmitted waveform; instead, the receiver adapts its readout in the lifted domain.

\subsection{PHYSICAL RESERVOIR COMPUTING AND ITS INDUCTIVE BIAS}
\label{sec:s-related-prc}
Reservoir computing (RC) trains a linear readout on the states of a fixed dynamical system with the echo-state (fading-memory) property~\cite{jaeger2001echo,maass2002realtime,lukosevicius2009reservoir}. Its inductive bias is a fading-memory nonlinear feature map that is never trained, combined with a convex readout. Reservoir computers are universal approximators of fading-memory filters~\cite{grigoryeva2018echo,gonon2020reservoir}, building on the Volterra-series results of~\cite{boyd1985fading}. Their resources are measured by the information processing capacity~\cite{dambre2012information}, which exposes a memory--nonlinearity trade-off~\cite{inubushi2017reservoir}, and their generalisation error admits finite-sample bounds for weakly dependent inputs~\cite{gonon2020risk}. Next-generation RC (NG-RC) replaces the recurrent reservoir by the delay embedding and its quadratic monomials~\cite{gauthier2021next}, and a linear reservoir read through squared node values is such a quadratic nonlinear vector autoregression (NVAR)~\cite{bollt2021explaining}. Compared with recurrent networks and Transformers trained by backpropagation, RC often needs less data and training time~\cite{chattopadhyay2020datadriven,cisneros2022benchmarking}, although trained recurrent networks forecast better from partial observations~\cite{vlachas2020backpropagation}. Linear recurrent and state-space models revisit linear recurrences followed by nonlinear projections~\cite{orvieto2023resurrecting,gu2024mamba}.

Physical RC realises the reservoir in a material system~\cite{tanaka2019recent,nakajima2020physical,yan2024emerging}. Examples are delay-based electronic and optoelectronic loops with input masks~\cite{appeltant2011information,larger2012photonic}, photonic chips whose only nonlinearity is the photodetector~\cite{vandoorne2014experimental}, multiple light scattering read by a camera~\cite{saade2016random,rafayelyan2020large} and scattering cavities whose walls contain the input~\cite{xia2024nonlinear}. In these photonic systems, linear wave mixing followed by quadratic detection is enough to compute. NG-RC has been built from phase-encoded delayed inputs, random optical mixing and quadratic detection~\cite{cox2024photonic,wang2025optical}. It has also been built from delays generated by dispersive fibre acting on a frequency comb, with a designed rather than random feature map and an analogue photonic readout~\cite{cox2024frequency}.

The readouts of these reservoirs are trained on the device in use, and the medium is kept static: its stability time limits the usable reservoir size~\cite{rafayelyan2020large}. Online readout training from teacher signals, by recursive least squares~\cite{sussillo2009generating} or by a Kalman filter on the readout weights that follows a time-varying task~\cite{jin2022adaptive}, can track changes but needs labels. Other remedies design drift-robust substrates~\cite{ma2025versatile}, or train one readout on states pooled from several devices, which transfers to devices within the variation range seen in training~\cite{zhang2026towards}. WiRC faces a stronger form of variation: every block is a new random reservoir whose computing weights have zero mean, so no pooled linear readout can use them, and no labels are available over the air. It therefore identifies each realisation from pilots and programs the readout from CSI.

\subsection{RESERVOIRS, TRACKING AND ENERGY DETECTION}
\label{sec:s-related-rx}
Reservoir computing has a long history in wireless receivers, from echo-state equalisers trained online on known symbols~\cite{jaeger2004harnessing} to MIMO orthogonal frequency-division multiplexing symbol detection~\cite{mosleh2018braininspired,zhou2021rcnet}, its theory~\cite{jere2023channel,jere2023explainable} and self-interference cancellation~\cite{liu2024reservoir}. Zhou~\emph{et al.}~\cite{zhou2022making} view an IRS-aided link as a reservoir whose nonlinearity and memory are those of the meta-atom hardware, and train the IRS phase shifts and receive matrices on reference signals to recover the transmitted symbols. In all of these the reservoir undoes the channel, and pilots serve as labels; in WiRC the propagation channel itself is the reservoir, and its CSI programs the readout.

Channel ageing and prediction are handled with Kalman filters~\cite{komninakis2002multiinput}, recurrent networks~\cite{jiang2019neural,gizzini2024rnn} and Transformers~\cite{jiang2022accurate,gharsallah2025multimodal}, and stale CSI is a central concern in learned beamforming~\cite{feng2023deep}. WiRC uses this machinery to keep a computing readout aligned with a drifting reservoir. Unlike Kalman-trained reservoir readouts~\cite{jin2022adaptive}, which follow the readout weights from teacher outputs, it tracks the reservoir itself from label-free pilots and converts the tracked state into readout weights.

Energy detection is the classical non-coherent receiver~\cite{urkowitz1967energy}. It is used in ultra-wideband systems~\cite{witrisal2009noncoherent}, including transmitted-reference receivers that correlate a signal with a delayed copy of itself~\cite{hoctor2002delayhopped}, in energy-based massive single-input multiple-output systems~\cite{chowdhury2016scaling,manolakos2016energybased} and in micro-watt wake-up receivers~\cite{pletcher200952uw}. Transmitted-reference receivers form lag products with designed delay lines; in WiRC the multipath forms them. In the frequency domain, Lemma~\ref{thm:lift}(a) reads $\varepsilon_\beta=\int|G_\beta(f)|^2|S(f)|^2\,\mathrm df$ up to the noise terms. This links WiRC to compressive covariance and power-spectrum estimation from sub-Nyquist or random linear measurements~\cite{ariananda2012compressive,romero2016compressive}, to covariance estimation from quadratic (energy) measurements of random projections~\cite{chen2015exact}, and to compressive sampling with random filters~\cite{tropp2006random}. There the measurement kernels are designed and known, and the goal is the spectrum, the covariance or the signal; here they are drawn by the channel, identified from pilots, and used to compute a task. Filter-bank spectrum sensing~\cite{farhang2008filter} obtains such projections from designed band-pass windows; Sections~\ref{sec:cost} and~\ref{sec:exp} compare a one-antenna filter-bank receiver with WiRC.

The comparison above highlights how WiRC combines physical feature formation with channel calibration. An $R\times D$ lifted operator identifies the reservoir for the readout, without reconstructing the transmitted waveform. Relative to the channel-specific analogue readout of~\cite{stylianopoulos2025universal}, the practical benefit is reuse of one encoder and head without new task labels for each channel realisation. Relative to an engineered feature-forming medium, the benefit is that the propagation environment need not be programmed. Energy-only calibration additionally permits operation without a coherent receive chain or carrier recovery, under the detector and channel-variation conditions evaluated here.

These distinctions do not establish superiority over digital delivery or designed filters. One antenna with a filter bank can compute the same type of lag projections, while digital NG-RC can exploit the same learned front end and quadratic features. WiRC instead implements those features through multipath and energy detection, with a closed-form capacity and CSI-based readout adaptation. Sections~\ref{sec:cost}, \ref{sec:exp} and~\ref{sec:disc} quantify the associated processing reductions and the costs in airtime, antennas and energy.

\section{PROOFS}
\label{sec:s-proofs}
\subsection{PROOF OF PROPOSITION~\ref{prop:esp}}
\label{s-pf:esp}
Write $\mB_{\rm d}(z)$ for the transfer matrix of the graph~\eqref{eq:graph} with its delays rounded to the chip grid, and recall the subcriticality assumption $\varrho(|\mB|)<1$ of Section~\ref{sec:model}. For $|z|\ge1$, $|\mB_{\rm d}(z)|\le|\mB|$ entrywise, so $\varrho(\mB_{\rm d}(z))\le\varrho(|\mB|)<1$, $\det(\mI-\mB_{\rm d}(z))\neq0$ for $|z|\ge1$, and $\varrho(\bm\Phi)<1$. Unrolling the recursion gives (i) and shows that the initial condition is multiplied by $\bm\Phi^n\to\mathbf 0$. Gelfand's formula $\|\bm\Phi^k\|^{1/k}\to\varrho(\bm\Phi)$ gives (ii), and (iii) follows from $|h_r[\ell]|\le\|\mathbf o_r\|\,\|\bm\Phi^{\ell-1}\|\,\|\bm\Upsilon\|$. Summing this bound over $\ell\ge L$ gives, almost surely, $\big|y_r[n]-w_r[n]-\sum_{\ell=0}^{L-1}h_r[\ell]x[n-\ell]\big|\le c\,b_{\rm s}\bar\varrho^{\,L-1}(1-\bar\varrho)^{-1}\sup_k|x[k]|$, a geometric tail of order $\bar\varrho^{\,L}$; the inputs are bounded because the AGC fixes the burst energy (A1), so that $|x[n]|\le\max_m|c_m|\max_k\sqrt{N_k}$.

\subsection{PROOF OF LEMMA~\ref{thm:lift}}
\label{s-pf:lift}
By~\eqref{eq:poly}, $|y_\beta[j]|^2=|\mG_\beta^{\!\top}\vz_j|^2+2\Re(w^*_\beta[j]\mG_\beta^{\!\top}\vz_j)+|w_\beta[j]|^2$. Because $\vz_j$ is real, $|\mG^{\!\top}\vz|^2=\vz^{\!\top}\mG^*\mG^{\!\top}\vz=\vz^{\!\top}\Re(\mG^*\mG^{\!\top})\vz$: the imaginary part of the Hermitian matrix $\mG^*\mG^{\!\top}$ is antisymmetric and vanishes in a real quadratic form. Weighting by $\kappa_j$ and summing gives $\langle\mQ_\beta,\mS_\kappa\rangle$ in~\eqref{eq:lift}. The cross term has zero mean and variance $2\sigma^2|\mG^{\!\top}\vz_j|^2$; $|w|^2$ has mean $\sigma^2$ and variance $\sigma^4$; the two are uncorrelated because odd moments of a circular Gaussian vanish. Samples are independent across $j$, which gives~\eqref{eq:liftvar}, and different branches use disjoint noise samples. For (a), $(\mS)_{ab}=\sum_js[j-a]s[j-b]=\rho[|a-b|]$ when $j$ covers the whole response, and summing the diagonals of $\mQ_\beta$ gives $\mA$ in~\eqref{eq:liftA}. Part (b) is the recursion of exponential weights.

\subsection{PROOF OF PROPOSITION~\ref{thm:what}}
\label{s-pf:what}
(a) follows from the linearity of~\eqref{eq:poly}. (b) and (c): $(\mQ_\beta)_{ab}=\Re(G^*_\beta[a]G_\beta[b])$ vanishes off the diagonal when one tap is nonzero. (d): $\mA$ is an $R\times D$ matrix, and its minors are polynomials in the tap gains; a polynomial that is nonzero at one point is nonzero almost everywhere, hence almost surely under any distribution with a density. (e): for $d\ge1$, $A_{\beta d}=2\Re r_\beta[d]$ with $r_\beta[d]=\sum_iG_\beta[i]G_\beta^*[i+d]$; for circular independent taps $\E[r_\beta[d]^2]=0$, so $\E[(\Re r_\beta[d])^2]=\tfrac12\E|r_\beta[d]|^2=\tfrac12\sum_iP_{\beta,i}P_{\beta,i+d}$, since only the pairing $i=i'$ survives. For $d=0$, $A_{\beta0}=\sum_i|G_\beta[i]|^2$, and $\E|G_\beta[i]|^4=2P_{\beta,i}^2$ for circular Gaussian taps.

\subsection{PROOF OF THEOREM~\ref{thm:capacity}}
\label{s-pf:capacity}
Under Lemma~\ref{thm:lift}, $\ve$ is affine in $\vrho$ plus a noise that is uncorrelated with $\vrho$ and has covariance $\E\,\Cov(\vnu\mid\vrho)=\mSig_\nu$. The best affine estimator is the linear minimum mean-square error (LMMSE) estimator~\cite{kay1993fundamentals}, whose error covariance is $(\mSig^{-1}+\mA_1^{\!\top}\mSig_\nu^{-1}\mA_1)^{-1}$; this gives~\eqref{eq:capacity}. For i.i.d.\ $\pm1$ symbols and AGC, $\rho[0]=N$, $\mSig=N\bm\Lambda_N$ and $\E\vrho=(N,0,\dots,0)$, so $\mSig_\nu=N\diag\big(\eta_\beta+\sigma^4(D-1)/N\big)$ with $A_{\beta0}=g_\beta$; inserting these into~\eqref{eq:capacity} gives (i). With $\mathbf H=\mSig_\nu^{-1/2}\mA_1\mSig^{1/2}$ and diagonal $\mSig$, $\sum_dC_d=\tr[\mathbf H^{\!\top}\mathbf H(\mI+\mathbf H^{\!\top}\mathbf H)^{-1}]<\rank\mA_1$, and $\mathbf H^{\!\top}\mathbf H\to\bm\Gamma$ as $N\to\infty$, which gives (ii). Each eigenvalue $\zeta$ of $\bm\Gamma$ contributes $\zeta/(1+\zeta)<1$, and only nonzero eigenvalues contribute. For (iii), $\mathbf U=\mI+\bm\Gamma\succ\mathbf 0$ satisfies $(\mathbf e_d^{\!\top}\mathbf U^{-1}\mathbf e_d)(\mathbf e_d^{\!\top}\mathbf U\mathbf e_d)\ge1$, with equality if and only if $\mathbf e_d$ is an eigenvector of $\mathbf U$, and $\mathbf e_d^{\!\top}\mathbf U\mathbf e_d=1+\gamma_d$; the expectation uses $\E A_{\beta d}^2=2\psi_{\beta,d}$ from Proposition~\ref{thm:what}(e).

\subsection{PROOF OF COROLLARY~\ref{cor:ipc}}
\label{s-pf:ipc}
Substituting Lemma~\ref{thm:lift} with $\kappa_j=\kappa[n-j]$ and $p=m+a$, $q=m+c$ gives~\eqref{eq:volterra}. Expand functions of the input history in the orthogonal polynomial basis of the independent inputs. For $p\neq q$, $u_pu_q$ is a degree-two basis element, and $u_p^2=1+(u_p^2-1)$ with $u_p^2-1$ the degree-two univariate element. A quadratic form in $\vu$ therefore lies in the span of degrees zero and two, and every other target is orthogonal to all features. Degree-two targets outside the band have zero covariance with the features because $V_{\mathbf w}$ vanishes there. With $b_0\neq0$, $s_ps_q=b_0^2+b_0(u_p+u_q)+u_pu_q$ adds degree-one terms. Part (iii) is the bound of~\cite{dambre2012information} for $R$ features.

\subsection{PROOF OF PROPOSITION~\ref{thm:transport}}
\label{s-pf:transport}
Since $\E[\vnu\mid\vth]=\mathbf 0$, $\Cov(\ve,\vth)=\mA\mSig$ and $\Cov(\ve)=\mA\mSig\mA^{\!\top}+\E\,\Cov(\vnu\mid\vth)$, which gives~\eqref{eq:transport}~\cite{kay1993fundamentals}. Part (i) substitutes~\eqref{eq:transport} into $\phi(\tth)=\phi(\vmu)+\mathbf J_\phi(\tth-\vmu)$, which gives~\eqref{eq:W}; (ii) and (iii) are the zero-noise limits of the LMMSE gain $\mSig\mA^{\!\top}(\mA\mSig\mA^{\!\top}+\mSig_\nu)^{-1}$; (iv) inserts $\ve=\mA\vth+\dots$ and $\mA=\Ah-\bm\Delta$; (v) adds the covariance of $\bm\Delta\vth$ to the noise.

\subsection{PROOF OF PROPOSITION~\ref{prop:ref}}
\label{s-pf:ref}
By Lemma~\ref{thm:lift}, $\bar\ve_{\rm ref}=\mA\vth_{\rm ref}+\sigma^2N_y\mathbf 1+\bar\vnu_{\rm ref}$ with the same $N_y$, which gives (i). Inserting $\mA=\Ah-\bm\Delta$ into the contrast transport gives the decomposition in (ii) exactly; $\bm\Delta$ is independent of $\vth$ and of the noise. The reference noises are conditionally independent of $\vnu$ and of each other, with conditional variances $2\sigma^2\mA\vth_{{\rm ref},i}+\sigma^4N_y$ by~\eqref{eq:liftvar}; their average has $1/n_{\rm ref}$ of the mean variance, which gives (iii).

\subsection{PROOF OF PROPOSITION~\ref{thm:lifted}}
\label{s-pf:lifted}
By~\eqref{eq:liftA}, $\E[\mathbf E_{\rm p}]-\E\hat{\mathbf f}\mathbf 1^{\!\top}=\mA\bm\Pi$, because pilot responses and empty slots span the same $N_{\rm p}+D-1$ samples, and $\bm\Pi\bm\Pi^{+}=\mI$ for full row rank. The invariances follow from $|e^{j\phi}y|=|y|$, from the circular symmetry of the noise, and from the fact that $\mA$ depends on $\mG_\beta$ only through the real parts of $\sum_iG_\beta[i]G^*_\beta[i+d]$, which a delay and the reflection $G[i]\mapsto G^*[D-1-i]$ leave unchanged. In particular, $|e^{j\phi[n]}y[n]+w[n]|^2=|y[n]+w'[n]|^2$ with $w'[n]=e^{-j\phi[n]}w[n]$, which has the distribution of $w[n]$ for circular noise independent of $\phi$, and transmit-side phase noise that is constant over the channel memory acts as such a phase process. For a transmitter offset, $y[n]=e^{j2\pi\epsilon n}\sum_\ell h[\ell]e^{-j2\pi\epsilon\ell}x[n-\ell]$: the offset acts before the channel, pilots and data see the same effective taps, and the outer factor disappears in $|y[n]|^2$.

\subsection{PROOF OF THEOREM~\ref{thm:evolution}}
\label{s-pf:evolution}
(i) expands the quadratic map $\mA$ at $a\vh_b+\sqrt{1-a^2}\mathbf e_b$. For (ii), $\mA_b\mathbf v=\mathbf 0$, so $\mA_{b+1}\mathbf v=a\sqrt{1-a^2}\,\bm\Xi\mathbf v+(1-a^2)\mA(\mathbf e)\mathbf v$, and, given $\vh_b$, $\E[\|\mA_{b+1}\mathbf v\|^2\mid\vh_b]=a^2(1-a^2)\E[\|\bm\Xi(\vh_b,\mathbf e_b)\mathbf v\|^2\mid\vh_b]+(1-a^2)^2\E\|\mA(\mathbf e)\mathbf v\|^2$: the cross term has zero mean, because $\bm\Xi$ is linear and $\mA(\mathbf e)$ quadratic in the circular Gaussian $\mathbf e_b$, which is independent of $\vh_b$. The new signal energy in direction $\mathbf v$ is therefore of exact order $1-a^2$, and the bound follows from $\mathbf x^{\!\top}\mathbf C_{b+1}^{-1}\mathbf x\le\|\mathbf x\|^2/\lambda_{\min}(\mathbf C_{b+1})$ and $\lambda_{\min}(\mathbf C_{b+1})\ge\sigma^4N_y$, the noise--noise floor of~\eqref{eq:liftvar}. (iii) iterates the prediction step $\mP\mapsto a^2\mP+(1-a^2)\mSig_h$~\cite{kay1993fundamentals}. Finally, $J_0(x)=1-x^2/4+O(x^4)$ gives $1-a^2=x^2/2+O(x^4)$ with $x=2\pi f_DT_B$.

\subsection{PROOF OF PROPOSITION~\ref{prop:risk}}
\label{s-pf:risk}
The first inequality follows from the Lipschitz property of the loss and of $\phi$ on $\mathcal K$, and the second from Jensen's inequality under the model of Lemma~\ref{thm:lift} with exact CSI. Equation~\eqref{eq:rademacher} follows from the vector-contraction inequality~\cite{maurer2016vector}, which bounds the complexity of the loss class by $\sqrt2L_\ell\,\E\sup_{\bar\mTh}\sum_{i,k}\sigma_{ik}(\bar\mTh\bar\phi_i)_k\le\sqrt2L_\ell B_\Theta B_\phi\sqrt{n_{\rm cls}n_{\rm lab}}$, and from the Rademacher bound for bounded losses~\cite{bartlett2002rademacher,mohri2018foundations}. Here the $\sigma_{ik}$ are independent Rademacher variables, $\bar\phi_i=\bar\phi(\vth_i)$ is the feature vector of the $i$th labelled example, and the last inequality follows from the Cauchy--Schwarz and Jensen inequalities.

\section{ADDITIONAL ANALYSIS}
\label{sec:s-analysis}
\subsection{REMARKS ON THE RESERVOIR}
\label{s-an:reservoir}
\emph{Propagation graphs.} In the frequency domain, the channel $H_r(f)=D_r(f)+\mathbf r_r^{\!\top}(f)[\mI-\mB(f)]^{-1}\mathbf t(f)$ of Section~\ref{sec:model} is the sum over all multiple-bounce walks of the graph~\eqref{eq:graph}, and its reverberant tail is generated by the recursion in~\eqref{eq:graph}~\cite{pedersen2012modeling,andersen2007room}. Each edge gain is a path loss times an interaction coefficient. The subcriticality assumption $\varrho(|\mB|)<1$, which must hold for every assignment of edge phases, implies $\varrho(\mB(f))<1$ for all $f$, the condition under which the transfer function is the convergent sum over all walks~\cite{pedersen2012modeling}. It also makes the delayed feedback loop in~\eqref{eq:graph} stable. The same structure follows from a spatial discretisation of the wave equation, which is an analogue recurrent network in its own right~\cite{hughes2019wave}. Rounding every delay to the chip grid, which gives the state-space model of Section~\ref{sec:model}, is exact when all delays are multiples of $T_c$.

\emph{Status of Proposition~\ref{prop:esp}.} Proposition~\ref{prop:esp} restates in the language of reservoir computing the recursive structure of propagation graphs~\cite{pedersen2012modeling} and the recurrent-network form of the discretised wave equation~\cite{hughes2019wave}. Its echo-state and fading-memory statements follow from standard arguments for stable linear systems, and we use it to fix terminology, not as a new result. In the graph model the decay rate in (iii) is observable. The diffuse tail decays at about $|20\log_{10}g_{\rm s}|/\bar\tau_{\rm s}$\,dB per unit delay, with $g_{\rm s}$ the inter-scatterer gain and $\bar\tau_{\rm s}$ the mean inter-scatterer delay~\cite{pedersen2012modeling}, so the reverberation time of the room is the memory time of the reservoir. Because the reservoir is linear, a linear readout of it realises only linear filters of the input, i.e., a vector autoregression~\cite{boyd1985fading,bollt2021explaining}, so a nonlinearity must be added; the square-law detector supplies it.

\emph{Input mask.} In the language of delay-based reservoir computing~\cite{appeltant2011information}, the chip sequence $\mathbf c$ is the input mask that time-multiplexes one physical node into $M$ virtual nodes.

\emph{Exactness of the lifted model.} Lemma~\ref{thm:lift} is an exact identity of the discrete model~\eqref{eq:poly}; the chip-rate simulator of Section~\ref{sec:exp}, which implements the same model, agrees with it to machine precision. It connects the physical layer to two familiar learning architectures.

\emph{A physically computed NVAR.} $\varepsilon_\beta=\sum_j\kappa_j|(\mG_\beta*\vs)[j]|^2$ is a one-dimensional convolution with a channel kernel, a squared magnitude and a weighted pooling, i.e., an energy unit; by Parseval's theorem, an integrate-and-dump branch reads the periodogram of the burst through the random spectral window $|G_\beta(f)|^2$. The outer product $\vz_j\vz_j^{\!\top}$ contains every quadratic monomial of the delay embedding, which are the nonlinear features of NG-RC (an NVAR)~\cite{gauthier2021next}, and each branch reads one random rank-two projection of them, pooled over time. Bollt~\cite{bollt2021explaining} showed that a linear reservoir read through squared node values is a quadratic NVAR whose coefficients are quadratic forms in the impulse responses of the reservoir. Lemma~\ref{thm:lift} is the physical instance of this identity, with the channel taps as impulse responses and $\mQ_\beta$ as the coefficient matrix.

Photonic NG-RC reads speckle intensities in the same way~\cite{cox2024photonic,wang2025optical}, but forms the delay embedding in software and encodes it on the phase of the light. Alternatively, it forms the delays physically with a frequency comb and dispersive fibre~\cite{cox2024frequency}. Here the multipath forms the embedding from a burst sent once. What is specific to the integrating radio receiver is Lemma~\ref{thm:lift}(a): the integrator collapses the $D(D+1)/2$ quadratic features onto $D$ lag coordinates with exactly known noise statistics, which makes the reservoir identifiable from pilots (Section~\ref{sec:csi}).

\emph{Sequence models.} With leaky integration, the state $\mS_n$ of Lemma~\ref{thm:lift}(b) has the form of a decayed linear-attention (retention) memory~\cite{katharopoulos2020transformers,sun2023retentive,yang2024gated}, $\mS_n=\lambda\mS_{n-1}+\mathbf k_n\mathbf v_n^{\!\top}$, with key and value both equal to the scaled delay embedding $\sqrt{1-\lambda}\,\vz_n$. The energies are fixed linear functionals $\tr(\mQ_\beta\mS_n)$ of this memory, with weights that the propagation environment draws and that CSI reveals. With integrate-and-dump, the receiver is a long-convolution operator of the kind used by attention-free sequence models~\cite{fu2023hungry,poli2023hyena}.

\emph{Information processing capacity.} Dambre~\emph{et al.}~\cite{dambre2012information} define the capacity $C$ of Section~\ref{sec:reservoir} without the constant and discuss this bias as a variant; for the centred targets used here, $\E z^2$ is the variance. Capacities of orthogonal targets add up to at most the number of state variables, with equality for noiseless fading-memory systems with linearly independent states~\cite{dambre2012information}.

\emph{Total capacity.} Theorem~\ref{thm:capacity}(ii) is also the total IPC of the receiver. For any complete orthonormal set $\{z_l\}$ of centred functions of the burst, $\Cov(\ve,z_l)=\mA_1\Cov(\vrho_1,z_l)$ because the noise has zero conditional mean, and Parseval's identity $\sum_l\Cov(\vrho_1,z_l)\Cov(\vrho_1,z_l)^{\!\top}=\mSig$ gives
\begin{equation}
\sum_lC(z_l)=\tr\big[(\mA_1\mSig\mA_1^{\!\top}+\mSig_\nu)^{-1}\mA_1\mSig\mA_1^{\!\top}\big],
\label{s-eq:totalipc}
\end{equation}
which, for diagonal $\mSig$ (i.i.d.\ symbols), equals $\sum_dC_d$ for every $N\ge D$ by the proof of Theorem~\ref{thm:capacity}(ii) and tends to the trace in (ii) as $N\to\infty$. This is a closed-form, noisy counterpart of the result that capacities add up to at most the number of state variables~\cite{dambre2012information}: the gap between $\sum_dC_d$ and $\rank\mA_1$ is the capacity taken by detector noise. Theorem~\ref{thm:capacity} thus turns physical parameters into computing capacity, and once the burst is much longer than the channel memory, its length does not matter. For the channel of Section~\ref{sec:exp-theory}, the total capacity is \rCapOne{} lags.

\emph{Degree structure.} For streaming operation, the degree structure of the capacity follows directly from the quadratic readout. A nonlinear echo state network (ESN) spreads its capacity over linear memory and nonlinear terms of several degrees, trading one against the other~\cite{inubushi2017reservoir}; the wireless reservoir does not. An ESN with an odd activation and unbiased input also has almost no even-degree capacity~\cite{dambre2012information}; the square-law reservoir is its even counterpart.

\subsection{REMARKS ON THE READOUT}
\label{s-an:readout}
\emph{Pooled readouts.}\label{rem:pooled} A conventional physical reservoir is calibrated once: its readout is trained with labelled data on the very device that will be used~\cite{tanaka2019recent}. It is retrained or adapted online from labels for every new copy of the device or when the task changes~\cite{zhang2026towards,jin2022adaptive}. The model-free alternative trains one readout on energies pooled over many realisations~\cite{zhang2026towards}. For independent, zero-mean circular taps, $\E A_{\beta d}=0$ for $d\ge1$, with or without chip spreading, because the composite taps at chip distance $dM\ge M$ share no channel tap. As the channel is independent of the data, the class-conditional mean of the energies, $\E[\ve\mid c]=\E[\mA]\,\E[\vrho\mid c]+\sigma^2N_y\mathbf 1$, depends on the class only through $\rho[0]$, which the AGC fixes. A linear readout of pooled energies therefore has no class-dependent mean to use.

Pooling works when the deployed device lies within the variation range covered in training, around nominally identical devices~\cite{zhang2026towards}; a Rayleigh reservoir has no nominal computing weights. The band-limited taps of the 3GPP models are correlated, and line-of-sight components would add a nonzero mean, so pooled readouts can recover partly. Readouts that are nonlinear in the energies, such as a logistic readout of their logarithms or a multilayer perceptron, can also exploit class-dependent higher moments. Section~\ref{sec:exp} tests both.

\emph{Transport for general integrators.} For general integrator weights $\kappa$ (e.g., leaky integration), Lemma~\ref{thm:lift} gives $\ve=\mA_\kappa\vth_\kappa+\sigma^2\|\kappa\|_1\mathbf 1+\vnu$ with $\vth_\kappa=\mathrm{svec}(\mS_\kappa)$, the upper triangle of $\mS_\kappa$ stacked as a vector, $(\mA_\kappa\vth_\kappa)_\beta=\langle\mQ_\beta,\mS_\kappa\rangle$ and $\E\,\Cov(\vnu\mid\vth_\kappa)=\mSig_{\nu,\kappa}=\diag\big(2\sigma^2\langle\mQ_\beta,\E\mS_{\kappa^2}\rangle+\sigma^4\|\kappa\|_2^2\big)_\beta$, where $\mS_{\kappa^2}=\sum_j\kappa_j^2\vz_j\vz_j^{\!\top}$. The lags are then no longer a function of the integrator outputs. Because $\E[\vnu\mid\vs]=\mathbf 0$, however, their LMMSE estimate is still affine in the energies,
\begin{equation}
\tilde\vrho=\vmu+\mT_\kappa\big(\ve-\hat\mA_\kappa\vmu_\kappa-\hat\sigma^2\|\kappa\|_1\mathbf 1\big),
\label{s-eq:transportkappa}
\end{equation}
with $\mT_\kappa=\mSig_{\rho\kappa}\hat\mA_\kappa^{\!\top}\big(\hat\mA_\kappa\mSig_\kappa\hat\mA_\kappa^{\!\top}+\mSig_{\nu,\kappa}\big)^{-1}$, where $\vmu_\kappa=\E\vth_\kappa$, $\mSig_\kappa=\Cov\vth_\kappa$, $\mSig_{\rho\kappa}=\Cov(\vrho,\vth_\kappa)$ and $\E\mS_{\kappa^2}$ are stored at the AP. Equation~\eqref{eq:W} then holds with $\mT(\Ah)$, $\Ah\vmu$ and $N_y$ replaced by $\mT_\kappa$, $\hat\mA_\kappa\vmu_\kappa$ and $\|\kappa\|_1$, so the head trained on lags is reused unchanged; for $\kappa\equiv1$, $\vth_\kappa$ is a linear function of $\vrho$ and $\mT_\kappa=\mT(\Ah)$.

\emph{Relation to optical NG-RC.} Proposition~\ref{thm:transport}(iv) explains why plain transport is fragile with few pilots. In optical NG-RC, a readout trained on the hardware has been related to a digital NG-RC readout through the system matrix, $\mathbf W'\approx\mathbf W\mathbf M_s$, in simulation~\cite{wang2025optical}. Proposition~\ref{thm:transport} uses this relation in the opposite direction, from a digital head to the physical readout, with an operator identified from pilots and LMMSE handling of the noise. The remedy for fragility is to make the transmitted quantity a contrast (Proposition~\ref{prop:ref}).

\emph{Energy-only CSI and wave control.} Energy-only CSI is the lifting idea of PhaseLift~\cite{candes2013phaselift} used in reverse. Instead of recovering a signal from quadratic measurements, the receiver recovers the quadratic measurement operator itself, which is all it needs. Intensity-only methods in wave control recover a complex transmission matrix, up to a phase per row, by phase retrieval from several random probes per unknown, hundreds to thousands in practice~\cite{delhougne2016intensity,dremeau2015referenceless}. The receiver needs only the lifted operator, which is linear in the pilot lags, so $Q\ge D$ pilots and least squares suffice, and it uses the result to program a readout rather than to shape a wavefront.

\emph{CSI tracking.} The AP runs a Kalman filter~\cite{kailath2000linear} on the taps under~\eqref{eq:ar1}, with LS pilots as measurements. Unlike Kalman-trained reservoir readouts~\cite{jin2022adaptive}, which track the readout weights from teacher outputs, the filter tracks the reservoir itself from label-free pilots, and Proposition~\ref{thm:transport} converts the tracked state into readout weights. Between pilots it uses the predicted mean $\hat\vh_{b|b'}$ and covariance $\mP_{b|b'}$ to form the conditional mean of the lifted operator and the error-aware term of Proposition~\ref{thm:transport}(v). Because $\mA$ is quadratic in the taps, the conditional mean has the closed form
\begin{equation}
\begin{split}
\E[\mA\mid\hat\vh,\mP]&=\mA(\hat\vh)+\bm{\mathcal A}(\mP),\\
\bm{\mathcal A}(\mP)_{\beta d}&=(2-\delta_{d0})\Re\textstyle\sum_i[\mathbf L_\beta\mP\mathbf L_\beta^{\mathsf H}]_{i,i+d},
\end{split}
\label{s-eq:condmean}
\end{equation}
where $(\cdot)^{\mathsf H}$ is the conjugate transpose and $\mathbf L_\beta$ maps the taps to the polyphase kernel $\mG_\beta$. Our implementation estimates it, and the error-aware term, from 24 draws of the Gaussian posterior, and uses the plug-in $\mA(\hat\vh)$ for static LS CSI.

Learned CSI trackers and predictors, recurrent~\cite{jiang2019neural,gizzini2024rnn}, feed-forward~\cite{kim2021massive} or attention-based~\cite{jiang2022accurate,zhou2024transformer}, can replace the Kalman filter without changing the transport. The Kalman filter assumes the first-order model~\eqref{eq:ar1}. Under Clarke fading, the LMMSE (Wiener) predictor~\cite{kay1993fundamentals} from the last few pilot estimates, matched to the correlation $J_0(2\pi f_DkT_B)$ at age $k$, is more accurate, and Section~\ref{sec:exp} compares the two.

\emph{Block fusion.} The fusion~\eqref{eq:fuse} requires $\mSig_m\succ\mathbf 0$. For the class-mean signatures of Section~\ref{sec:exp-evo}, $\mSig_m$ has rank 5, and we use $\mSig$ in its place, a more diffuse prior. The Fisher information $\mathbf J=\sum_b\mA_b^{\!\top}\mathbf C_b^{-1}\mA_b$ of~\eqref{eq:fuse} has rank at most $\min(\sum_b\rank\mA_b,D)$. Channel evolution creates no computation, but it supplies fresh random projections; Theorem~\ref{thm:evolution} quantifies how much information the new directions carry and shows that the same innovation also ages the readout.

\emph{Readout ageing under Clarke's model.} Theorem~\ref{thm:evolution} turns a qualitative statement, that mutation helps a small array but hurts a stale readout, into a design rule. A static channel ($a=1$) never adds directions. A fast channel adds them quickly, but under~\eqref{eq:ar1} a readout programmed from pilots every $K$ blocks ages by $K(1-a^2)$. Under Clarke's model the $k$-step tap correlation is $J_0(2\pi f_DkT_B)$, whose slope vanishes at zero lag. The decorrelation $1-J_0^2(2\pi f_DkT_B)\approx2\pi^2(f_DkT_B)^2\approx k^2(1-a^2)$ for $2\pi f_DkT_B\ll1$ therefore grows with the square of the age and depends only on the product of the Doppler frequency and the age. The first-order Gauss--Markov model underestimates it by a factor of about $k$. The per-block innovation is the same, $1-a^2$, and a predictor matched to the Clarke spectrum can exploit the smoothness. Section~\ref{sec:exp} measures both effects.

\subsection{FRONT-END AND MODELLING DETAILS}
\label{s-an:frontend}
\emph{Square-law detection.} In~\eqref{eq:diode}, odd powers of the radio-frequency voltage $v$ have no baseband component, whereas the low-pass parts of $v^2$ and $v^4$ are $|\tilde y|^2/2$ and $3|\tilde y|^4/8$. Here $k_2$ and $k_4$ are the first coefficients of the exact low-pass output $I_S\big(I_0(|\tilde y|/(nV_T))-1\big)$, with $I_0$ the modified Bessel function. For $|\tilde y|\ll4nV_T$ the detector is a square-law device~\cite{pozar2012microwave}. At higher drive, a loaded detector, whose output voltage self-biases the diode, moves towards envelope (linear) detection~\cite{pozar2012microwave}, although practical detector circuits can show steeper than square-law slopes in the transition~\cite{harrison1994nonsquarelaw}. Section~\ref{sec:exp} tests this transition.

\emph{Integration with fading memory.} The detector current charges a resistor--capacitor network, $\tau\,\dot v=-v+R_{\rm L}\,i_{\rm v}(t)$. With chip-phase gating, branch $\beta$ obeys the leaky recursion of Section~\ref{sec:model}, the leaky-integrator unit of reservoir computing~\cite{jaeger2007optimization}. Integrate-and-dump (reset after every burst, $\tau\to\infty$) and leaky integration are both a causal weighting of the detector output, as in~\eqref{eq:energy}.

\emph{CSI.} The LS estimate of the taps of each antenna from $N_{\rm LS}$ coherent pilot chips has the error covariance $\mSig_{\rm LS}=\sigma^2(\mathbf X_{\rm p}^{\mathsf H}\mathbf X_{\rm p})^{-1}$, with $\mathbf X_{\rm p}$ the $N_{\rm LS}\times L$ convolution matrix of the pilots ($\hat\sigma^2$ in the implementation). It is the measurement covariance of the Kalman update of Section~\ref{s-an:readout}, and for static LS CSI the error-aware term of Proposition~\ref{thm:transport}(v) is computed from 24 tap draws with this covariance. Energy-only pilots identify the lifted operator directly (Proposition~\ref{thm:lifted}), without a coherent receive chain.

\emph{Modelling assumptions.} The compact list of Section~\ref{sec:model} reads in full as follows; Section~\ref{sec:exp} relaxes or tests each idealisation where noted.
\begin{enumerate}
\item[(A1)] The transmitted symbols are real, and AGC fixes the burst energy, $\rho[0]=N$. Real symbols make the lifted state $\mS_\kappa$ real, so that each energy is a real quadratic form (Lemma~\ref{thm:lift}).
\item[(A2)] The detector is an ideal square-law device without post-detection noise. The envelope transition, video noise and the RF gain that trades the two off are tested.
\item[(A3)] The noise is circular, white and Gaussian per chip-phase sample, and independent across branches; it gives the noise moments~\eqref{eq:liftvar}.
\item[(A4)] Gating and burst synchronisation are perfect. Gating jitter and a residual clock offset between sensor and AP are tested.
\item[(A5)] Guards are longer than the channel memory, and the channel is static within a burst, so that the integrator of Lemma~\ref{thm:lift}(a) covers the whole burst response and no other burst.
\item[(A6)] Integrators integrate and dump unless stated otherwise. Leakage is tested.
\item[(A7)] The channel is block fading with a new realisation per block and is static from the pilot to the last inference of the block (\rBlockMsLs\,ms of airtime with LS pilots, \rBlockMsEo\,ms with energy-only pilots). Alternatively, it evolves across blocks as in~\eqref{eq:ar1} or Clarke's model. It is Rayleigh unless stated otherwise. Drift within a block and line-of-sight components are tested.
\item[(A8)] The noise variance is set per block so that the mean SNR per sample over the branches equals its nominal value; power fading across blocks is therefore not modelled.
\end{enumerate}
Section~\ref{sec:disc} lists the effects that these idealisations leave out. In-band interference is removed by the noise-floor slots and the reference contrast only if its power is constant over the block.

\subsection{TRAINING DETAILS}
\label{s-an:training}
\emph{Twin training.} Algorithm~\ref{alg:twin} trains the encoder and the head. For a minibatch, the twin computes the canonical lags $\vrho_k(\vartheta)$ exactly. It draws a channel from a pool of 48 TDL realisations and samples energies with the moments of Lemma~\ref{thm:lift}. It transports them with~\eqref{eq:transport} and backpropagates the cross-entropy through the head, the transport Jacobian $\mT_k\mA$, the lag map and the encoder. No waveform is simulated during training, no test channel is ever seen, and the stored task statistics are recomputed from (up to 1200) training snippets as the encoder changes, every 250 iterations. Table~\ref{tab:params} lists the optimiser~\cite{kingma2015adam}, its learning rate, the number of iterations, the batch size and the head regularisation $\lambda_\Theta$.

\emph{Encoder.} The encoder~\eqref{eq:encoder} runs digitally at the sensor on the sampled vibration signal; a diode could implement its squaring in an analogue front end. Its bursts are sent as real baseband amplitudes, and Section~\ref{sec:exp-robust} tests PA clipping and DAC resolution. The encoder is the input layer of the reservoir computer and is the only learned part at the sensor: 8 parameters and \rCTxEo{} multiply--accumulate operations (MACs) per inference (Section~\ref{sec:cost-wirc}).

\emph{Label complexity.} A recurrent network or a Transformer trained end to end on raw waveforms must learn both its temporal features and its invariance to the channel from labelled data. In WiRC, given the encoder, labels are needed only for a linear head on channel-independent coordinates (Section~\ref{sec:learning}), and Proposition~\ref{prop:risk} bounds its risk for a fixed encoder.

\emph{Learned encoder.} Suppose that the $p$ encoder parameters range over a bounded set and are learned from the same labels, and that $\bar\phi$ is Lipschitz in them. The AGC makes the encoder invariant to the scale of $\mathbf q_\vartheta$, so the unit sphere suffices as the bounded set. A union bound over a $1/n_{\rm lab}$-net of the encoder parameter set then adds a term of order $M_\ell\sqrt{p\log n_{\rm lab}/n_{\rm lab}}$ to~\eqref{eq:rademacher}; here $p=8$. Explicitly, the unit sphere of $\R^p$ has a $1/n_{\rm lab}$-net of at most $(3n_{\rm lab})^p$ points. Applying~\eqref{eq:rademacher} at every point with $\delta$ divided by their number adds $p\log(3n_{\rm lab})$ to $\log(2/\delta)$, and moving an encoder to its nearest point changes both risks by $O(1/n_{\rm lab})$.

\emph{Dependent inputs.} The bound treats labelled bursts as independent examples. For streaming operation on dependent inputs, time-series bounds of the kind derived in~\cite{gonon2020risk} are the natural extension: the leaky integrator is a contraction in its state and the energy map is Lipschitz on bounded inputs. Those bounds, however, assume weakly dependent (causal Bernoulli-shift) inputs and distance-based losses, so extending them to the classification loss used here is left open.

\subsection{ENERGY AND COMPLEXITY MODEL}
\label{s-an:energy}
\emph{Schemes.} Five of the ten schemes in Table~\ref{tab:resources} are WiRC variants: with energy-only CSI, with LS CSI, with the envelope bursts only, and with $M=1$ chip per symbol on 32 antennas, with all three bursts or the envelope bursts only. A one-antenna receiver with $R=32$ designed spectral windows observes the same kind of projections without multipath (Section~\ref{sec:exp-cost}). A coherent analogue link sends the same bursts to a one-antenna coherent AP, which computes the same lags and head digitally. A sensor can also compute the 75 lags and send them digitally, or run the whole model and send the label. Finally, an energy detector on a channel without multipath needs one burst $s[j]+s[j-d]$, whose energy is $2\rho[0]+2\rho[d]$, per lag $d$ and one pilot burst per block for its fading gain. The digital links use rate-$1/2$ coded quadrature phase-shift keying (QPSK) with a 64-symbol preamble.

\emph{Energy model.} Converters cost 5\,fJ per conversion step for the 8-bit energy ADCs and 10\,fJ for the 10-bit I/Q ADCs, Walden figures of merit~\cite{walden1999analogtodigital} within the range of the ADC survey~\cite{murmann2026adc}. Arithmetic costs 4.6\,pJ per 32-bit floating-point MAC in 45-nm CMOS~\cite{horowitz2014computings}. The sensor transmitter draws \rPTx\,mW, within the 3.7--11.2\,mW that published 2.4\,GHz transmitters draw at 0\,dBm output~\cite{kuo2017bluetooth,carmo2010ghz}. This is a lower bound for the analogue bursts, which need a linear PA; all schemes are given the same transmitter efficiency, which for WiRC requires the clip-aware encoder of Section~\ref{sec:exp-robust} (clipping at 1.5 times the root-mean-square (RMS) amplitude). An energy-detection antenna front end with two low-noise amplifier (LNA) stages draws \rPE\,mW (Section~\ref{sec:exp-robust}; video amplifiers, gates and integrators not counted). A coherent I/Q front end draws \rPC\,mW, above the 2.75--6.3\,mW of narrowband Bluetooth Low Energy receivers~\cite{sano2015mw,kuo2017bluetooth}. The antenna, oscillator and mixer of the filter bank are assigned \rPFb\,mW, without its windows and detectors.

\emph{Computation at the AP.} Once per block, Algorithm~\ref{alg:rx} solves the transport in $\mathcal O(R^3+R^2F+RF^2)$ operations and estimates the CSI: LS takes $N_rLN_{\rm LS}$ complex MACs (four real MACs each) for $L$ taps, and energy-only CSI $RQF$ MACs with a stored pseudo-inverse. The per-inference counts of Section~\ref{sec:cost-wirc} share these costs among the inferences of a block and include the error-aware term. Of the two digital counts given there for the $R=32$ branch energies, the first is in real MACs by direct convolution, and the second computes the energies from the 75 lags by Lemma~\ref{thm:lift}.

\emph{Airtime.} The energy-only overhead~\eqref{eq:overhead} grows with the delay spread through $D$ and $F$. At 1000\,ns ($D=F=71$), a pilot slot takes \rSlotEoThousand{} chips instead of \rSlotEo, and $Q=400$ costs \rOvhEoThousand\,\%, against \rOvhLsThousand\,\% for LS pilots. A reference burst repeated every $k_{\rm ref}$ inferences, which Section~\ref{sec:exp-evo} uses on moving channels, puts $n_{\rm ref}=\lceil n_{\rm inf}/k_{\rm ref}\rceil$ reference bursts into~\eqref{eq:overhead}, and these alone take about $1/k_{\rm ref}$ of the data airtime. Each inference is contrasted with one of them, so its transport is that of Proposition~\ref{prop:ref} with $n_{\rm ref}=1$.

\emph{Airtime of the variants.} WiRC sends \rCuData{} channel uses per inference before pilots; the 75 lags fit in \rCCuLags{} channel uses and the label in \rCCuLabel. The two envelope bursts alone take \rCCuEnv{} channel uses with LS CSI, \rAirRatioEnvFifty{} times the \rCuLagsFifty{} channel uses of the same 50 lags sent digitally, and \rCuEnvEo{} with energy-only CSI. With one chip per symbol each burst takes half the airtime, so 32 antennas with $M=1$ need \rAirRatioMOne{} times the airtime of the digital lags. With the envelope bursts only, they need \rAirRatioMOneEnvFifty{} times the airtime of the same 50 lags sent digitally. A single energy detector on a channel without multipath needs \rCCuMux{} channel uses.

\emph{Energy per inference.} At \rPTx\,mW, the longer radio time of the sensor outweighs the \rTxCompSaved\,\textmu J of the \rLagMacs{} MACs that the encoder saves (Section~\ref{sec:cost-comp}). The RF front ends of the AP are the largest cost: \rCErfLs{} of the \rCEtotLs\,\textmu J that WiRC uses per inference with LS CSI, and \rCErfEo{} of the \rCEtotEo\,\textmu J with energy-only CSI. The filter bank uses \rCEtotFb\,\textmu J; WiRC with LS CSI uses \rERatioFbLs{} times as much, although the energy of the filter bank excludes its windows and detectors.

\section{SIMULATION AND IMPLEMENTATION DETAILS}
\label{sec:s-details}
\subsection{PARAMETERS}
\label{sec:s-params}
Table~\ref{tab:params} lists the parameters of the chip-rate simulations, the twin training and the evaluation of Section~\ref{sec:exp}, with the nominal values first and the tested values in parentheses.

\begin{table}[!t]
\caption{Simulation and implementation parameters (nominal values; tested values in parentheses).}
\label{tab:params}
\centering
\footnotesize
\setlength{\tabcolsep}{3pt}
\begin{tabular}{@{}>{\raggedright\arraybackslash}p{0.27\columnwidth}>{\raggedright\arraybackslash}p{0.69\columnwidth}@{}}
\toprule
Parameter & Value\\
\midrule
\multicolumn{2}{@{}l}{\textbf{Channel}}\\
Model & 3GPP TR 38.901 TDL-C~\cite{3gpp38901} (TDL-A, TDL-B)\\
Delay spread & 300\,ns (30--1000\,ns)\\
Line of sight & none (Rician factor 0--15\,dB)\\
Chip rate; $M$ & 15.36\,MS/s; $M=2$ chips per symbol ($M=1$)\\
Band-limiting & sinc interpolation, 3 precursor taps\\
Receive antennas & $N_r=16$, independent (1--64; correlation up to 0.9~\cite{loyka2001channel})\\
Evolution & Clarke--Jakes~\cite{clarke1968statistical,jakes1974microwave}, sum of 32 sinusoids with random angles and phases~\cite{hoeher1992statistical}; static within a block (drift with $f_D\le10$\,Hz, reference refreshed every 5 or 10 inferences); Gauss--Markov (Theorem~\ref{thm:evolution})\\
\multicolumn{2}{@{}l}{\textbf{Transmitter}}\\
Encoder & 8-tap FIR filter, square law, pools $q\in\{8,32\}$\\
PA and DAC & linear, unquantised (clipping at 1.5--4 times the root-mean-square (RMS) amplitude; 3--8 bits, full scale at 4 times RMS)\\
Carrier offset & none (up to $5\times10^{-3}$ cycles per sample)\\
Clock offset & none (up to 3\,ppm)\\
\multicolumn{2}{@{}l}{\textbf{Receiver front end}}\\
Branches & $R=N_rM=32$\\
Detector & ideal square law (envelope transition; video-noise variance up to 30\,dB above $\sigma^4$; RF gain 10--55\,dB with $p_{\rm t}=-26$\,dBm)\\
Integrator & integrate-and-dump (leaky, $\tau\ge600$ symbols)\\
Energy ADC & unquantised (4--12 bits)\\
Gating & exact (random offsets up to $\pm0.5$ chip; static offsets up to 0.1 chip)\\
SNR per sample & 20\,dB (0--30\,dB)\\
\multicolumn{2}{@{}l}{\textbf{CSI and readout}}\\
LS pilots & $N_{\rm LS}=512$ QPSK chips ($N_{\rm LS}=128$)\\
Energy-only pilots & $Q=400$ bursts of $2F$ symbols, 8 empty slots ($Q=50$--400)\\
Reference bursts & $n_{\rm ref}=1$ per block (0--16); encoded bursts of training snippets drawn once, the same in all experiments (16 such bursts tested singly)\\
Lags transported & $F=\max(25,\min(D,80))$; the head uses 25\\
Error-aware draws & 24\\
\multicolumn{2}{@{}l}{\textbf{Training and evaluation}}\\
Twin pool & 48 TDL-C channels, disjoint from the test channels\\
Optimiser & Adam~\cite{kingma2015adam}, learning rate $10^{-2}$, 1500 iterations, batch 128\\
Head regularisation & $\lambda_\Theta=5\times10^{-4}$\\
Seeds & 5 (main results); 3 (sweeps, label budgets)\\
Blocks $\times$ inferences & $60\times30$ (main results, drift within a block); $30\times30$ (sweeps); $10\times30$ (gating jitter)\\
\bottomrule
\end{tabular}
\end{table}

\subsection{DATA SETS}
\label{sec:s-data}
The simulated vibration data come from a physical rotor--bearing model that follows the single-point-defect model of McFadden and Smith~\cite{mcfadden1984model}, with the random slip of Antoni and Randall~\cite{antoni2003stochastic}. It has a 6205 bearing geometry, and impacts excite a random 2.0--4.5\,kHz structural resonance with 1\,\% slip jitter. Load-zone and cage modulation, a shaft speed of 27--33\,Hz, random severity, pink and white sensor noise and a random gain in $[0.5,2]$ complete the model. It covers six states (healthy, imbalance, looseness, and outer-race, inner-race and ball faults) with 3600 training and 1800 test snippets of 2048 samples at 12.8\,kHz.

The recorded data are the 12\,kHz drive-end CWRU recordings~\cite{cwru_bearing,smith2015rolling}. They have ten classes (normal, and inner-race, ball and outer-race faults of 0.18, 0.36 and 0.53\,mm, i.e., 0.007, 0.014 and 0.021\,in) at motor loads of 0--3\,hp (0--2.2\,kW). The 48\,kHz normal recordings are decimated to 12\,kHz, so the normal class passes through an anti-aliasing filter that the fault classes do not, which can make it easier to recognise; the simulated data have no such artefact. After a common 5\,kHz low-pass filter on every recording, which removes this difference, WiRC still reaches \rLpCwLs\,\% (time split) and \rLpCxLs\,\% (unseen load), with the encoder and head retrained on the twin (3 seeds, 30 channels).

Two protocols are used. In the \emph{time split}, the first 60\,\% of every recording is used for training and the rest for testing, so no window crosses the split, but training and test windows come from the same recordings. In the \emph{cross-load} protocol, the model is trained on loads 0--2\,hp and tested on 3\,hp. Snippets are non-overlapping windows of 2048 samples.

\subsection{BASELINES}
\label{sec:s-baselines}
\emph{Digital baselines on raw snippets.} The digital baselines of Table~\ref{tab:main} and Fig.~\ref{fig:sample_eff} see the raw snippet, normalised per snippet, through an ideal coherent link, and are trained on exactly the labelled subsets used for WiRC:
\begin{itemize}
\item logistic regression on the raw waveform;
\item logistic regression on log band energies of the spectrum and of the squared-envelope spectrum (classical envelope analysis~\cite{randall2011rolling});
\item an MLP (2048--64--$n_{\rm cls}$);
\item a compact WDCNN-style 1-D CNN~\cite{zhang2017new};
\item GRU and LSTM networks over 16-sample patches with hidden size 64~\cite{cho2014learning,hochreiter1997long};
\item an encoder-only Transformer over 32-sample patches with 2 layers, 4 heads and width 32~\cite{vaswani2017attention,nie2023time};
\item a digital ESN~\cite{jaeger2001echo,jaeger2007optimization} with 200 units, leak 0.3 and spectral radius 0.9, read by time-averaged states and squared states;
\item NG-RC on the lags of the raw stream~\cite{gauthier2021next}.
\end{itemize}
The deep models are trained with AdamW~\cite{loshchilov2019decoupled} (learning rate $10^{-3}$, weight decay $10^{-2}$, cosine schedule) for 1500 steps with batch size $\min(64,n)$. Training four times longer does not help (seed 0, all labels: 82.2, 59.6, 58.2 and 57.3\,\% for the CNN, GRU, LSTM and Transformer). The \emph{tuned} versions choose the learning rate from $\{3\times10^{-4},10^{-3},3\times10^{-3}\}$ and the width from $\{1,2\}\times$ the nominal width. They select them on a stratified 20\,\% validation split of the training set (2000 steps; budgets of 5 and 25 labels per class and all labels) and then retrain the chosen configuration for every budget and seed. The recurrent and attention numbers describe these configurations, not the model classes.

\emph{Baselines with WiRC's front end.} For every budget and seed, the WiRC encoder trained on the same labelled subset produces the three bursts, and the following models of Table~\ref{tab:frontend} are trained on them over an ideal link:
\begin{itemize}
\item logistic regression on the concatenated bursts (a linear readout of the transmitted signal);
\item logistic regression on the first 25 lags of each burst (NG-RC on the encoded bursts);
\item an ESN with 200 units driven by each envelope burst;
\item the CNN, GRU and Transformer above, untuned, on the burst pooled with $q=8$.
\end{itemize}

\subsection{READOUT CONTROLS}
\label{sec:s-controls}
The per-channel readouts of Table~\ref{tab:main} are logistic regressions on the log energies, trained on $N_{\rm lab}$ snippets sent over the test channel with fresh noise. The pooled readouts are trained on 75 labelled snippets from each of 48 training channels. One is a logistic regression on the log energies. The other is an MLP with two hidden layers (128 and 64 units) on the sorted, reference-normalised energy contrasts $(\varepsilon_\beta-\varepsilon_{{\rm ref},\beta})/\varepsilon_{{\rm ref},\beta}$ of each burst and their first two moments, which are invariant to the permutation of branches.

\subsection{OPERATION COUNTS AND REPRODUCIBILITY}
\label{sec:s-repro}
\emph{Operation counts.} Multiply--accumulates are counted per inference with forward hooks.

\emph{Reproducibility.} Table~\ref{tab:main} was computed with the pilot noise keyed by variant; \texttt{exp/e3\_main.py} selects this keying and was used to generate the table with the research code (not publicly available at the time of this preprint), whereas all other experiments key the pilot noise by the CSI configuration. The code is a PyTorch~\cite{paszke2019pytorch} package with the modules \texttt{phys} (channels, front end, lifted operators, CSI, Kalman tracking, transport), \texttt{twin} (training), \texttt{air} (chip-rate evaluation with common random numbers), \texttt{models} (encoder and baselines) and \texttt{data} (simulated vibration and CWRU). A test suite checks every result numerically: the lifted identity to $10^{-13}$ for integrate-and-dump and arbitrary integrators, the leaky recursion and the noise moments, phase invariance and the transport limit. It also checks the capacity law against simulated readouts, the capacity signature, the innovation decomposition and its $1-a^2$ scaling, and Kalman calibration.

\section{ADDITIONAL RESULTS}
\label{sec:s-results}
This section reports the results that Section~\ref{sec:exp} summarises. The variants compared in one table or figure share the channel draws and the test snippets of each block, and variants that differ only in the CSI or the readout also share the data noise (common random numbers). In the drift experiments (Section~\ref{s-res-drift}), the data noise is keyed by the block timeline: it is shared across Doppler frequencies, but not between LS and energy-only pilots or between reference schedules. The levels of an impairment that changes the received waveform or the detector output (Section~\ref{s-res-hw}, except the ADC resolution) use independent noise draws. In Table~\ref{tab:main} the pilot noise is drawn independently per variant; in the sweeps, variants with the same pilots also share the pilot noise. Because the seeds share the test channels, we average the accuracy of each channel over the seeds and report the mean and a 95\,\% $t$-interval over channels, which contains the channel-to-channel variation. Differences between variants are computed per channel.

\subsection{CAPACITY SIGNATURE}
\label{s-res-signature}
\begin{figure}[!t]
\centering
\includegraphics[width=\columnwidth]{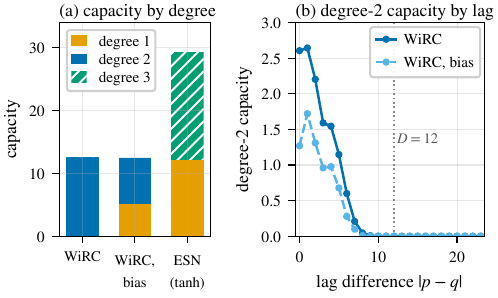}
\caption{Capacity signature (Corollary~\ref{cor:ipc}), streaming operation, mean over 3 seeds. (a) Information processing capacity by degree of Legendre-polynomial targets (24 delays; degree 3 hatched). It is shown for the wireless reservoir with leaky integrators ($R=32$, TDL-C at 100\,ns, 20\,dB), for the same with a transmit bias $b_0=0.7$, and for a noiseless tanh ESN with 32 units. The wireless reservoir has detector noise, so the totals are not directly comparable. (b) Degree-2 capacity of the wireless reservoir without (solid) and with (dashed) the transmit bias against the lag difference $|p-q|$ of the target; dotted: $D$.}
\label{fig:signature}
\end{figure}

In streaming operation (Fig.~\ref{fig:signature}), the wireless reservoir with leaky integrators ($\lambda=0.7$) is a pure second-order reservoir: over Legendre-polynomial targets~\cite{dambre2012information} up to degree three and 24 delays, all of its \rSigWircTotal{} units of capacity are quadratic. A transmit bias $b_0=0.7$ turns \rSigWircBiasDegOne{} of them into linear memory, as Corollary~\ref{cor:ipc}(ii) predicts. A tanh ESN with the same state dimension is the mirror image, with \rSigEsnDegOne{} units of linear, \rSigEsnDegThree{} of cubic and no quadratic capacity. The quadratic capacity of the wireless reservoir is confined to lag differences below $D=12$ (Corollary~\ref{cor:ipc}(i)).

\subsection{CAPACITY AND ROBUSTNESS SWEEPS}
\label{s-res-capacc}
\begin{figure}[!t]
\centering
\includegraphics[width=\columnwidth]{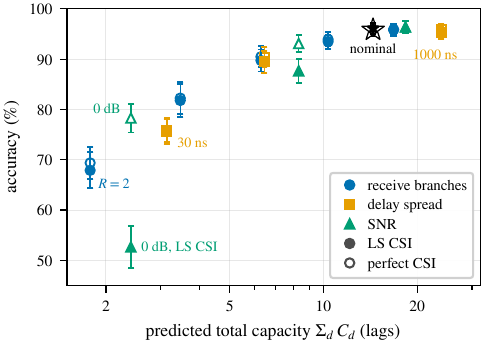}
\caption{Accuracy against the total computing capacity $\Sigma_dC_d$ that Theorem~\ref{thm:capacity} predicts from the channel model. The points are the sweeps of Fig.~\ref{fig:sweeps} over receive branches ($R=2$ to 64, $M=2$), delay spread (30 to 1000\,ns) and SNR (0, 10, 20 and 30\,dB). Simulated data, LS CSI (filled) and perfect CSI (hollow), mean and 95\,\% $t$-interval over 30 unseen channels; star: nominal configuration.}
\label{fig:capacc}
\end{figure}

\emph{Capacity and accuracy.} Fig.~\ref{fig:capacc} plots the accuracy of the $M=2$ branch, delay-spread and SNR settings of Fig.~\ref{fig:sweeps}(a)--(c) (0, 10, 20 and 30\,dB) against the total capacity that Theorem~\ref{thm:capacity} predicts before any training. With perfect CSI, accuracy increases with the predicted capacity (Spearman rank correlation \rCapAccRho{} over these 12 settings; the few inversions lie within the confidence intervals). LS CSI follows it from 20\,dB on; below, the pilot estimate rather than the capacity limits accuracy (\rSwSnrTenLs{} against \rSwSnrTenPerfect\,\% at 10\,dB). Accuracy drops to \rSwDsThirtyLs\,\% at 30\,ns, where the response spans \rDmThirty{} nonzero lags and 32 branches compute \rCapThirty{} of them, and saturates from 300\,ns on (\rSwDsThreeHundredLs\,\%).

\emph{Branches and antennas.} Accuracy grows from \rSwNrOneLs\,\% at $R=2$ to \rSwDsThreeHundredLs\,\% at $R=32$ and does not improve at $R=64$ (\rSwNrThirtyTwoLs\,\%). It hardly matters whether the branches come from antennas or chip phases ($R=16$: \rSwMOneNrSixteenLs\,\% with $M=1$, \rSwNrEightLs\,\% with $M=2$). At low SNR the LS CSI limits accuracy (\rSwSnrZeroLs\,\% against \rSwSnrZeroPerfect\,\% with perfect CSI at 0\,dB); from 20\,dB on the two agree. Exponentially correlated antennas~\cite{loyka2001channel} with neighbour correlation 0.9 give \rSwAntcorrPtNineLs\,\%.

\emph{Carrier offset and transmitter.} An LS estimator that ignores the carrier offset falls to \rRvCfoMidLs\,\% at $10^{-3}$ cycles per sample and \rRvCfoLargeLs\,\% at $5\times10^{-3}$. A coherent receiver that removes a data-aided maximum-likelihood estimate of the offset~\cite{morelli2000carrier} before LS recovers the rotated taps, which are exactly the taps that the energies see, and keeps \rRvCfoMidLsEst{} and \rRvCfoLargeLsEst\,\%. Energy-only pilots keep \rRvCfoMidEo{} and \rRvCfoLargeEo\,\%. The mean crest factor of the encoded bursts is \rCrestQEight{} for $q=8$ and \rCrestQThirtyTwo{} for $q=32$ (\rCrestRaw{} for the raw burst). With a head trained unaware of the PA, clipping at 4$\times$ the RMS amplitude costs \rSwClipFourLoss{} points (\rSwClipFour\,\%) and clipping at 2$\times$RMS leaves \rSwClipTwo\,\%. With the clipping level in the encoder and the twin, accuracy stays at \rSwClipawareFourLs\,\% at 4$\times$RMS and \rSwClipawareOneHalfLs\,\% at 1.5$\times$RMS.

\subsection{LABEL EFFICIENCY AND FRONT-END BASELINES}
\label{s-res-frontend}
\emph{Labels per channel.} Physical reservoir computing usually trains the readout on the realisation it will be used on~\cite{tanaka2019recent}. A logistic readout of the energies trained on $N_{\rm lab}$ labelled snippets sent over the test channel reaches \rVibLabThirty, \rVibLabOneTwenty, \rVibLabSixHundred{} and \rVibLabEighteenHundred\,\% on the simulated data for $N_{\rm lab}=30$, 120, 600 and 1800. Table~\ref{tab:main} lists the last three. WiRC is on par with the 600-label readout (paired difference \rVibLsMinusLabSixHundred$\pm$\rVibLsMinusLabSixHundredCi{} points) without any label over the air; such labels would be needed again in every coherence interval.

\emph{Equal label budgets.} On the simulated data (Fig.~\ref{fig:sample_eff}(a)), WiRC reaches \rVibWircBudgetNFive\,\% with five labelled snippets per class, within \rVibMaxGapDig{} points of the same model on exact lags at every budget. At this budget, the envelope analysis reaches \rVibBaseFftNFive\,\%, the learned models \rVibBaseLstmNFive--\rVibBaseCnnNFive\,\% and both digital reservoirs \rVibBaseEsnNFive\,\%. With all 600 labels per class, WiRC reaches \rVibLs\,\%, the envelope analysis \rVibBaseFftAll\,\% and the CNN \rVibBaseCnnAll\,\%, whereas the recurrent and attention models stay between \rVibRecMin{} and \rVibRecMax\,\%. Tuning the learning rate and width on a validation split raises the CNN to \rVibTunedCnnNFive, \rVibTunedCnnNTwentyFive{} and \rVibTunedCnnAll\,\% with 5, 25 and all labels per class. The GRU, LSTM and Transformer stay at \rVibTunedGruAll, \rVibTunedLstmAll{} and \rVibTunedTransformerAll\,\% with all labels.

CWRU is easy for any model with a suitable front end (Fig.~\ref{fig:sample_eff}(b)). With five labels per class on the unseen load, the CNN and the envelope analysis reach \rCxBaseCnnNFive{} and \rCxBaseFftNFive\,\% and WiRC \rCxWircBudgetNFive\,\%. From ten labels per class on, all three reach \rCxTopMin--\rCxTopMax\,\%, whereas recurrent networks and the digital ESN stay below 90\,\% even with all labels. WiRC therefore comes within \rCxBestGapMax{} points of the strongest digital model at every budget, and within \rCxBestGapTenOn{} points from ten labels per class on, while it computes over an unseen physical channel. Its advantage is largest on the harder simulated data.

\begin{table}[!t]
\caption{Models given WiRC's learned front end (the encoder trained on the same labels), accuracy (\%) against labelled snippets per class: mean$\pm$standard deviation over 3 training seeds (WiRC on exact lags: mean). Digital models see the bursts over an ideal link; untuned configurations (Section~\ref{sec:s-baselines}).}
\label{tab:frontend}
\centering
\footnotesize
\setlength{\tabcolsep}{3pt}
\begin{tabular}{@{}lccc@{}}
\toprule
Model (labels per class) & 5 & 25 & all\\
\midrule
\multicolumn{4}{@{}l}{\emph{Simulated vibration}}\\
WiRC, over the air & 85.2$\pm$2.9 & 89.3$\pm$0.7 & 95.0\\
WiRC, exact digital lags & 86.1 & 90.8 & 96.0\\
NG-RC, encoded bursts & 86.0$\pm$3.1 & 91.1$\pm$0.4 & 96.0$\pm$0.0\\
ESN, envelope bursts & 73.2$\pm$9.2 & 69.6$\pm$2.9 & 84.9$\pm$6.9\\
CNN, envelope burst & 50.2$\pm$10.4 & 53.1$\pm$1.7 & 78.7$\pm$9.0\\
GRU, envelope burst & 37.8$\pm$6.8 & 50.8$\pm$0.6 & 81.6$\pm$5.6\\
Transformer, envelope burst & 41.0$\pm$6.7 & 41.6$\pm$0.2 & 65.9$\pm$7.0\\
linear readout, encoded bursts & 19.4$\pm$0.3 & 23.2$\pm$0.9 & 29.0$\pm$0.5\\
\midrule
\multicolumn{4}{@{}l}{\emph{CWRU, unseen load}}\\
WiRC, over the air & 94.3$\pm$4.1 & 98.0$\pm$0.6 & 99.3\\
WiRC, exact digital lags & 94.8 & 99.5 & 99.8\\
NG-RC, encoded bursts & 96.2$\pm$2.5 & 99.4$\pm$0.3 & 99.7$\pm$0.2\\
ESN, envelope bursts & 66.8$\pm$4.7 & 84.4$\pm$1.9 & 89.5$\pm$0.5\\
CNN, envelope burst & 42.7$\pm$3.2 & 68.2$\pm$2.3 & 83.4$\pm$2.3\\
GRU, envelope burst & 35.7$\pm$2.0 & 63.5$\pm$2.3 & 81.1$\pm$2.4\\
Transformer, envelope burst & 42.0$\pm$0.9 & 70.9$\pm$1.6 & 80.8$\pm$2.0\\
linear readout, encoded bursts & 16.4$\pm$1.3 & 17.3$\pm$1.8 & 10.4$\pm$0.7\\
\bottomrule
\end{tabular}
\end{table}

Table~\ref{tab:frontend} locates the source of this efficiency by giving every model WiRC's front end. NG-RC on the encoded bursts, a linear head on their quadratic lag features, is as label-efficient as WiRC: \rVibFeNgrcNFive\,\% at five labels per class against \rVibWircBudgetNFive\,\% for WiRC over the air, and \rCxFeNgrcNFive{} against \rCxWircBudgetNFive\,\% on CWRU. In our untuned configurations, the ESN, CNN, GRU and Transformer, given one or two of the bursts, need many more labels (\rVibFeEsnNFive, \rVibFeCnnNFive, \rVibFeGruNFive{} and \rVibFeTfNFive\,\% at five labels per class). They stay below NG-RC even with all labels, and a linear readout of the bursts fails at every budget. The label efficiency therefore comes from the learned front end combined with quadratic lag features and a linear head (Proposition~\ref{prop:risk}), which is exactly the structure that Lemma~\ref{thm:lift} says the channel computes.

\subsection{TRACKING, DRIFT AND REFRESHED REFERENCE}
\label{s-res-drift}
\emph{Details of Fig.~\ref{fig:evolution}.} Error bars are omitted where they would not extend beyond the marker. In panel (a), the reservoir drifts under Clarke--Jakes Doppler~\cite{clarke1968statistical,jakes1974microwave} for 128 inferences 1\,ms apart, with LS pilots every $K$ inferences (colour and marker) and without a reference burst. The axis is categorical, with the $K$ groups side by side and the predictors offset within each group; the inset magnifies the $K=1$ group; 95\,\% $t$-intervals over 30 episodes (3 seeds). The Wiener predictor of the taps is matched to Clarke's model and the Kalman predictor is first order. In panel (b), a single antenna ($R=2$ branches for $D=25$ lags) fuses $N_{\rm B}$ blocks of one machine state with~\eqref{eq:fuse}. The blocks follow Gauss--Markov evolution with correlation $a$ (colour and marker, slightly offset along the axis), with perfect CSI (filled markers) or Kalman-predicted CSI with pilots every fourth block (open markers). Mean and 95\,\% $t$-interval over 3 seeds of 180 episodes. The vermilion line with crosses is a transmitter that inverts the channel (regularised zero forcing with perfect channel knowledge). Panel (c) is described under drift within a block below.

\emph{Tracking.} With a pilot at every inference ($K=1$), the predicted readouts gain \rTrkKOneGainMin--\rTrkKOneGainMax{} points over the latest LS estimate. At $f_D=0$ this gain is pilot averaging, which a reference contrast would otherwise provide. With sparser pilots, the loss grows with the product of the Doppler frequency and the age of the CSI, as Clarke's model predicts (Section~\ref{sec:csi}). The first-order model underestimates the decorrelation over one pilot interval ($1-a^{2K}=\rTrkDecorAr$\,\% against $1-J_0^2(2\pi f_DKT_B)=\rTrkDecorClarke$\,\% at $K=16$ and 10\,Hz), which limits the Kalman predictor. With Wiener prediction, one pilot every fourth inference holds \rTrkWienerKFourFdThree\,\% at 3\,Hz and one with every inference \rTrkWienerKOneFdTen\,\% at 10\,Hz, against \rTrkWienerKFourFdZero{} and \rTrkWienerKOneFdZero\,\% on a static channel. A 512-chip LS pilot with every inference adds \rOvhLsPerInf\,\% airtime and needs a coherent pilot receiver. At 2.4\,GHz, $f_D=10$\,Hz corresponds to a terminal moving at 1.25\,m/s. A scatterer moving near a fixed link causes the same Doppler frequency at about 0.6\,m/s, because the length of its path changes at up to twice its speed.

\emph{Diversity.} In Fig.~\ref{fig:evolution}(b), with perfect CSI, 32 fused blocks reach \rDivPerfectAPtNineNineBThirtyTwo, \rDivPerfectAPtNineFiveBThirtyTwo, \rDivPerfectAPtEightBThirtyTwo{} and \rDivPerfectAZeroBThirtyTwo\,\% for $a=0.99$, 0.95, 0.8 and 0. The channel-inverting transmitter reaches \rDivInvertAZeroBOne\,\% with one block and \rDivInvertAZeroBThirtyTwo\,\% after 32 independent blocks, against \rDivPerfectAZeroBOne{} and \rDivPerfectAZeroBThirtyTwo\,\% without inversion.

\emph{Drift within a block.} In Table~\ref{tab:main} the readout is programmed once per block, and the channel is held still for the \rBlockMsLs\,ms of the block. In Fig.~\ref{fig:evolution}(c) the channel drifts within the block: a fraction $\omega$ of the scattered power follows Clarke's model with maximum Doppler frequency $f_D$ and the rest is static. Thus $\omega=1$ is a fully Doppler-spread channel and $\omega=0.1$ a fixed link with movement nearby, with a temporal Rician factor $(1-\omega)/\omega$ of 9.5\,dB, the measure used for fixed links with moving scatterers~\cite{greenstein2009ricean}. Temporal Rician factors measured in factories average 12.3\,dB~\cite{tanghe2008industrial}. Inference $n$ of a block sees a readout of age $n$, so the accuracy averaged over the first $n$ inferences is the accuracy of blocks of $n$ inferences.

Each block of Fig.~\ref{fig:evolution}(c) is the nominal one: LS pilots, one reference burst, then inferences back to back, 0.32\,ms each, on a fully Doppler-spread channel with maximum Doppler frequency $f_D$ (colour and marker). Plotted is the accuracy loss of blocks of $n$ inferences relative to the static channel ($f_D=0$, same snippets at the same positions), because the first snippets of each block happen to be harder for every $f_D$. The loss axis points downwards, so that lower is worse, as in panels (a) and (b). Mean and 95\,\% $t$-interval over 60 channels of the per-channel loss, averaged over 3 seeds. Dotted: the LS estimate from the block's pilots, held for the block; solid black: exact CSI at each inference ($f_D=10$\,Hz). The annotation gives the airtime of the LS pilot and the reference burst relative to the data airtime of $n$-inference blocks.

With 30 inferences per block, LS CSI stays within one point of the static channel up to $f_D=\rDrTolNuOne$\,Hz when the channel is fully Doppler-spread and up to \rDrTolNuPtOne\,Hz when a tenth of its power is. At 2.4\,GHz, \rDrTolNuOne\,Hz corresponds to a terminal speed of about \rDrTolSpeedCm\,cm/s, and the \rDrTolNuPtOne\,Hz tolerance with a tenth of the power Doppler-spread to scatterers moving at about \rDrTolScatCm\,cm/s near a fixed link. At 3 and 10\,Hz it loses \rDrLossFdThreeNuOneLsNThirty{} and \rDrLossFdTenNuOneLsNThirty{} points, because the reference contrast cancels only the static part and the drift of the operator multiplies the whole state (Proposition~\ref{thm:transport}(iv)). Exact CSI at each inference keeps \rDrFdTenNuOnePerfectNowNThirty\,\% at 10\,Hz: the loss is the ageing of the readout, not a weaker reservoir.

Shorter blocks trade airtime for freshness: at 3\,Hz, ten inferences per block lose \rDrLossFdThreeNuOneLsNTen{} points at \rOvhLsNTen\,\% overhead, and at 10\,Hz three lose \rDrLossFdTenNuOneLsNThree{} points at \rOvhLsNThree\,\%. A pilot with every inference and Wiener prediction then needs less airtime (\rTrkWienerKOneFdTen\,\% accuracy at \rOvhLsPerInf\,\% overhead, Fig.~\ref{fig:evolution}(a)). Energy-only CSI ages in the same way (a loss of \rDrLossFdThreeNuOneEoNThirty{} points at 3\,Hz with 30 inferences), but its pilots and reference cost \rOvhEoNTen\,\% of airtime for blocks of ten inferences. When a tenth of the power is Doppler-spread, blocks of ten inferences keep both CSI types within one point of the static channel at 3\,Hz (losses of \rDrLossFdThreeNuPtOneLsNTen{} points with LS and \rDrLossFdThreeNuPtOneEoNTen{} with energy-only CSI).

\emph{Refreshed reference.} The reference burst can also be repeated within the block; each repetition costs the airtime of one inference. Let the sensor repeat it every $k_{\rm ref}$ inferences, and let the AP contrast inference $n$, received through $\mA_n$, with the latest reference, received through $\mA_m$. Since $\ve_n-\ve_{{\rm ref},m}=\mA_m(\vth-\vth_{\rm ref})+(\mA_n-\mA_m)\vth+\vnu_n-\vnu_{{\rm ref},m}$, the contrast transport of Proposition~\ref{prop:ref} gives exactly
\begin{equation*}
\begin{split}
\tth-\vth={}&(\mT\Ah-\mI)(\vth-\vmu)-\mT(\Ah-\mA_m)(\vth-\vth_{\rm ref})\\
&+\mT(\mA_n-\mA_m)\vth+\mT(\vnu_n-\vnu_{{\rm ref},m}).
\end{split}
\end{equation*}
The drift between the CSI estimate and the latest reference is part of the CSI error $\Ah-\mA_m$ and, as in Proposition~\ref{prop:ref}(ii), multiplies only $\vth-\vth_{\rm ref}$. Only the drift since the latest reference multiplies the whole state.

With $k_{\rm ref}=10$, i.e., three reference bursts per block, the loss at 1\,Hz falls from \rRefLossFdOneKZeroLs{} to \rRefLossFdOneKTenLs{} points with LS CSI and from \rRefLossFdOneKZeroEo{} to \rRefLossFdOneKTenEo{} points with energy-only CSI, at \rOvhLsRefKTen{} and \rOvhEoRefKTen\,\% overhead. With $k_{\rm ref}=5$ (\rOvhLsRefKFive{} and \rOvhEoRefKFive\,\%), the loss at 3\,Hz falls from \rRefLossFdThreeKZeroLs{} to \rRefLossFdThreeKFiveLs{} and from \rRefLossFdThreeKZeroEo{} to \rRefLossFdThreeKFiveEo{} points. At 10\,Hz both CSI types still lose about \rRefLossFdTenKFiveEo{} points with $k_{\rm ref}=5$, more than blocks of ten inferences (\rDrLossFdTenNuOneEoNTen{} points), because the readout itself ages.

With LS CSI, a pilot with every inference (\rOvhLsPerInf\,\%) takes about as much airtime as $k_{\rm ref}=10$ (\rOvhLsRefKTen\,\%) and does not age. In Fig.~\ref{fig:evolution}(a), whose inferences are 1\,ms apart without a reference burst, it holds \rTrkWienerKOneFdThree\,\% at 3\,Hz against \rTrkWienerKOneFdZero\,\% on a static channel. The AP, however, then repeats the CSI estimate and the transport solve of Algorithm~\ref{alg:rx} at every inference, which raises its digital operations per inference to about \rMacRatioPilotPerInf{} times the value in Table~\ref{tab:resources}. With energy-only CSI at 3\,Hz, $k_{\rm ref}=5$ loses about as much as blocks of ten inferences (paired difference \rRefMinusBlkEo$\pm$\rRefMinusBlkEoCi{} points in its favour) at less than half their overhead (\rOvhEoRefKFive{} against \rOvhEoNTen\,\%). The refreshed reference is therefore the cheaper remedy for energy-only CSI, and with $k_{\rm ref}=10$ it keeps the loss within one point up to about \rRefTolKTen\,Hz, a terminal speed of about \rRefTolSpeedCm\,cm/s at 2.4\,GHz.

\subsection{RECEIVER IMPAIRMENTS}
\label{s-res-hw}
\begin{figure*}[!t]
\centering
\includegraphics[width=\textwidth]{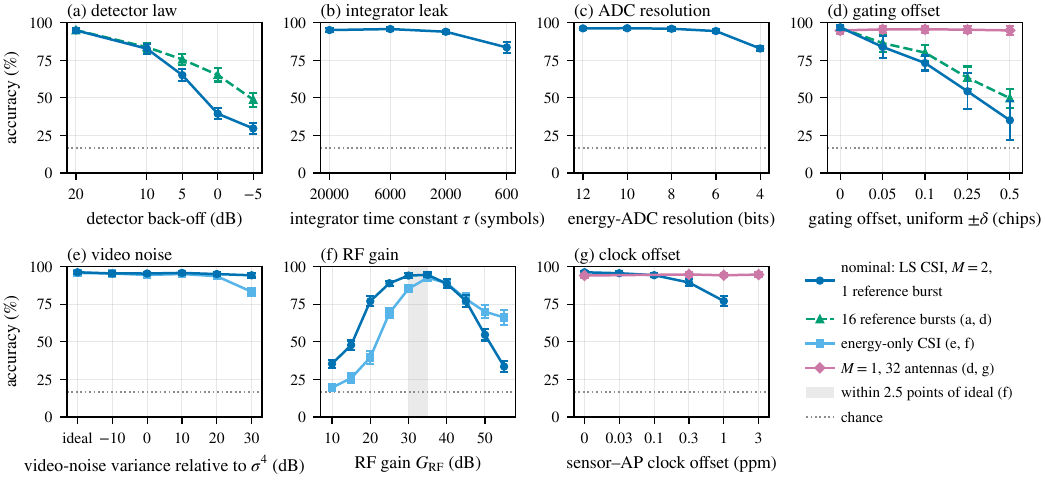}
\caption{Robustness to receiver impairments (simulated data; 3 seeds; mean and 95\,\% $t$-interval over 30 unseen channels, 10 in (d)). Blue circles: nominal receiver (LS CSI, $M=2$, $N_r=16$, one reference burst per block); green dashed: sixteen reference bursts; light-blue squares: energy-only CSI; reddish-purple diamonds, as in Fig.~\ref{fig:sweeps}(b): gating-free receiver with $M=1$ and $N_r=32$ ($R=32$). Axes except (f) run from the ideal condition to the strongest impairment. (a) Detector input back-off relative to the mean branch power, detector law $p/\sqrt{1+p/p_{\rm t}}$. (b) Time constant of a leaky integrator; the transport assumes integrate-and-dump. (c) Energy-ADC resolution. (d) Random gating offset, uniform in $\pm\delta$ chips. (e) Video-noise variance relative to $\sigma^4$. (f) RF gain $G_{\rm RF}$ in front of a zero-bias Schottky detector; shaded: within 2.5 points of the ideal receiver with LS CSI. (g) Residual sensor--AP clock offset ($M=2$). Panels (d), (e) and (g) use categorical axes. Dotted: chance.}
\label{fig:hw}
\end{figure*}

Fig.~\ref{fig:hw} tests the receiver. (a) The detector must stay in its square-law region. Accuracy falls from \rRvDetIboTwentyNrefOne\,\% at 20\,dB back-off to \rRvDetIboTenNrefOne\,\% at 10\,dB and \rRvDetIboZeroNrefOne\,\% at 0\,dB, because the energies are no longer the quadratic forms of Lemma~\ref{thm:lift}. (b) A leaky integrator with a time constant of at least 2000 symbols stays within \rSwIntMaxGap{} points of integrate-and-dump (\rSwIntTauTwoK--\rSwIntTauSixK\,\%), whereas 600 symbols give \rSwIntTauSixHundred\,\%. A receiver that knows its integrator can use the general-$\kappa$ transport of Section~\ref{s-an:readout}. (c) Eight-bit energy ADCs suffice (\rSwAdcBitsEight\,\%). (d) With $M=2$, the gates resolve chip phases and a random gating offset leaks energy between them: $\pm0.05$ chip (3\,ns) gives \rRvJitPtZeroFiveNrefOne\,\%. With $M=1$ there are no gates: the integrator sums $|y|^2$ over the whole burst response. For a signal band-limited to the chip rate, the samples taken at any phase have the same energy and the same lag products, so the lifted operator does not depend on the sampling phase. Accuracy stays at \rSwMoneJitMin--\rSwMoneJitMax\,\% up to $\pm0.5$ chip.

(e) A real detector adds post-detection (video) noise, which (A2) leaves out. White video noise of variance $\sigma_{\rm v}^2$ per detector-output sample adds $\sigma_{\rm v}^2N_y$ to every diagonal entry of $\mSig_\nu$, which the transport includes because the AP knows its detector. The largest level, $\sigma_{\rm v}^2=10^3\sigma^4$, is 30\,dB above the variance $\sigma^4$ of the noise$\times$noise term per sample and five times the detector-noise variance $2\sigma^2p+\sigma^4$ per sample at 20\,dB. Its effect is comparable to lowering the SNR by about 8\,dB. Accuracy then falls by at most \rVnLossLs{} points with LS CSI (\rRvVnThirtyLs\,\%); the short energy-only pilot bursts are more sensitive (\rRvVnThirtyEo\,\%).

(f) The RF gain in front of the detectors trades the two impairments: more gain lifts the signal above the video noise but pushes it towards the end of the square-law region. Consider a zero-bias Schottky detector at 2.45\,GHz. Its measured response falls 0.4 to 1.3\,dB below square law at $-30$\,dBm and 3.8 to 4.6\,dB below at $-20$\,dBm~\cite{hp1997designing,hp1999hsms2850}. The law of Fig.~\ref{fig:hw}(a) reproduces this with $p_{\rm t}\approx-26$\,dBm, whereas biased diodes keep the square law to about $-20$\,dBm~\cite{hp1981square}. The RF gain sets both the back-off, $53.1-G_{\rm RF}$\,dB, and the video-noise variance, $87.1-2G_{\rm RF}$\,dB above $\sigma^4$.

Its noise-equivalent power is about 1\,pW/$\sqrt{\rm Hz}$. Zero-bias Schottky detectors reach 1.5\,pW/$\sqrt{\rm Hz}$ at millimetre waves~\cite{hesler2007nep}, and the $-56$\,dBm tangential sensitivity of this detector in a 2\,MHz video bandwidth~\cite{hp1999hsms2850} corresponds to a similar value. Over the 7.68\,MHz noise bandwidth of a one-chip average, this noise-equivalent power corresponds to \rRfSigvDbm\,dBm per sample. The detector follows an LNA chain with a 3\,dB noise figure (\rRfNantDbm\,dBm of noise per sample). Accuracy then stays within 2.5 points of the ideal receiver only for \rRfWinLo--\rRfWinHi\,dB of RF gain (\rRvGainThirtyFiveLs\,\% at \rRfBest\,dB) and falls to \rRvGainTwentyLs\,\% at 20\,dB and \rRvGainFortyLs\,\% at 40\,dB. The usable window is thus about 5\,dB wide, so the RF gain must be set to within a few decibels, for example by an automatic gain control ahead of the detectors. Energy-only CSI has no such window: its short pilot bursts are more sensitive to video noise (panel (e)), and it peaks at \rRvGainThirtyFiveEo\,\% at \rRfBest\,dB, against \rRvVnNoneEo\,\% with an ideal detector. It needs a detector with a lower noise-equivalent power, or longer pilot bursts.

At \rRfBest\,dB the signal reaches the detector at \rRfBestSigDbm\,dBm, \rRfBestBackoff\,dB below the square-law limit, with a video-noise variance \rRfBestVn\,dB above $\sigma^4$. This gain takes two LNA stages of 17--19\,dB with a noise figure of about 3\,dB, which draw 0.5 to 4\,mW each in published 2.4\,GHz designs~\cite{rahman2018ghz,carmo2010ghz}; Table~\ref{tab:resources} assumes 3\,mW per antenna.

(g) A residual clock offset between sensor and AP makes the gates drift through the block. A static gating offset that the coherent pilot sampler does not share is absorbed into energy-only CSI, because its pilots pass through the same gates: at 0.05 and 0.1 chip it costs \rToffLossPtZeroFiveEo{} and \rToffLossPtOneEo{} points. LS CSI, sampled at the chip instants, does not see it and loses \rToffLossPtZeroFiveLs{} and \rToffLossPtOneLs{} points, so its gates must be calibrated against the I/Q sampler to a few hundredths of a chip. A clock offset makes the gates drift instead. With $M=2$, accuracy stays within two points up to about \rPpmTol\,ppm (\rRvMTwoPpmPtOne\,\%, a loss of \rPpmLossPtOne{} points) and falls to \rRvMTwoPpmOne\,\% at 1\,ppm. The sensor must therefore be frequency-locked to the AP to about 0.1\,ppm, or the AP must track the gate timing. With $M=1$ and 32 antennas, accuracy stays at \rPpmMOneMin--\rPpmMOneMax\,\% up to 3\,ppm: branches should come from antennas when the gating is loose or the clocks drift.

The number of reference bursts trades robustness against overhead. Impairments that perturb each burst randomly also perturb a single reference, whose error then biases every inference of the block. Sixteen reference bursts average this error out (0\,dB back-off: \rRvDetIboZeroNrefSixteen\,\% against \rRvDetIboZeroNrefOne\,\%; $\pm0.05$ chip of jitter: \rRvJitPtZeroFiveNrefSixteen\,\% against \rRvJitPtZeroFiveNrefOne\,\%).

\subsection{PILOT AND REFERENCE OVERHEAD}
\label{s-res-overhead}
Table~\ref{tab:overhead} reports what the pilots and the reference contrast buy for the airtime counted in Section~\ref{sec:cost-wirc}. One reference burst per block gives most of the benefit of the contrast. With LS pilots, accuracy is \rOvLsNrefOne\,\% at \rOvhLs\,\% overhead, against \rOvLsNrefZero\,\% without a reference and \rOvLsNrefSixteen\,\% with 16 references at \rOvhLsNrefSixteen\,\%. Energy-only CSI needs more pilot bursts, because each burst yields only $R$ energies. With one reference, $Q=400$ gives \rOvEoNrefOneQFourHundred\,\% at \rOvhEo\,\% overhead and $Q=200$ gives \rOvEoNrefOneQTwoHundred\,\% at \rOvhEoQTwoHundred\,\%; below $Q=100$ the accuracy drops quickly. LS pilots are therefore the efficient choice when a coherent pilot receiver is available. Energy-only CSI removes the coherent chain and the carrier recovery at \rOvhRatioEoLs{} times the pilot and reference airtime of LS CSI. These operating points assume a channel that holds still for the block; Section~\ref{s-res-drift} gives the block lengths and pilot rates that faster channels need.

\begin{table}[!t]
\caption{Airtime of pilots and reference bursts per block (30 inferences), relative to the data airtime, and accuracy on the simulated data. Accuracy: mean and 95\,\% $t$-interval over 30 unseen channels, with the accuracy of each channel averaged over 3 training seeds.}
\label{tab:overhead}
\centering
\footnotesize
\setlength{\tabcolsep}{4pt}
\begin{tabular}{@{}lcccc@{}}
\toprule
CSI & $n_{\rm ref}$ & $Q$ & Overhead (\%) & Accuracy (\%)\\
\midrule
LS & 0 & -- & 0.4 & 89.8$\pm$2.5\\
LS & 1 & -- & 3.7 & 96.1$\pm$1.1\\
LS & 2 & -- & 7.0 & 95.7$\pm$1.1\\
LS & 4 & -- & 13.7 & 95.5$\pm$1.3\\
LS & 16 & -- & 53.7 & 95.5$\pm$1.2\\
\midrule
energy-only & 1 & 200 & 24.4 & 93.9$\pm$1.6\\
energy-only & 1 & 400 & 44.6 & 95.7$\pm$1.2\\
energy-only & 4 & 50 & 19.2 & 83.0$\pm$2.5\\
energy-only & 4 & 100 & 24.3 & 88.9$\pm$2.4\\
energy-only & 4 & 200 & 34.4 & 92.9$\pm$2.1\\
energy-only & 16 & 200 & 74.4 & 92.3$\pm$2.2\\
energy-only & 16 & 400 & 94.6 & 94.4$\pm$1.7\\
\bottomrule
\end{tabular}
\end{table}

\subsection{REFERENCE BURST}
\label{s-res-refburst}
With estimated CSI, which burst serves as the reference matters more than whether one or 16 reference bursts are sent. Used alone on the sweep channels, 16 training bursts, including the stored one, give \rRefOneMinEo--\rRefOneMaxEo\,\% with energy-only CSI and \rRefOneMinLs--\rRefOneMaxLs\,\% with LS CSI, but \rRefOneMinPerfect--\rRefOneMaxPerfect\,\% with perfect CSI. On these channels, the stored burst is the most accurate of the 16 with both estimated CSI types. It gains \rRefOneStoredGainEo{} points ($\pm$\rRefOneStoredGainEoCi, paired) over the mean single burst with energy-only CSI and \rRefOneStoredGainLs{} ($\pm$\rRefOneStoredGainLsCi) with LS CSI. On the channels of Table~\ref{tab:main}, it ranks \rRefOneMainStoredRankLs{} of 16 with LS and \rRefOneMainStoredRankEo{} with energy-only CSI. There, a burst drawn at random gives \rRefOneMainMeanLs\,\% with LS and \rRefOneMainMeanEo\,\% with energy-only CSI on average, \rRefOneMainStoredGainLs{} points ($\pm$\rRefOneMainStoredGainLsCi, paired) less than the stored burst with LS CSI.

For each encoder, a selection rule picks the burst with the highest accuracy, averaged over LS and energy-only CSI, on training snippets sent over 30 validation channels in the chip-rate simulation. Like the twin training, it runs offline on channels drawn from the model, so it needs no test data and no label over the air. It selects a burst other than the stored one for all five encoders. On the channels of Table~\ref{tab:main}, the selected bursts give \rRefSelLs\,\% with LS and \rRefSelEo\,\% with energy-only CSI. They are as accurate as the stored burst (paired differences \rRefSelMinusStoredLs$\pm$\rRefSelMinusStoredLsCi{} and \rRefSelMinusStoredEo$\pm$\rRefSelMinusStoredEoCi{} points in their favour). Against a burst drawn at random, they gain \rRefSelMinusMeanLs{} ($\pm$\rRefSelMinusMeanLsCi) and \rRefSelMinusMeanEo{} ($\pm$\rRefSelMinusMeanEoCi) points.

On the sweep channels, the selected bursts give \rRefSelSweepLs\,\% with LS and \rRefSelSweepEo\,\% with energy-only CSI, \rRefSweepMinusSelLs{} ($\pm$\rRefSweepMinusSelLsCi) and \rRefSweepMinusSelEo{} ($\pm$\rRefSweepMinusSelEoCi) points less than the stored burst. The single-reference levels of WiRC with estimated CSI in Table~\ref{tab:overhead}, Figs.~\ref{fig:sweeps} and~\ref{fig:tradeoff} and Figs.~\ref{fig:capacc} and~\ref{fig:hw} are therefore favourable by about this margin, which was measured at the nominal configuration. Comparisons among single-reference levels share the burst; comparisons with several reference bursts do not (next paragraph). Averaged over the 16 bursts, LS CSI gives \rRefOneMeanLs\,\% on the sweep channels and \rRefOneMainMeanLs\,\% on those of Table~\ref{tab:main}. The difference between \rSwDsThreeHundredLs{} and \rVibLs\,\% therefore comes from how favourable the stored burst is on each set of channels, not from their difficulty.

Without receiver impairments, 16 different reference bursts are \rNrefVsMeanEo{} points ($\pm$\rNrefVsMeanEoCi) more accurate than the mean single burst with energy-only CSI and \rNrefVsMeanLs{} ($\pm$\rNrefVsMeanLsCi) with LS CSI. With energy-only CSI, they are, however, \rNrefLossEo{} points ($\pm$\rNrefLossEoCi) less accurate than the stored burst, which loses only \rNrefSameLossEo{} points ($\pm$\rNrefSameLossEoCi) when it is sent 16 times. Averaging different bursts lowers the relative mean-square error $\E\|\tth-\vth\|^2/\E\|\vth\|^2$ of the transported lags, computed for each of the three bursts and averaged, from \rNrefMseOneEo\,\% with the stored burst alone to \rNrefMseSixteenEo\,\%. About half of this comes from the noise averaging of Proposition~\ref{prop:ref}(iii) (\rNrefMseSameEo\,\% with the stored burst sent 16 times), and half from moving $\vth_{\rm ref}$ towards $\vmu$, as Proposition~\ref{prop:ref}(ii) predicts. The CSI error enters through $\mT\bm\Delta(\vth-\vth_{\rm ref})$, so the reference adds a shift that is common to all inferences of a block, and a lower mean-square error does not imply a higher accuracy.

\subsection{DESIGNED FILTER BANK}
\label{s-res-filterbank}
The $R$ branches of WiRC observe $R$ distinct projections of the lags per burst, whereas a single energy detector on a channel without multipath needs one burst per lag (Section~\ref{sec:cost-comp}). A one-antenna receiver with $R$ designed spectral windows, however, also observes $R$ projections per burst, with or without multipath. We simulate it on antenna~1 of the same channels with 32 Hann windows of 64 chips. Window $\beta$ sees the kernel $\mathbf g_\beta*\vh_1*\mathbf c$; its energy, integrated over the whole response, is exactly linear in the lags, with a lifted operator computed from these kernels. The encoder, the head and the CSI estimators are those of WiRC; the transport is~\eqref{eq:transport} with a diagonal approximation of the window-noise covariance, although neighbouring windows overlap and their noises are correlated.

With LS CSI it reaches \rRvFbRThirtyTwoSnrTwentyLs\,\% at the SNR per antenna of WiRC, \rFbGap{} points ($\pm$\rFbGapCi, paired) below WiRC on these channels with the same stored reference burst. At the 12\,dB higher SNR that equalises the energy received by 16 antennas, it reaches \rRvFbRThirtyTwoSnrThirtyTwoLs\,\%. What the multipath buys is therefore not accuracy but the windows themselves: WiRC needs no oscillator, mixer or filter bank, only an energy detector at each antenna, at the price of $N_r$ antennas. The filter bank is simulated with a known oscillator frequency and without phase noise, and Table~\ref{tab:resources} does not count its 32 windows and detectors. An oscillator offset $\epsilon$ moves every window to $g_\beta[k]e^{-j2\pi\epsilon k}$, which energy-only CSI absorbs but LS CSI must estimate, and unlike the energies of WiRC (Proposition~\ref{thm:lifted}) its window energies depend on the phase noise of the oscillator. Without chip-phase gating, it could also use $M=1$ and half the airtime.

\end{document}